\documentclass[11pt,letterpaper]{article}
\usepackage[T1]{fontenc}
\usepackage{lmodern}
\usepackage[margin=1in]{geometry}
\usepackage{amsmath,amssymb,amsthm,mathtools}
\usepackage{enumitem,microtype}
\usepackage{graphicx}
\usepackage{booktabs,tabularx}
\usepackage{float}
\usepackage{needspace}
\usepackage{placeins}
\usepackage[numbers,square,sort]{natbib}
\usepackage[hidelinks]{hyperref}
\setlist[itemize]{leftmargin=1.5em,itemsep=3pt,topsep=4pt}
\numberwithin{equation}{section}
\newcommand{\R}{\mathbb R}
\newcommand{\E}{\mathbb E}
\newcommand{\PP}{\mathbb P}
\newcommand{\N}{\mathbb N}
\newcommand{\Cov}{\operatorname{Cov}}
\newcommand{\Lip}{\operatorname{Lip}}
\newcommand{\clip}{\operatorname{clip}}
\newcommand{\Law}{\operatorname{Law}}
\newcommand{\KL}{\operatorname{KL}}
\newcommand{\op}{\mathrm{op}}
\newcommand{\Ind}{\mathbf{1}}
\newcommand{\Id}{I_d}
\newtheorem{theorem}{Theorem}[section]
\newtheorem{lemma}[theorem]{Lemma}
\newtheorem{proposition}[theorem]{Proposition}
\newtheorem{corollary}[theorem]{Corollary}

\theoremstyle{definition}
\newtheorem{definition}[theorem]{Definition}
\theoremstyle{remark}
\newtheorem{remark}[theorem]{Remark}

\title{Optimal Rates for Distribution Learning\\
  with Flow Matching on Compact Domains}
\author{Yuan Gao\\[3pt]
  \small LPMC \& KLMDASR\\
  \small School of Statistics and Data Science\\
  \small Nankai University, Tianjin, China\\
  \small\href{mailto:yuangao@nankai.edu.cn}{\texttt{yuangao@nankai.edu.cn}}
  \and
  Yuling Jiao\\[3pt]
  \small School of Artificial Intelligence\\
  \small Wuhan University\\
  \small Wuhan, China\\
  \small\href{mailto:yulingjiaomath@whu.edu.cn}{\texttt{yulingjiaomath@whu.edu.cn}}}
\date{}
\hypersetup{pdfauthor={Yuan Gao, Yuling Jiao},
  pdftitle={Optimal Rates for Distribution Learning with Flow Matching on Compact Domains}}
\begin{document}
\maketitle
\begin{abstract}
We study flow matching with linear Gaussian interpolation for target
densities on $[0,1]^d$, $d\ge3$, that are bounded away from zero and
H\"older smooth of order $s\ge1$ up to the boundary.
As $t\uparrow1$, the population velocity can induce arbitrarily strong
boundary contraction while its expansion remains uniformly bounded.
To accommodate this boundary behavior, we use separate deep ReLU networks
on dyadic time intervals with a common one-sided Lipschitz coefficient
whose time integral is uniformly bounded.
We make $m$ passes over $n$ independent observations. At each visit,
we independently draw a time uniformly from $[0,1]$ and a standard
Gaussian vector.
For any measurable global minimizer of the empirical flow matching risk,
we establish Wasserstein-$2$ convergence rates for both the exact flow
of the estimated velocity field and its explicit Runge--Kutta
discretization on a randomized time grid.
When $N=nm$ grows at most polynomially in $n$, both terminal laws have
Wasserstein-$2$ error $O(r_{n,N})$ in expectation and with high probability,
where $r_{n,N}$ is of order $n^{-(s+1)/(2s+d)}+N^{-(s+1)/(2s+d+1)}$
up to logarithmic factors.
For target classes containing a H\"older neighborhood of the uniform density,
we show that $\lceil n^{1/(2s+d)}\rceil$ passes suffice to attain the
minimax exponent $(s+1)/(2s+d)$ in $n$.
An admissible $q$-stage Runge--Kutta method of order $k$ preserves the
statistical rate with $\widetilde O(q\,r_{n,N}^{-1/k})$ network evaluations
per generated sample.
\end{abstract}

{\small\noindent\textbf{Keywords.}
Flow matching, minimax estimation, compact support, one-sided stability,
Wasserstein distance.\par}

\section{Introduction}\label{sec:intro}

Flow matching estimates a time-dependent velocity field by regression
and generates samples through the associated ordinary differential
equation (ODE) \cite{lipman2023flow,liu2023flow,albergo2023building}.
We use the linear interpolation $X_t=tY+(1-t)Z$ between a target
variable $Y\sim P$ with density $p$ and an independent Gaussian draw
$Z\sim N(0,I_d)$. The marginal laws of $X_t$ satisfy the continuity
equation with velocity $v_p(t,x)=\E[Y-Z\mid X_t=x]$
\cite{albergo2023stochastic,gao2024gaussian}. For the targets considered
here, the solution of the population ODE with standard Gaussian
initialization has these marginals, which converge to $P$ in
Wasserstein-$2$ distance ($W_2$) as $t\uparrow1$
(see Lemma~\ref{lem:true-flow}). Bounded data
representations, such as normalized pixel intensities
\cite{lipman2023flow}, motivate a continuous model on
$\mathcal K=[0,1]^d$. A density that is smooth and bounded away from zero
on $\mathcal K$ has a jump across its boundary when extended by zero.

Even for the uniform density, the derivative of the first velocity
component with respect to $x_1$ diverges to $-\infty$ at rate
$(1-t)^{-1}$ on the face $x_1=0$. The full spatial Lipschitz constant
is therefore not integrable up to $t=1$. A fixed two-sided Lipschitz
bound on the estimated field would preclude $W_2$ convergence of its
exact flow to any target supported on the cube
(see Proposition~\ref{prop:fixed-full-lipschitz}). For stability we use a
one-sided bound on the rate at which trajectories separate.

The statistical challenge is to attain the minimax $W_2$ rate through
velocity regression. For nondegenerate classes of H\"older densities
of order $s\ge1$ bounded away from zero on the cube, this rate is
$n^{-(s+1)/(2s+d)}$ for $d\ge3$ \cite{niles2022minimax}. At resolution $h\asymp n^{-1/(2s+d)}$,
it is of order $h^{s+1}$, compared with $h^s$ for $L^2$ density estimation.

We show that empirical flow matching attains this $W_2$ rate up to
logarithmic factors in a polynomial number of passes. On each fine time
block, where $1-t\le h$, replacing $p$ by its grid approximation gives
a root mean squared velocity error of at most $Ch^s$. These blocks have
total length at most $h$, so their contribution to the global $L^2$ error
is at most $Ch^{s+1/2}$. The $W_2$ bound weights the blockwise root
mean squared errors by the block lengths, so the fine blocks contribute
at most $Ch^{s+1}$.

High-order Runge--Kutta (RK) methods can reduce the number of network
evaluations needed to match the statistical accuracy of the exact flow.
However, the estimated ReLU field may lack the derivatives required by
classical high-order error estimates. Moreover, the regression risk
averages errors over time and does not directly control them at the
discrete RK stage times.

\subsection{Main contributions}

Fix $d\ge3$ and let $\mathcal P_s$ be the class of densities on
$\mathcal K$ bounded below by $\kappa>0$ and H\"older smooth of order
$s\ge1$ with norm at most $M_s$, as in \eqref{hs:density-class}.
We make $m$ passes through the same $n$ independent observations from
$P$. At each visit, we independently draw a time uniformly from
$[0,1]$ and a standard Gaussian vector. The empirical flow matching risk
assigns equal weight to all $N=nm$ training pairs. We study its
measurable global minimizers over a constrained class of deep ReLU
networks.
\begin{enumerate}[label=\arabic*.,leftmargin=*,itemsep=3pt,topsep=4pt]
\item \textit{Nearly minimax Wasserstein rates.}
We consider the terminal laws generated by the exact flow of the
estimated field and by our explicit RK sampler. The sampler draws a
fresh time grid for each sample, so its output law is a mixture over
grids. When $N$ grows at most polynomially in $n$, Theorem~\ref{hs:rate}
bounds both $W_2$ errors in expectation and with high probability by
\[
 \widetilde O\left(
 n^{-\frac{s+1}{2s+d}}+N^{-\frac{s+1}{2s+d+1}}\right),
\]
where $\widetilde O$ allows powers of $\log(n+N)$.
For one pass, the second term determines the upper bound.
Taking $m=\lceil n^{1/(2s+d)}\rceil$ suffices to recover the exponent
$(s+1)/(2s+d)$ in $n$ (Corollary~\ref{cor:auxiliary-budget}).
This exponent is minimax optimal when $\kappa<1$ and $M_s>1$
(Proposition~\ref{prop:minimax-main}).

\item \textit{One-sided regularity and Wasserstein stability.}
A comparison with a truncated Gaussian posterior gives a uniform upper
bound on the spatial expansion of the population velocity. We control
the $W_2$ error by integrating the velocity error along the population
flow, provided the one-sided Lipschitz coefficient of the estimated
velocity field has a uniformly bounded time integral. If the estimated field
is almost surely $L^{(n)}$-Lipschitz in space for deterministic $L^{(n)}$,
polynomial decay of the expected $W_2$ error of the exact flow requires
$L^{(n)}\ge\tfrac12\log\log n-O(1)$
(see the discussion following Proposition~\ref{prop:fixed-full-lipschitz}).

\item \textit{Multiscale neural approximation and statistical error.}
We approximate $v_p$ by local Taylor expansions on coarse blocks
and $v_{g_h}$ by Gaussian integration on fine blocks, where $g_h$ is
a uniformly Lipschitz piecewise polynomial approximation of $p$ on
a fixed grid. We control the spatial increments of the approximation
error to limit the expansion of each network on the approximation region.
A damped extension gives a common one-sided bound on $\R^d$.
Relative entropy dissipation and the time weights bound the contribution
of density approximation to the $W_2$ error by
$Ch\sqrt{\KL(p\|g_h)}=O(h^{s+1})$. Our oracle inequality separates
the fluctuations due to the $n$ targets from those due to the fresh
time and noise draws. A block of length $h$ receives $Nh$ training
pairs in expectation, which accounts for the denominator $2s+d+1$
in the exponent of $N$ (see the proof of Proposition~\ref{prop:weighted-erm}).

\item \textit{High-order Runge--Kutta sampling.}
We compare the RK updates for the estimated and population velocities
starting from the same state. Local analyticity controls the truncation
error of the population step. The difference between the updates depends
on the velocity errors at the population RK stages. We relate these
errors to the regression risk by comparing the stage densities locally
with the interpolation densities and averaging over the grid.
For a fixed admissible method of order $k$ with $q$ stages,
$\widetilde O(q\,r_{n,N}^{-1/k})$ network evaluations per generated
sample suffice to attain the statistical error scale $r_{n,N}$
in \eqref{hs:rate-sequence}.
\end{enumerate}

\subsection{Related work}

Table~\ref{tab:fm-rates} compares how flow matching estimators
use time and Gaussian noise in the squared loss. The rates refer to
$n$ independent target observations under the assumptions of each work.

\begin{table}[!htb]
 \centering
 \addtolength{\belowcaptionskip}{3pt}
 \caption{Statistical Guarantees for Flow Matching}
 \label{tab:fm-rates}
 \small
 \setlength{\tabcolsep}{5pt}
 \renewcommand{\arraystretch}{1.2}
 \begin{tabularx}{\linewidth}{@{}l>{\raggedright\arraybackslash}X>{\raggedright\arraybackslash}p{.185\linewidth}cc@{}}
 \toprule
 Work & Target assumptions & Time and noise & Metric & Rate\\
 \midrule
 Fukumizu et al.~\cite{fukumizu2025flow}
 & Besov density of smoothness $s$, bounded above and away from zero on a cube, with extra boundary smoothness
 & Integrated out & $W_2$ & $n^{-(s+1/2-\eta)/(2s+d)}$\\
 \addlinespace[4pt]
 Kunkel and Trabs~\cite{kunkel2026minimax}
 & Compactly supported $B^\alpha_{1,\infty}$ density, $0<\alpha\le1$
 & Integrated out & $W_1$ & $n^{-(1+\alpha)/(2\alpha+d)}$\\
 \addlinespace[4pt]
 Gao et al.~\cite{gao2026gcr}
 & Gaussian-channel regularity of integer order $r\ge2$
 & One pair per observation & $W_2$ & $n^{-r/(2r+d)}$\\
 \addlinespace[4pt]
 Gonz{\'a}lez-Sanz et al.~\cite{gonzalez2026groupsort}
 & $\alpha$-H\"older ratio $p/\varphi_d$ bounded above and away from zero, $\alpha>1$
 & Integrated out & $W_2$ & $n^{-(\alpha+1)/(2\alpha+d)}$\\
 \addlinespace[4pt]
 This work & H\"older density bounded away from zero on a cube, $s\ge1$, $d\ge3$
 & Fresh pair at each visit & $W_2$ & $n^{-(s+1)/(2s+d)}$\\
 \bottomrule
 \end{tabularx}
 \par\smallskip
 \begin{minipage}{\linewidth}\footnotesize
 The table reports upper bounds on expected errors up to logarithmic
 factors. Smoothness parameters are defined separately for each row.
 The first two results assume
 $d\ge2$. Fukumizu et al.\ assume a uniformly bounded spatial derivative of
 the posterior mean. Their rate is for linear interpolation and arbitrarily
 small $\eta>0$.
 For Gonz{\'a}lez-Sanz et al., we give the $d\ge3$ rate, with $\varphi_d$
 the standard Gaussian density. The last row uses
 $\lceil n^{1/(2s+d)}\rceil$ passes.
 \end{minipage}
\end{table}

\emph{Minimax Wasserstein estimation.}
Niles-Weed and Berthet~\cite{niles2022minimax} weight wavelet errors
at scale $2^{-j}$ by $2^{-j}$ in a negative-smoothness Besov norm.
Oko et al.~\cite{oko2023minimax} use the noise scale as an analogous
weight in their $W_1$ analysis of diffusion models. For compactly
supported Besov densities with extra boundary regularity, they obtain
nearly minimax rates in $W_1$ and total variation.
Under the conditions in Table~\ref{tab:fm-rates},
Fukumizu et al.~\cite[Theorem~9]{fukumizu2025flow} partition time to bound
expected $W_r$ error for $1\le r\le2$. Their exponent approaches
$(s+1)/(2s+d)$ for square-root decay of the noise standard deviation
and $(s+1/2)/(2s+d)$ for linear decay. We retain linear noise decay
and assume the same H\"older regularity in the interior and up to the
boundary.

Kunkel and Trabs~\cite[Theorem~3.7]{kunkel2026minimax} do not require
the density to be bounded away from zero. Their interpolation retains
a positive terminal noise level, so the terminal density of the reference
flow is a Gaussian kernel density estimate. To compensate for the exponential stability factor,
their analysis allows the number of network weights to grow
exponentially in a power of $n$.
For $s=1$, the zero extension of $p$ has bounded variation, since $p$
is Lipschitz on the cube and the cube has finite perimeter. The resulting
$L^1$ translation bound $\|p(\cdot+u)-p\|_{L^1(\R^d)}\le C\|u\|_2$
implies their Besov condition with $\alpha=1$.
With sufficiently many passes and polynomial-size networks, we attain
the same exponent $2/(d+2)$ in $W_2$ for $s=1$. For $s>1$, our exponent
$(s+1)/(2s+d)$ increases with the smoothness of the target density.

\emph{Velocity regularity and flow stability.}
Benton et al.~\cite{benton2024error} use the Alekseev--Gr\"obner formula
with a two-sided Lipschitz bound on the estimated field.
St{\'e}phanovitch~\cite[Lemma~1]{stephanovitch2026lipschitz} uses a
one-sided bound to propagate errors along true trajectories. The
population bound in~\cite[Theorem~1]{stephanovitch2026lipschitz} also
applies under our assumptions for $t$ sufficiently close to one
(see Section~\ref{subsec:one-sided-regularity}).
Our direct covariance argument bounds the expansion uniformly for
the target and all comparison densities in the network construction.
On compact manifolds without boundary, Kumar et al.~\cite[Assumption~3]{kumar2026manifold}
assume time-integrable one-sided control of the population velocity.

Gao et al.~\cite{gao2026gcr} use the same interpolation and squared
loss and evaluate errors along the population flow. Their Gaussian-channel
assumptions bound the spatial derivatives of the velocity uniformly in
time. We impose H\"older smoothness on the target density up to the
boundary of the cube, where the spatial derivatives of the velocity
can become unbounded.
Gonz{\'a}lez-Sanz et al.~\cite[Th.~4.1]{gonzalez2026groupsort} also weight
root mean squared errors by interval length. Their nearly minimax
$W_2$ bound uses uniformly Lipschitz GroupSort2 networks under the
density ratio condition in Table~\ref{tab:fm-rates}. For targets
supported on a cube, a fixed two-sided bound precludes consistency
of the exact flow from a Gaussian law (see Proposition~\ref{prop:fixed-full-lipschitz}).

\emph{Empirical flow matching.}
Zhou and Liu~\cite{zhou2025error} use the
same sample of Gaussian vectors and times for all target observations.
They draw times uniformly from a truncated interval and study consistency
under growing Lipschitz bounds and early stopping. Their improved rate
\cite[Th.~1.7]{zhou2025error} relies on a uniform two-sided Lipschitz
estimate that we examine in Section~\ref{subsec:one-sided-regularity}.
At each visit, we draw a fresh Gaussian vector and an independent time
uniformly distributed on $[0,1]$. On the final time interval, we fix
the network's time input at the left endpoint.

Sahoo et al.~\cite[Theorem~4]{sahoo2026fast} obtain a fast rate for
exact empirical risk minimization over a fixed class using independent tuples,
an approximate Bernstein condition and local Rademacher complexity.
Our oracle bound accounts for repeated visits to each target.
Gaur et al.~\cite[Theorem~4.1]{gaur2026continuous} bound the $W_2$ error of
the exact flow after finitely many projected stochastic gradient updates on a
fixed dataset under smooth activations, an empirical proximal
Polyak--{\L}ojasiewicz condition and inactive projection.

\emph{Neural approximation and numerical sampling.}
For positive densities of order $s>2$ on a cube, Gao and
Jiao~\cite{gao2026analytic} approximate the conditional mean of the
Gaussian noise by local Taylor expansions at large noise scales and
Gaussian integration on a fixed grid at small scales. We adapt their relative entropy bound
to cumulative velocity error. To control expansion, we construct a
continuous piecewise polynomial density with a mesh-independent Lipschitz
bound and control spatial increments of the velocity error.
Our construction is related to neural approximation results for posterior
expectations \cite{herrmann2020} and holomorphic maps \cite{Opschoor2022}.
We use ReLU networks for squaring \cite{Yarotsky2017} and multiplication
with derivative control \cite{Guhring2020}. Our entropy bounds build on
covering estimates for sparse networks \cite{schmidthieber2020}.

Huang, Huang, and Lin~\cite{huang2026fast} analyze high-order RK sampling
for diffusion probability flow ODEs in total variation, under bounds on the
first two spatial derivatives of the estimated score. Their stage times
belong to a prescribed discrete set. We also separate truncation and
estimation errors. Our training times are uniform on $[0,1]$, so
we randomize the interior grid points to connect the stage evaluations
to the integrated regression risk. The spatial Lipschitz and one-sided
bounds on each branch control error propagation.

\emph{Alternative distributional assumptions and error measures.}
On unbounded domains, Kunkel~\cite{kunkel2026lipschitz} derives $W_1$
bounds from posterior covariance bounds and Su et al.~\cite{su2025kl}
control Kullback--Leibler divergence under conditions on the density
path and its derivatives. Xu et al.~\cite{xu2026local} control $\chi^2$
divergence by local velocity errors for successive transports between
Ornstein--Uhlenbeck marginals. For smooth positive densities on a cube,
Marzouk et al.~\cite{marzouk2024distribution} obtain Hellinger rates
using a reference law on the cube and a likelihood involving the neural
ODE flow and its Jacobian. Chakraborty et al.~\cite{chakraborty2026generalization}
derive high-probability $W_r$ bounds in terms of Wasserstein dimension.

The rest of the paper is organized as follows.
Section~\ref{sec:model} introduces the model, estimator, and main
results. Section~\ref{sec:posterior} establishes velocity regularity
and Wasserstein stability. Section~\ref{sec:osl-network} gives the
network construction and approximation bounds.
Section~\ref{sec:statistics} proves the statistical and discretization bounds.
Section~\ref{sec:discussion} discusses extensions.
Appendices~\ref{app:posterior-proofs}--\ref{app:statistical-proofs}
provide technical details of the flow analysis, neural approximation,
and statistical and numerical error bounds, respectively.

\section{Statistical model and main results}\label{sec:model}

We formulate empirical flow matching with repeated passes through the data
and state the Wasserstein bounds for the exact flow and the Runge--Kutta sampler.

\subsection{Notation}

We write $a\vee b=\max\{a,b\}$ and $a_+=\max\{a,0\}$.
For vectors, $\|\cdot\|_2$ denotes the Euclidean norm and
$\|\cdot\|_\infty$ the maximum absolute coordinate. For a finite
measure $\mu$ and a vector-valued function $g$, write
$\|g\|_{L^2(\mu)}^2=\int\|g(x)\|_2^2\,\mu(dx)$.
When $\mu$ has density $q$, we also write $L^2(q)$.
Matrix norms are operator norms unless specified otherwise.
For a scalar function $\varphi$ on a set $\Omega$, write
$\|\varphi\|_{\infty,\Omega}=\sup_{z\in\Omega}|\varphi(z)|$.
For a vector-valued function $f$ on $\Omega$, set
\[
 \|f\|_{\infty,2,\Omega}=\sup_{z\in\Omega}\|f(z)\|_2.
\]
We omit the domain subscript when the domain is clear. For a global
space-time field the domain is $[0,1]\times\R^d$.
The notation $\Lip_x(f)$ denotes the full Lipschitz constant in space,
uniformly in time.
For $c\ge0$, define $\clip_c(z)=\max\{-c,\min\{c,z\}\}$ for scalars
and apply this map coordinatewise to vectors.
Write $\varphi_d$ for the density of $N(0,I_d)$.

For probability measures $\mu,\nu$ with finite second moments,
$W_2(\mu,\nu)^2$ is the infimum of $\E\|V-V'\|_2^2$ over all couplings
$(V,V')$ of $\mu$ and $\nu$.
For probability measures $P,Q$, write
$\KL(P\|Q)=\int\log(dP/dQ)\,dP$ if $P\ll Q$, and set it to
$+\infty$ otherwise. We also write $\KL(p\|q)$ when $p,q$ are their densities.

\subsection{Target distributions}

Let $P$ be a probability measure with Lebesgue density $p$ supported on
$\mathcal{K}=[0,1]^d$. Expectations and probabilities indexed by $p$
refer to the sampling model with target $P$.

Fix $d\ge1$, $s\ge1$, $0<\kappa\le1$, and $M_s\ge1$.
Write $m_s=\lceil s\rceil-1$ and $\alpha=s-m_s\in(0,1]$.
For a scalar function $\varphi$ on $\mathcal{K}$, let
$[\varphi]_{\alpha,\mathcal{K}}=\sup_{x,y\in\mathcal{K},\,x\ne y}
|\varphi(x)-\varphi(y)|/\|x-y\|_2^\alpha$
and define
\[
 \|\varphi\|_{C^{m_s,\alpha}(\mathcal{K})}
 =\max_{|\gamma|\le m_s}\|D^\gamma\varphi\|_{\infty,\mathcal{K}}
 +\max_{|\gamma|=m_s}[D^\gamma\varphi]_{\alpha,\mathcal{K}}.
\]
Here $\gamma\in\N_0^d$ is a multi-index of order $|\gamma|=\sum_{i=1}^d\gamma_i$.
Define the target class by
\begin{equation}\label{hs:density-class}
 \mathcal P_s
 =\left\{p\in C^{m_s,\alpha}(\mathcal K):
  \int_{\mathcal K}p(x)\,dx=1,\qquad   p\ge\kappa\ \text{on }\mathcal K,\qquad   \|p\|_{C^{m_s,\alpha}(\mathcal K)}\le M_s
 \right\}.
\end{equation}
The zero-order term gives $\|p\|_{\infty,\mathcal{K}}\le M_s$.
The derivatives appearing in this norm exist in the interior and extend
continuously to $\mathcal{K}$.
At integer $s$, this convention means $C^{s-1,1}$ regularity.
In particular, $s=1$ means Lipschitz continuity.
We extend each $p$ by zero outside $\mathcal K$. All class parameters
are fixed and known when the network budgets are chosen.

Constants $C,c>0$, as well as subscripted constants indicating
parameter dependence, may change between occurrences. Unless otherwise
specified, constants in results for $\mathcal P_s$ depend only on $d,s,\kappa,M_s$.
In auxiliary results, $\kappa_0$ and $M_0$ denote the lower and upper
density bounds on $\mathcal K$, respectively, with
$0<\kappa_0\le M_0<\infty$.

The uniform density belongs to $\mathcal P_s$. Suppose $\kappa<1$ and
$M_s>1$. For any fixed $\psi\in C^{m_s,\alpha}(\mathcal K)$ with zero
integral, the density $p=1+\eta\psi$ on $\mathcal K$ belongs to
$\mathcal P_s$ for all sufficiently small $|\eta|$.
For example, $p(y)=1+\eta\cos(2\pi y_1)$ with sufficiently small
$\eta>0$ is in the class and is non-log-concave, since its log density
has a positive second derivative in $y_1$ at $y_1=1/2$.

\subsection{Gaussian interpolation and flow matching}
\label{subsec:flow-matching}

\textit{Gaussian interpolation.}
Let $Y\sim P$ and $Z\sim N(0,I_d)$ be independent.
The interpolation and its population velocity are
\begin{equation}\label{eq:model}
 X_t=tY+(1-t)Z,\qquad  U=Y-Z,\qquad  v_p(t,x)=\E[U\mid X_t=x],\qquad 0\le t<1.
\end{equation}
We write $v=v_p$ when the target is fixed. Let $P_t=\Law(X_t)$
and denote its density by $p_t$. For $t<1$, we use the smooth version
of $v_p(t,\cdot)$ given by Bayes' formula, which is well defined for
every $x\in\R^d$ since $p_t(x)>0$. The value assigned at $t=1$ does
not affect the regression experiment.

\textit{Training observations and empirical risk.}
Given independent observations $Y_1,\ldots,Y_n$ from $P$, form the
training pairs in $m\ge1$ complete passes through these observations.
Let $N=nm$.
For $1\le i\le n$ and $1\le \ell\le m$, draw
\begin{equation}\label{eq:time-design}
 T_{i\ell}\sim\operatorname{Unif}([0,1]),\qquad  Z_{i\ell}\sim N(0,I_d).
\end{equation}
All these variables are mutually independent and independent of the
target observations. At the $\ell$th visit to $Y_i$, the regression input
is $(T_{i\ell},X_{i\ell})$, where
$X_{i\ell}=T_{i\ell}Y_i+(1-T_{i\ell})Z_{i\ell}$, and the response is
$Y_i-Z_{i\ell}$.
Pairs from different visits to the same observation share $Y_i$.
The empirical flow matching risk is defined by
\begin{equation}\label{eq:raw-erm}
 \widehat{\mathcal L}(f)=\frac1N\sum_{i=1}^n\sum_{\ell=1}^m
       \|(Y_i-Z_{i\ell})-f(T_{i\ell},X_{i\ell})\|_2^2.
\end{equation}
Let $\hat f_{n,N}$ minimize $\widehat{\mathcal L}$ globally over the
deterministic product class $\mathcal F^{(s)}_{h,A,\delta,\epsilon}$
of Section~\ref{sec:network-class}. We choose a Borel measurable minimizer
in the uniform norm (see Proposition~\ref{prop:entropy-erm}) and write $\hat f$
when the sample sizes are fixed.
Expectations and probabilities involving $\hat f$ account for the target
sample, the fresh draws, and any independent randomization in selecting the minimizer.

For $T\sim\operatorname{Unif}([0,1])$ independent of $(Y,Z)$, the
predictors $(T,X_T)$ have joint density $p_t(x)$ on $[0,1]\times\R^d$.
For measurable $I\subset[0,1]$ and measurable $f$ with
$\E\|f(T,X_T)\|_2^2<\infty$, define the unnormalized population risk
on $I$ by $\mathcal L_I(f)=\E[\Ind_{\{T\in I\}}\|U-f(T,X_T)\|_2^2]$.
By \eqref{eq:model}, $\E[U\mid T,X_T]=v_p(T,X_T)$ almost surely, so the excess risk is
\[
 \mathcal R_I(f)=\mathcal L_I(f)-\mathcal L_I(v_p)
 =\int_I\|f(t,\cdot)-v_p(t,\cdot)\|_{L^2(p_t)}^2\,dt.
\]
Conditional on $\hat f$, we evaluate its population risk by averaging
over an independent draw of $(Y,T,Z)$.

\textit{Time partition and network constraints.}
Choose an integer $J\ge2$ and set $\delta_j=2^{-j}$ for $0\le j\le J$,
with $\delta=\delta_J$. We partition $[0,1-\delta]$ into blocks on which
the noise level $1-t$ varies by at most a factor of two. Write
\begin{equation}\label{eq:time-blocks}
 I_j=[1-\delta_j,1-\delta_{j+1}],\qquad
 w_j=|I_j|=\delta_{j+1},\qquad 0\le j<J.
\end{equation}
The weighted integrated squared velocity error on $I_j$ is
\begin{equation}\label{eq:block-risk}
 \mathcal E_j(f)=\int_{I_j}
       \|f(t,\cdot)-v_p(t,\cdot)\|_{L^2(p_t)}^2
       \frac{dt}{1-t}.
\end{equation}
Since $w_j\le1-t\le2w_j$ on $I_j$, $\mathcal E_j(f)\asymp
\mathcal R_{I_j}(f)/w_j$. The weight $1/(1-t)$ enters only the analysis.
The error bounds for the exact flow and the RK sampler both depend on
\begin{equation}\label{eq:weighted-risk}
 \mathcal S(f)=\sum_{j=0}^{J-1}w_j\mathcal E_j(f)^{1/2}.
\end{equation}
In $\mathcal F^{(s)}_{h,A,\delta,\epsilon}$, $h$ is the density mesh
width, $A$ the cutoff on $\|Z\|_\infty$ for spatial approximation,
$\delta$ the final interval length, and $\epsilon$ the approximation tolerance.
On each block $I_j$, the core is a deep ReLU network with its own
continuous parameters. We constrain the core on the closed time interval
and the corresponding moving spatial region. A fixed bounded extension
of the core gives the branch $f_j$. Time alone
selects the branch, with the next branch active at each switch.
On $[1-\delta,1]$ we evaluate the last branch at time $1-\delta$ in
both training and sampling. We still compute the interpolated state
$X_{i\ell}$ at the sampled time $T_{i\ell}$. The training interval for
the last branch is $\widetilde I_{J-1}=[1-2\delta,1]$, while
$\widetilde I_j=I_j$ for the earlier branches. Write
$\pi_j=|\widetilde I_j|=\PP(T\in\widetilde I_j)$.
Shared endpoints have probability zero.

For a vector field $f$, a one-sided Lipschitz bound is an inequality
\begin{equation*}
 \langle f(t,x)-f(t,y),x-y\rangle\le\ell_f(t)\|x-y\|_2^2,
 \qquad x,y\in\R^d.
\end{equation*}
It bounds the growth of the distance between two trajectories.
When $f$ is differentiable, it is equivalent to an upper bound on the
largest eigenvalue of the symmetric part of $D_xf$.

For every field $f$ in the class, we can choose a one-sided Lipschitz
coefficient $\ell_f$ such that
\[
 \begin{gathered}
 \|f\|_{\infty,2}\le C(A+1),\qquad  \Lip_x(f)\le CJ/\delta,\\
 \ell_f(t)\le\bar\ell(t),\qquad  \int_0^1\bar\ell(t)\,dt\le C_s+3,
 \end{gathered}
\]
where $C_s$ depends only on the fixed density class and
\eqref{eq:product-expansion-envelope} specifies the common envelope.
Each branch is continuous on its closed time block, but adjacent
branches may differ at a switch.

\subsection{ODE and Runge--Kutta sampling}

For a bounded Borel vector field $f$ that is globally Lipschitz in
space uniformly in time, define the generated process by
\begin{equation}\label{eq:learned-flow}
 X_t^f = Z' + \int_0^t f(u,X_u^f)\,du,\qquad  Z' \sim N(0,I_d),
\end{equation}
where $Z'$ is independent of the training data and any randomness
used in estimation. This integral equation has a unique absolutely continuous
solution. Denote its terminal law given the field $f$ by
$P^f=\Law(X_1^f\mid f)$.

Numerical sampling uses an explicit Runge--Kutta tableau of
classical order $k\ge1$ with $q$ stages. Write $a_{ii'}$ for the stage
coefficients, $c_i=\sum_{i'<i}a_{ii'}$ for the nodes, and $\omega_i$ for
the update weights. For a field $F$, the step from $(t,x)$ of length
$\Delta$ is
\begin{equation}\label{eq:rk-step}
 \begin{gathered}
 z_i=x+\Delta\sum_{i'<i}a_{ii'}F(t+c_{i'}\Delta,z_{i'}),
       \qquad 1\le i\le q,\\
 \Psi^F_{t,\Delta}(x)=x+\Delta\sum_{i=1}^{q}
                 \omega_i F(t+c_i\Delta,z_i).
 \end{gathered}
\end{equation}
Remark~\ref{rem:classical-rk} lists methods of orders one through four.
Appendix~\ref{app:rk-tableau} gives a construction for every fixed order $k$.
The sampler starts at $Z'$. Each step on $I_j$ uses $f_j$ at all
stages, including those at the right endpoint of $I_j$. At a switch,
the first step of the next block uses $f_{j+1}$.
The grid in Section~\ref{subsec:rk} keeps the block endpoints fixed
and perturbs the interior nodes with a scalar draw
$\Theta\sim\operatorname{Unif}([0,1])$. A final step on
$[1-\delta,1]$ uses the field $f_{J-1}(1-\delta,\cdot)$ at all its
stages. For each generated sample, draw $\Theta$ and $Z'$ independently
of one another and of $f$. Write $P^{f,\mathrm{rk}}_\theta$
for the output law with $f$ and the grid draw $\theta$ fixed, and
$P^{f,\mathrm{rk}}$ for its mixture over $\Theta$ conditional on $f$.

\subsection{Convergence rates and minimax optimality}

Branch $j$ receives $N\pi_j\asymp N\delta_j$ training pairs in expectation.
In the bound for $\mathcal E_j(\hat f)$, the target observations contribute
a factor $1/n$ and the fresh draws a factor of order $1/(N\delta_j)$.

For $d\ge3$ and $N$ growing at most polynomially in $n$, the $W_2$
bounds in Theorem~\ref{hs:rate} for the exact flow and the randomized
RK sampler both reduce to
\begin{equation}\label{eq:joint-polynomial-rate}
 \widetilde O\left(
 n^{-(s+1)/(2s+d)}+N^{-(s+1)/(2s+d+1)}\right).
\end{equation}
Only the second polynomial term decreases as we make additional
passes through the same data.
\Needspace{6\baselineskip}
\begin{theorem}[Learning with fresh time and noise draws]\label{hs:rate}
Let $d\ge3$ and fix $\mathcal P_s$ in \eqref{hs:density-class}, with
$s\ge1$. Take $m\ge1$ passes and $N=nm$ training pairs as in
\eqref{eq:time-design}.

\smallskip
\noindent\textnormal{(i) Choice of the network class.} Define
\[
 \begin{gathered}
 L_{n,N}=1+\log(n+N),\qquad  \tau_n=L_{n,N}^{d+7}/n,\qquad  \tau_N=L_{n,N}^{d+7}/N,\\
 \bar h=\max\{\tau_n^{1/(2s+d)},\tau_N^{1/(2s+d+1)}\}.
 \end{gathered}
\]
Suppose $\tau_n,\tau_N<1$ and $\bar h\le h_0$, where $h_0\le1/4$ is the
mesh threshold in Proposition~\ref{hs:surrogate}. Define
\begin{equation}\label{hs:rate-sequence}
 r_{n,N}=\tau_n^{(s+1)/(2s+d)}+\tau_N^{(s+1)/(2s+d+1)}
       +L_{n,N}^{(d+1)/4}(\sqrt{\tau_n}+\sqrt{\tau_N}).
\end{equation}
Choose
\begin{equation*}
 \begin{gathered}
 h=2^{-\lceil\log_2(1/\bar h)\rceil},\qquad \epsilon=(n+N)^{-2},\\
 J=\left\lceil\log_2\max\left\{\frac4h,
                         \frac{2\sqrt{L_{n,N}}}{r_{n,N}}\right\}\right\rceil,
 \qquad\delta=2^{-J},
 \end{gathered}
\end{equation*}
and set $A=C_A\sqrt{L_{n,N}}$, where $C_A$ is a sufficiently large
constant depending only on the density class.
The choice of $J$ gives $\delta\le h/4$ and
$\delta\sqrt{L_{n,N}}\le r_{n,N}/2$.
Let $\hat f=\hat f_{n,N}$ be any Borel measurable global minimizer of
\eqref{eq:raw-erm} over $\mathcal F^{(s)}_{h,A,\delta,\epsilon}$,
where measurability is with respect to the uniform norm.
Write $\widehat P_{n,N}=P^{\hat f}$.

\smallskip
\noindent\textnormal{(ii) Runge--Kutta sampling.} For the sampler in
Section~\ref{subsec:rk}, fix an explicit
Butcher tableau of classical order $k\ge1$ with $q$ stages, nodes
$c_i=\sum_{i'<i}a_{ii'}\in[0,1]$, and weights $\omega_i\ge0$ with
$\sum_i\omega_i=1$. Set $B_{\mathrm{rk}}=C_B(A+1)$ to specify the
size of the moving cubes used in the RK analysis. The nominal number
of steps per block is
\begin{equation}\label{eq:rk-budget}
 M_{\mathrm{rk}}
 =\left\lceil K_{\mathrm{rk}}\left(
 1+J^3+B_{\mathrm{rk}}^2+
 B_{\mathrm{rk}}^{1+1/k}r_{n,N}^{-1/k}\right)\right\rceil ,
\end{equation}
where $C_B$ and $K_{\mathrm{rk}}$ depend only on the density class and
the tableau and are chosen sufficiently large.
\Needspace{8\baselineskip}
\smallskip
\noindent\textnormal{(iii) Wasserstein error bounds.} Let $\widehat P$ denote either the
exact flow law $\widehat P_{n,N}$ or the RK law $P^{\hat f,\mathrm{rk}}$
averaged over the random grid. Then
\begin{equation*}
 \E_p W_2(\widehat P,P)\le Cr_{n,N}.
\end{equation*}
For each fixed $\xi>0$, both outputs simultaneously satisfy
\begin{equation*}
 W_2(\widehat P,P)\le C_\xi r_{n,N}
\end{equation*}
with probability at least $1-(n+N)^{-\xi}$.
The RK sampler uses
\begin{equation}\label{eq:rk-evaluations}
 O\!\left(q J
 \bigl[M_{\mathrm{rk}}+1+\log_+(JB_{\mathrm{rk}}/r_{n,N})\bigr]\right)
 =\widetilde O(q\,r_{n,N}^{-1/k})
\end{equation}
network evaluations per sample for a fixed tableau of order $k$, where
$\log_+(x)=\max\{0,\log x\}$. The bounds are uniform over
$p\in\mathcal P_s$. The constants may depend on the fixed density class
and the tableau, and $C_\xi$ also depends on $\xi$. The threshold $h_0$
depends only on the density class.
\end{theorem}

\Needspace{4\baselineskip}
\begin{remark}[Number of passes and network size]
For $m\asymp n^\rho$ with fixed $\rho\ge0$, the exponent in
\eqref{eq:joint-polynomial-rate} for either output is
$\min\{(s+1)/(2s+d),(1+\rho)(s+1)/(2s+d+1)\}$.
It increases from $(s+1)/(2s+d+1)$ for fixed $m$ to $(s+1)/(2s+d)$
at $\rho=1/(2s+d)$ and remains constant thereafter.
At $m=\lceil n^{1/(2s+d)}\rceil$, we have $N\asymp n^{1+1/(2s+d)}$
and $h\asymp\tau_n^{1/(2s+d)}$. By \eqref{eq:product-network-size},
the total number of nonzero parameters across all branches is at most
$\widetilde O(n^{d/(2s+d)})$.
Corollary~\ref{cor:auxiliary-budget} gives a sharper sufficient condition
on the number of passes by retaining logarithmic factors.
\end{remark}

\Needspace{4\baselineskip}
\begin{remark}[Classical Runge--Kutta methods]\label{rem:classical-rk}
The Euler, Heun, RK3 and RK4 methods in \cite[Table~2]{huang2026fast}
satisfy the conditions of Theorem~\ref{hs:rate} with orders
$k=1,2,3,4$, respectively.
Each method uses $q=k$ stages per step. Hence \eqref{eq:rk-evaluations} gives
$\widetilde O(k\,r_{n,N}^{-1/k})$ network evaluations per sample.
\end{remark}

Table~\ref{tab:tit-multiscale-error} gives the contributions to the bound
on $\mathcal S(\hat f)$ in \eqref{eq:multiscale-rate-balance} up to constant
factors, before we choose $h$ to balance approximation and estimation.

\begin{table}[!htb]
 \centering
 \addtolength{\belowcaptionskip}{3pt}
 \caption{Contributions to the Wasserstein Error Bound}
 \label{tab:tit-multiscale-error}
 \small
 \renewcommand{\arraystretch}{1.35}
 \begin{tabular}{@{}l@{\hspace{10pt}}c@{\hspace{8pt}}c@{\hspace{8pt}}c@{\hspace{12pt}}l@{}}
 \toprule
 Error source & Time range & Field & Spatial scale & Contribution\\
 \midrule
 Estimation on coarse blocks & $I_j,\ \delta_j>h$ & $v_p$ & $\delta_j$
   & $\sqrt{\tau_n}\,\delta_j^{1-d/2}
      +\sqrt{\tau_N}\,\delta_j^{(1-d)/2}$\\
 Estimation on fine blocks & $I_j,\ \delta_j\le h$ & $v_{g_h}$ & $h$
   & $h^{-d/2}(\delta_j\sqrt{\tau_n}+\sqrt{\delta_j}\sqrt{\tau_N})$\\
 Estimation due to region size & Summed over $j$ & \textendash & \textendash
   & $(A+1)^{(d+1)/2}(\sqrt{\tau_n}+\sqrt{\tau_N})$\\
 Density approximation & $I_j,\ \delta_j\le h$ & $v_{g_h}$ & $h$
   & $\delta_j h^s$\\
 Frozen interval & $[1-\delta,1]$ & $f_{J-1}(1-\delta,\cdot)$ & \textendash
   & $\delta(A+1)$\\
 \bottomrule
 \end{tabular}
\end{table}
\FloatBarrier

The first two rows give the estimation error per block from
$(\delta_j\vee h)^{-d}$, with comparison velocities $v_p$ and $v_{g_h}$,
respectively (see Section~\ref{hs:density-section} for the construction of $g_h$).
The third row accounts
for the last term in \eqref{hs:rate-sequence}, the contribution of
$(A+1)^{d+1}$ summed over all blocks. The final row gives the additional
regression error from training on the frozen interval. The contributions
in rows one, two and four, summed over the corresponding time blocks,
are bounded by a constant times
\[
 h^{s+1}+\sqrt{\tau_n}\,h^{1-d/2}
        +\sqrt{\tau_N}\,h^{(1-d)/2}.
\]
\Needspace{4\baselineskip}
The two estimation errors balance the bias at the respective scales
$\tau_n^{1/(2s+d)}$ and $\tau_N^{1/(2s+d+1)}$. We take their maximum
$\bar h$ before dyadic rounding so that both errors are $O(h^{s+1})$.
The choice of $\delta$ and the RK step budget ensure that the freezing
and discretization errors are both $O(r_{n,N})$.

At $h\asymp\tau_n^{1/(2s+d)}$, the error from the fresh draws
is $O(h^{s+1})$ provided $\tau_N\le C\tau_n^{1+1/(2s+d)}$.
Since $\tau_N/\tau_n=1/m$ and $L_{n,N}\asymp 1+\log n$ for polynomially
bounded $N$, the following lower bound on $m$ suffices.

\begin{corollary}[Sufficient number of passes]\label{cor:auxiliary-budget}
Let $d\ge3$, set $L_n=1+\log n$, and fix $B_\ast\ge 1+1/(2s+d)$.
Suppose $N=nm\le 2n^{B_\ast}$ and
\begin{equation}\label{eq:sufficient-rounds}
 m\ge (n/L_n^{d+7})^{1/(2s+d)}.
\end{equation}
For all sufficiently large $n$, both output laws in
Theorem~\ref{hs:rate} have expected $W_2$ error at most
\begin{equation}\label{eq:target-optimal-rate}
 C(L_n^{d+7}/n)^{(s+1)/(2s+d)}.
\end{equation}
For each fixed $\xi>0$, with probability at least $1-n^{-\xi}$, both
errors are at most
\[
 C_{\xi,B_\ast}(L_n^{d+7}/n)^{(s+1)/(2s+d)}.
\]
The constant in the expectation bound may also depend on $B_\ast$.
For a fixed $q$-stage tableau of order $k$ satisfying the conditions of
Theorem~\ref{hs:rate}, the RK sampler uses
$\widetilde O(q\,n^{(s+1)/(k(2s+d))})$ network evaluations per sample.
\end{corollary}

Section~\ref{sec:statistics} proves Theorem~\ref{hs:rate} and
Corollary~\ref{cor:auxiliary-budget}. The next result shows that the
exponent in \eqref{eq:target-optimal-rate} is optimal in $n$.

\begin{proposition}[Minimax lower bound]\label{prop:minimax-main}
If $d\ge3$, $0<\kappa<1$, and $M_s>1$, then for all sufficiently large $n$,
\[
 \inf_{\widetilde P_n}\sup_{p\in\mathcal P_s}
 \E_p W_2(\widetilde P_n,P)
 \ge c n^{-(s+1)/(2s+d)},
\]
where the infimum ranges over all estimators based on $n$ observations,
possibly randomized, with values in the space of probability measures
with finite second moments.
\end{proposition}

\begin{proof}
We use the single-scale wavelet construction of Niles-Weed and Berthet~\cite{niles2022minimax}
for densities bounded away from zero. Choose $2^j\asymp n^{1/(2s+d)}$.
Let $\Psi_j^\circ$ be the interior wavelets at level $j$ of a compactly
supported $L^2$-orthonormal basis with regularity greater than $s+1$, so
that $|\Psi_j^\circ|\asymp 2^{jd}$. For signs $\theta_\psi\in\{-1,1\}$ and
a fixed amplitude $a>0$,
define on $\mathcal K$
\[
 p_\theta=1+a2^{-j(s+d/2)}\sum_{\psi\in\Psi_j^\circ}\theta_\psi\psi .
\]
The wavelets have zero integral. Their scaling and bounded overlap give
$\|D^\gamma(p_\theta-1)\|_{\infty,\mathcal K}\le Ca2^{-j(s-|\gamma|)}$
for $|\gamma|\le m_s+1$. For pairs of points at distance at least
$2^{-j}$, we use the bound of order $m_s$. For closer pairs, we use
the bound of order $m_s+1$ and the mean value theorem. Together they give
$\|p_\theta-1\|_{C^{m_s,\alpha}(\mathcal K)}\le Ca$.
Thus all $p_\theta$ belong to $\mathcal P_s$ for sufficiently small $a$,
since $\kappa<1$ and $M_s>1$.

In the cited construction, the $W_1$ separation is bounded below by
$ca2^{-j(s+d+1)}$ times the Hamming distance between the sign vectors.
For neighboring vectors, the $n$-sample KL divergence is at most
$Cna^2 2^{-j(2s+d)}\le 1/2$ for sufficiently small fixed $a$.
The time and noise draws and any independent randomization of the
estimator contribute a common product factor to the observation laws. The total
variation distances between neighboring laws are therefore unchanged,
and the same Assouad argument gives the expected
$W_1$ lower bound $ca2^{-j(s+1)}$ for randomized estimators.
Projection onto $\mathcal K$ cannot increase the $W_1$ distance to any
probability measure supported on $\mathcal K$. The $W_1$ lower bound
therefore applies to all estimators
in the proposition, and $W_2\ge W_1$ gives the desired conclusion.
\end{proof}

\section{Velocity regularity and Wasserstein stability}
\label{sec:posterior}

The density assumptions control the expansion of the population velocity,
even when its contracting derivatives diverge near the support boundary.
We then use a one-sided bound on the candidate field to control
Wasserstein error by the regression errors on the time blocks.

\subsection{One-sided regularity of the velocity}
\label{subsec:one-sided-regularity}

\begin{figure}[!t]
 \centering
 \includegraphics[width=.98\linewidth]{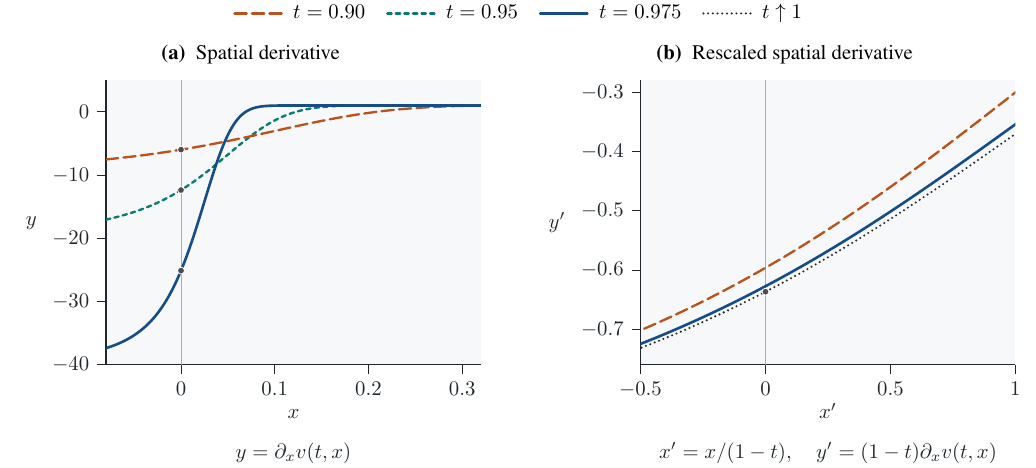}
 \caption{Boundary contraction for the uniform target on $[0,1]$.
 The finite-time curves follow from \eqref{eq:cov-identity}.
 The negative derivatives near the left boundary $x=0$ in (a)
 indicate contraction.
 In (b), the rescaled derivative at $x^\prime=0$ tends to a finite
 negative limit as $t\uparrow1$, so the contraction rate grows
 like $(1-t)^{-1}$.}
 \label{fig:tit-boundary-contraction}
\end{figure}

Smoothness inside the support does not prevent a boundary layer in
the velocity. For the uniform density on $[0,1]$ and $0<t<1$, the
conditional law of $tY/(1-t)$ given $X_t=0$ is standard normal truncated
to $[0,t/(1-t)]$. Its variance converges to $1-2/\pi$ as $t\uparrow1$.
The covariance identity \eqref{eq:cov-identity} then gives
\[
 \lim_{t\uparrow1}(1-t)\partial_xv(t,0)=-\frac{2}{\pi}\approx -0.637.
\]
As $t\uparrow1$, contraction at the left boundary becomes stronger
because $\partial_xv(t,0)\to-\infty$.
Such contraction does not increase the one-sided expansion bound.
Fig.~\ref{fig:tit-boundary-contraction} shows the transition at the
left boundary on the spatial scale $1-t$. For the uniform law on the
cube, the posterior factors across coordinates. The same half-normal
calculation applies to the normal derivative on the faces $x_i=0$ and
$x_i=t$ of the scaled cube $t\mathcal K$.

If the smoothness assumption on the potential in Zhou and Liu~\cite{zhou2025error}
is imposed on the support, the uniform density satisfies it with a
constant potential. The normal derivative above then contradicts the
uniform two-sided Lipschitz bound in their Lemma~1.4, on which their
Theorem~1.7 relies. The covariance lower bound in their Lemma~D.8,
applied in \cite[eq.~(69)]{zhou2025error}, omits the boundary terms
in integration by parts for a truncated posterior.

The posterior covariance is compared with that of a Gaussian restricted
to the cube. The following estimates also provide the moment control
used in the local analytic construction.

\begin{lemma}[Truncated Gaussian moments]
\label{lem:truncated-gaussian}
Let $\nu=\nu_{z,\sigma}$ be the restriction of $N(z,\sigma^2I_d)$ to
$\mathcal{K}=[0,1]^d$, normalized to have mass one, where $z\in\R^d$ and
$\sigma>0$. Write $\bar y=\E_\nu Y$. Then
\begin{equation*}
 \Cov_\nu(Y)\preceq\sigma^2I_d,\qquad  \E_\nu\|Y-\bar y\|_2^q\le C_{d,q}\sigma^q,\qquad q>0.
\end{equation*}
\end{lemma}

The proof is given in Appendix~\ref{app:truncated-gaussian}.

\Needspace{8\baselineskip}
\begin{proposition}[Spatial derivatives and one-sided expansion]
\label{prop:lipschitz-osl}
Let $p$ be a probability density supported on $\mathcal K$ with
$0<\kappa_0\le p\le M_0$ on $\mathcal K$.
For every $0\le t<1$, the velocity $v_p(t,\cdot)$ is smooth,
its Jacobian is symmetric, and
\begin{equation}\label{eq:bounded-density-spatial}
 \|D_xv_p(t,x)\|_{\op}\le\frac{C}{1-t},\qquad x\in\R^d,
\end{equation}
where $C$ depends only on $d,\kappa_0,M_0$.
If in addition $\Lip(p|_{\mathcal K})\le H$, then
\begin{equation}
 \label{eq:lipschitz-osl}
 \lambda_{\max}(D_xv_p(t,x))\le C_0,\qquad
 0\le t<1,\quad x\in\R^d.
\end{equation}
The constant $C_0\ge1$ depends only on $d,\kappa_0,M_0,H$.
\end{proposition}

\begin{proof}
Write $a=1-t$. Differentiating the Gaussian kernel gives
\begin{equation}\label{eq:cov-identity}
 v(t,x)=\frac{\E[Y\mid X_t=x]-x}{a},\qquad  D_xv(t,x)=\frac{t}{a^3}\Cov(Y\mid X_t=x)-\frac1a I_d.
\end{equation}
These formulas also show smoothness and symmetry. When $t\le1/2$,
the bounded support gives a uniform posterior covariance bound,
which proves both assertions on this interval.

For $t\ge1/2$, set $\sigma=a/t\le1$ and $z=x/t$. The true posterior
is obtained by weighting $\nu=\nu_{z,\sigma}$ by $p$, with density ratio
at most $M_0/\kappa_0$. Let $\bar y=\E_\nu Y$. The posterior covariance
matrix is bounded above by the second moment matrix about $\bar y$, so
\[
 \Cov_p(Y\mid X_t=x)
 \preceq\E_p[(Y-\bar y)(Y-\bar y)^\top\mid X_t=x]
 \preceq\frac{M_0}{\kappa_0}\Cov_\nu(Y)
 \preceq\frac{M_0}{\kappa_0}\sigma^2I_d.
\]
Consequently,
\[
 -\frac1aI_d\preceq D_xv(t,x)
 \preceq\left\{\frac{M_0}{\kappa_0ta}-\frac1a\right\}I_d
 \preceq\frac{2M_0}{\kappa_0a}I_d,
\]
which proves \eqref{eq:bounded-density-spatial}.

Under the additional Lipschitz assumption, let
\[
 \Delta=Y-\bar y,\qquad  c_p=\E_\nu p(Y)\ge\kappa_0,\qquad  \varrho(Y)=p(Y)-p(\bar y).
\]
The point $\bar y$ belongs to $\mathcal{K}$, so $|\varrho(Y)|\le H\|\Delta\|_2$.
The covariance under the weighted posterior satisfies the exact
identity
\begin{align}
 \Cov_p(Y\mid X_t=x)
 ={}&\Cov_\nu(Y)
 +\frac{\E_\nu[\Delta\Delta^\top \varrho]
       -\Cov_\nu(Y)\E_\nu \varrho}{c_p}
 \notag\\
 &-\frac{(\E_\nu\Delta \varrho)(\E_\nu\Delta \varrho)^\top}{c_p^2}.
 \label{eq:cov-perturbation}
\end{align}
The last term is negative semidefinite. Lemma
\ref{lem:truncated-gaussian} bounds the operator norm of the middle
term by $C_dH\kappa_0^{-1}\sigma^3$. Hence
\begin{equation}\label{eq:cov-lipschitz}
 \Cov_p(Y\mid X_t=x)
 \preceq\sigma^2\{1+C_dH\kappa_0^{-1}\sigma\}I_d.
\end{equation}
In the upper bound for $D_xv$, the leading covariance term cancels
the singular part of the negative drift in \eqref{eq:cov-identity},
since $t\sigma^2/a^3-1/a=1/t$. We obtain
\[
 D_xv(t,x)\preceq
 \left\{\frac1t+C_d\frac{H}{\kappa_0}
                   \frac1{t^2}\right\}I_d.
\]
Since $t\ge1/2$, this proves \eqref{eq:lipschitz-osl}.
\end{proof}

The unit coefficient in the leading term of \eqref{eq:cov-lipschitz}
is essential to this calculation. Replacing that term by $C\sigma^2I_d$
with a fixed $C>1$ would leave a positive term of order $(1-t)^{-1}$.

For comparison, \eqref{eq:lipschitz-osl} on $[1/2,1)$ also follows
from St{\'e}phanovitch~\cite[Theorem~1]{stephanovitch2026lipschitz}.
Write $p=e^{-u+b}$ with $u(x)=\|x\|_2^2/2$ on $\mathcal K$ and
$u=+\infty$ elsewhere. On $\mathcal K$, $b=\log p+u$ admits a
Lipschitz extension. For the law of $tY$, the convex part has
curvature $t^{-2}$ and the perturbation has Lipschitz constant
$O(t^{-1})$. The bounded density ratio relative to the truncated
Gaussian posterior gives the variance bound in Assumption~5 of
\cite{stephanovitch2026lipschitz} with $L_t=O(t^{-1})$.
Applying that theorem with $\beta=\xi=1$ and noise standard deviation
$1-t$ gives the uniform upper bound.

\textit{Weaker continuity assumptions.}
For $d\ge1$, let $p$ be a continuous density on $\mathcal K$ with
$0<\kappa_0\le p\le M_0$. Let
$\omega(r)=\sup\{|p(x)-p(y)|:x,y\in\mathcal K,\ \|x-y\|_2\le r\}$
be its modulus of continuity. For $t\ge1/2$, subdividing the segment
from $\bar y$ to $Y$ gives
$|\varrho(Y)|\le(1+\|\Delta\|_2/\sigma)\omega(\sigma)$.
By Lemma~\ref{lem:truncated-gaussian} with $q=1,2,3$, both
$\E_\nu[\Delta\Delta^\top\varrho]$ and $\Cov_\nu(Y)\E_\nu\varrho$
have operator norm at most $C_d\sigma^2\omega(\sigma)$. Since
$c_p\ge\kappa_0$ and the last term in \eqref{eq:cov-perturbation}
is negative semidefinite, we obtain from that identity and \eqref{eq:cov-identity}
\[
 \Cov_p(Y\mid X_t=x)\preceq\sigma^2\{1+C_d\kappa_0^{-1}\omega(\sigma)\}I_d,
 \qquad
 \lambda_{\max}(D_xv(t,x))\le\frac1t+
 \frac{C_d\,\omega(\sigma)}{\kappa_0 t(1-t)}.
\]
Since $dt/[t(1-t)]=-d\sigma/\sigma$ and expansion is bounded for
$t\le1/2$, the Dini condition $\int_0^1\omega(r)\,dr/r<\infty$
gives a time-integrable expansion bound.

In particular, let $\mathcal P_{\beta,H}$ consist of probability
densities on $\mathcal K$ with $p\ge\kappa$ and $\omega(r)\le Hr^\beta$,
where $0<\kappa\le1$, $0<\beta\le1$ and $H\ge0$.
Integration gives $p\le1+Hd^{\beta/2}$, and
$\mathcal P_s\subseteq\mathcal P_{1,H}$ for $H$ depending on $d,M_s$.
For $p\in\mathcal P_{\beta,H}$, Proposition~\ref{prop:lipschitz-osl}
gives spatial smoothness and symmetry of the Jacobian. For $1/2\le t<1$,
$\omega(\sigma)/[t(1-t)]\le H(1-t)^{\beta-1}/t^{1+\beta}$.
Combining these bounds yields, for $0\le t<1$ and $x\in\R^d$,
\[
 \lambda_{\max}(D_xv(t,x))\le\ell_v(t):=C_0\{1+(1-t)^{\beta-1}\},
 \qquad \|D_xv(t,x)\|_{\op}\le C_0/(1-t).
\]
Here $C_0\ge1$ depends only on $d,\beta,\kappa,H$ and
$\int_0^1\ell_v(t)\,dt=C_0(1+1/\beta)$.

\subsection{Wasserstein stability}
\label{subsec:wasserstein-stability}

To compare the generated distribution with the target, we first identify the
marginals of the population flow up to time one.

\begin{lemma}[Existence of the population flow]
\label{lem:true-flow}
For any probability density $p$ supported on $\mathcal{K}$, the ODE driven by
$v_p$, initialized with a standard Gaussian, has a
unique solution on every interval $[0,t_*]$ with $t_*<1$. Its marginal
law at time $t$ is $P_t$. The solution has an $L^2$ limit as
$t\uparrow1$, and this limit has law $P$.
\end{lemma}

Appendix~\ref{app:population-flow} proves the lemma.

We evaluate the velocity error along the population flow, whose marginals
coincide with the interpolation laws.

\begin{proposition}[Wasserstein error under one-sided expansion]
\label{prop:osl-transfer}
Let $p$ be a density supported on $\mathcal{K}=[0,1]^d$. Suppose that
$f$ is bounded and Borel measurable and is globally Lipschitz in space
uniformly in time.
Assume that for some nonnegative integrable function $\bar\ell$,
\[
 \begin{gathered}
 \langle f(t,x)-f(t,y),x-y\rangle
 \le\bar\ell(t)\|x-y\|_2^2,
 \qquad t\in[0,1],\quad x,y\in\R^d.
 \end{gathered}
\]
Then the exact flow in \eqref{eq:learned-flow} satisfies
 \begin{equation}\label{eq:osl-risk-transfer}
 W_2(P^f,P)
 \le\exp\left(\int_0^1\bar\ell(t)\,dt\right)
       \int_0^1\|f(t,\cdot)-v_p(t,\cdot)\|_{L^2(p_t)}\,dt.
\end{equation}
In terms of the weighted sum $\mathcal S(f)$ in \eqref{eq:weighted-risk},
\begin{equation}
 \label{eq:osl-block-transfer}
 W_2(P^f,P)\le C\exp\left(\int_0^1\bar\ell(t)\,dt\right)
 \left\{\mathcal S(f)
       +\delta(\|f\|_{\infty,2}+1)\right\},
\end{equation}
where $C$ depends only on $d$.
For a measurable random field $f$ independent of the initial state
and satisfying these assumptions almost surely, both bounds hold conditionally on $f$.
\end{proposition}

\begin{proof}
The bounded, Borel measurable field $f$ is uniformly Lipschitz in
space, so its ODE has a unique absolutely continuous Carath\'eodory
solution on $[0,1]$.
By Lemma~\ref{lem:true-flow}, the true velocity generates a process
$\bar X_t$ with marginals $P_t$ and an $L^2$ limit $\bar X_1$ with
law $P$.
Start the candidate flow $X_t^f$ from the same Gaussian initial
variable as $\bar X_t$. For $\Delta X_t=X_t^f-\bar X_t$, write, almost
everywhere on $[0,1)$,
\[
 \frac{d}{dt}\Delta X_t
 =\bigl[f(t,X_t^f)-f(t,\bar X_t)\bigr]
  +\bigl[f(t,\bar X_t)-v(t,\bar X_t)\bigr].
\]
The one-sided bound on $f$ controls the first difference, while the
residual is evaluated along the true flow. For $a>0$ and $0<t_*<1$, set
$\phi_a(t)=(\|\Delta X_t\|_2^2+a^2)^{1/2}$ on $[0,t_*]$.
The chain rule and $\bar\ell(t)\ge0$ give, almost everywhere,
\[
 \phi_a'(t)\le\bar\ell(t)\phi_a(t)
       +\|f(t,\bar X_t)-v(t,\bar X_t)\|_2.
\]
Apply Gr\"onwall's inequality with $\phi_a(0)=a$ and let $a\downarrow0$.
Minkowski's inequality and $\bar X_t\sim P_t$ then give
\[
 \|\Delta X_{t_*}\|_{L^2}
 \le e^{\int_0^{t_*}\bar\ell(u)\,du}
       \int_0^{t_*}\|f(t,\cdot)-v(t,\cdot)\|_{L^2(p_t)}\,dt.
\]
The boundedness of $f$ gives $X_{t_*}^f\to X_1^f$ in $L^2$, and
Lemma~\ref{lem:true-flow} gives $\bar X_{t_*}\to\bar X_1$ in $L^2$.
Letting $t_*\uparrow1$ in this coupling proves \eqref{eq:osl-risk-transfer}.

On each interval $I_j$ in \eqref{eq:time-blocks}, weighted
Cauchy--Schwarz gives
\begin{align*}
 \int_{I_j}\|f(t,\cdot)-v(t,\cdot)\|_{L^2(p_t)}\,dt
 &\le \mathcal E_j(f)^{1/2}
             \left(\int_{I_j}(1-t)\,dt\right)^{1/2}\\
 &=\sqrt{3/2}\,w_j\mathcal E_j(f)^{1/2}.
\end{align*}
On the final interval, conditional Jensen's inequality gives
$\|v(t,\cdot)\|_{L^2(p_t)}\le(\E\|U\|_2^2)^{1/2}\le C_d$.
Hence
\[
 \int_{1-\delta}^1
       \|f(t,\cdot)-v(t,\cdot)\|_{L^2(p_t)}\,dt
 \le\delta(\|f\|_{\infty,2}+C_d).
\]
These estimates prove \eqref{eq:osl-block-transfer}. The same argument
applies conditionally on $f$ since the independent initial state remains
standard Gaussian. If admissible fields $f_k$ converge uniformly
to an admissible field $f$, couple their flows using the same initial
variable. The spatial Lipschitz bound of $f$ and Gr\"onwall's inequality give
\[
 \sup_{0\le t\le1}\|X_t^{f_k}-X_t^f\|_2
 \le e^{\Lip_x(f)}\|f_k-f\|_{\infty,2}.
\]
Thus the terminal law is continuous in $W_2$ with respect to the uniform
norm on the fields. If $f$ is Borel measurable in this norm, its
conditional terminal law and $W_2$ error are measurable.
\end{proof}

The time integral in \eqref{eq:osl-risk-transfer} explains the gain
over a bound based on the global $L^2$ norm. For $p\in\mathcal P_s$, let
$g_h$ be the comparison density in Proposition~\ref{hs:surrogate}.
Choose a dyadic mesh width $h=2^{-j_h}$ with $j_h\ge2$ and $\delta<h\le h_0$.
On the union $I=[1-h,1-\delta]$ of the blocks with $\delta_j\le h$, set
\[
 e(t)=\|v_{g_h}(t,\cdot)-v_p(t,\cdot)\|_{L^2(p_t)}.
\]
Relative entropy dissipation gives $\int_I e(t)^2\,dt/(1-t)\le Ch^{2s}$,
as shown in Section~\ref{hs:density-section}. Since $1-t\le h$ on $I$,
\[
 \|e\|_{L^2(I,dt)}\le Ch^{s+1/2},\qquad
 \int_I e(t)\,dt\le |I|^{1/2}\|e\|_{L^2(I,dt)}\le Ch^{s+1}.
\]
The last term in \eqref{eq:osl-block-transfer} accounts separately for
the frozen interval.

Verine et al.~\cite[Th.~8]{verine2023expressivity} give a total variation
lower bound for bi-Lipschitz normalizing flows. For the exact flow
and its RK discretization, we bound $W_2$ from below by tracking how
much of the initial separation between trajectories is preserved.

\begin{proposition}[Lower bound under a two-sided Lipschitz constraint]
\label{prop:fixed-full-lipschitz}
Let $d\ge1$, let $P$ be supported on $\mathcal K=[0,1]^d$, and let
$G\sim N(0,I_d)$. Suppose $f$ is Borel measurable, $\Lip_x(f)\le L$
and $\int_0^1\|f(t,0)\|_2\,dt<\infty$. Let $Q$ be the law at time
$t_*\in[0,1]$ of the flow of $f$ started at $G$. Then
\begin{equation}\label{eq:fixed-lip-obstruction}
 W_2^2(Q,P)\ge
 \E\left[\left(e^{-L}\|G\|_2-\tfrac{\sqrt d}{2}\right)_+^2\right]>0.
\end{equation}
For an explicit RK method on a finite partition of $[0,t_*]$, replace $e^{-L}$ by
$e^{-C_{\mathrm{rk}}L}$ if all stage fields are $L$-Lipschitz in space and
each step satisfies $\Delta L\le c_{\mathrm{rk}}$, with positive constants
depending only on the fixed tableau. For a random partition independent
of $G$, the bound holds for the mixture law if these conditions hold
almost surely and the output has finite second moment.
\end{proposition}

For random $f$, the bound holds conditionally on $f$ when the initial
state, the grid, and $f$ are mutually independent.
For the exact flow, the lower bound imposes a necessary condition on
the Lipschitz budget for polynomial convergence. Fix $d$ and suppose $\Lip_x(\hat f)\le L^{(n)}$ almost
surely for a deterministic budget $L^{(n)}$. Then
\[
 \E W_2(P^{\hat f},P)=O(n^{-\eta})\quad\text{for some }\eta>0
 \quad\Longrightarrow\quad
 L^{(n)}\ge\tfrac12\log\log n-O(1).
\]
Appendix~\ref{app:population-flow} proves both claims.

\section{Neural approximation with one-sided Lipschitz control}
\label{sec:osl-network}

The Wasserstein bound in \eqref{eq:osl-block-transfer} depends on
$\mathcal S(f)$ and the time integral of the one-sided Lipschitz
coefficient of $f$. We construct a network class that satisfies the
expansion constraint and contains, for each $p\in\mathcal P_s$, a
velocity field with small $\mathcal S(f)$ and controlled network size.

\subsection{Overview of the approximation strategy}
\label{sec:approximation-overview}

\begin{figure}[t]
 \centering
 \includegraphics[width=.98\linewidth]{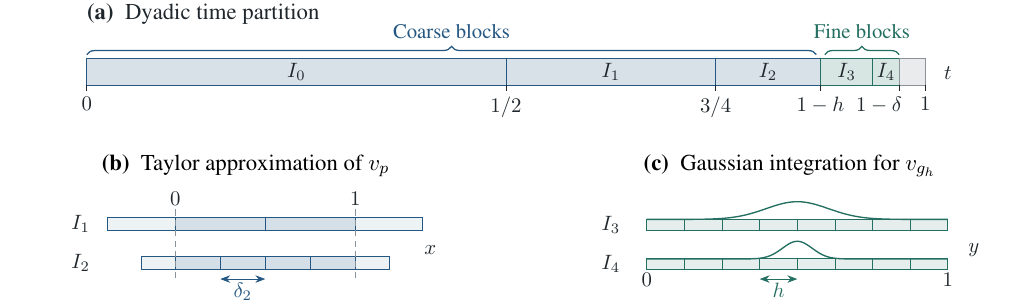}
 \caption{Time partition and spatial grids.
 (a) Dyadic time partition drawn to scale for $h=2^{-3}$ and $\delta=2^{-5}$.
 The last branch is held fixed in time on $[1-\delta,1]$.
 The bars in (b) and (c) show spatial grids for the indicated time blocks.
 The labels $0$ and $1$ mark the endpoints of the target support.
 (b) The Taylor grid on the moving approximation region is refined across
 the coarse blocks shown. On $I_2$, the arrow marks a cell of width comparable to $\delta_2$.
 (c) The curves show how the Gaussian kernel narrows over the fixed density grid.}
 \label{fig:tit-time-approximation}
\end{figure}

On each time block $I_j$, we constrain the ambient class $\mathcal N$
of deep ReLU networks to obtain the core class $\mathcal G_j$.
Extending these networks to the whole space gives the branch class
$\mathcal F_j$. The product of the branch classes forms
the training class $\mathcal F^{(s)}_{h,A,\delta,\epsilon}$ used in
\eqref{eq:raw-erm}. Fig.~\ref{fig:tit-time-approximation} shows the
time partition and the two spatial grids used in the construction.

\suppressfloats[t]

\Needspace{5\baselineskip}
\textit{Time partition.}
On each dyadic block $I_j$, the noise scale varies by only a factor
of two (Fig.~\ref{fig:tit-time-approximation}(a)). A separate branch
can therefore use a spatial Lipschitz budget suited to that scale.
In $\mathcal S(f)$ the length $w_j$ weights $\mathcal E_j(f)^{1/2}$.
The frozen interval contributes separately in \eqref{eq:osl-block-transfer}.

\smallskip
\textit{Spatial approximation at coarse and fine noise scales.}
We approximate on the moving cube $Q_{A,t}$ in \eqref{eq:tube},
obtained by enlarging the fixed target cube $\mathcal K$ by $A(1-t)$
on both sides in each coordinate. It contains $X_t$ whenever
$\|Z\|_\infty\le A$.
On coarse blocks $\delta_j>h$, we construct the approximating networks
from local Taylor expansions of $v_p$ in space and time.
After the early-time block $I_0$, the spatial cells have width of
order $\delta_j$ (Fig.~\ref{fig:tit-time-approximation}(b)).
Continuing to refine the grid at this rate would make the number
of cells on the support grow as $\delta_j^{-d}$.

On fine blocks $\delta_j\le h$, we use a fixed density grid of width $h$
(Fig.~\ref{fig:tit-time-approximation}(c)). We construct a piecewise polynomial comparison density
$g_h$ that approximates $p$ uniformly on $\mathcal K$ to order $h^s$.
The integrals defining $v_{g_h}$ reduce to
truncated Gaussian moments in each coordinate.
The networks approximate these moments and the
products and ratios needed to recover the velocity. The two constructions
give the scale-dependent term $(\delta_j\vee h)^{-d}$ in the
size bound for each branch, up to logarithmic factors.
The comparison networks on all fine blocks use the same $g_h$, so
$\KL(p\|g_h)$ controls the cumulative velocity error due
to density approximation.

\Needspace{13\baselineskip}
\smallskip
\textit{Approximation with first-order control.}
Both $v_p$ and $v_{g_h}$ satisfy uniform one-sided expansion bounds.
For $g_h$, we join the polynomial pieces continuously and keep its
Lipschitz constant and density bounds on the cube uniform in $h$,
with a strictly positive lower bound. On each approximation region,
we control the error of the core network in the uniform norm and
in the spatial Lipschitz seminorm. The seminorm bound transfers the
one-sided expansion estimate to the core. The full spatial Lipschitz
budget for the core is of order $\delta_{j+1}^{-1}$ on $I_j$,
which accommodates the boundary contraction in
Fig.~\ref{fig:tit-boundary-contraction}.

\smallskip
\textit{Extension to the whole space.}
The core constraints hold on $Q_{A,t}$, whereas flow stability
requires an expansion bound on all of $\R^d$.
Spatial projection alone can introduce positive expansion.
We therefore combine projection with linear damping outside
$Q_{A,t}$ and output clipping. This extension leaves the core
unchanged on the approximation region and gives every branch in
$\mathcal F_j$ a global expansion bound.
We allow the extension to add at most $1/J$ to the time integral
of the expansion bound on each dyadic block $I_j$ and another $1/J$
on the frozen interval. The assembled field thus has an expansion
envelope with uniformly bounded time integral. Bounded outputs and
Gaussian tails control the regression error outside $Q_{A,t}$.

Sections~\ref{sec:local-analytic}--\ref{sec:extension-assembly} give the
construction and proof of Theorem~\ref{hs:stable-approximation}.

\subsection{Constrained deep ReLU networks and approximation bounds}
\label{sec:network-class}

\textit{Constrained core networks.}
For a spatial tail threshold $A\ge1$, define the moving cubes
\begin{equation}\label{eq:tube}
 Q_{A,t}=[-A(1-t),1+A(1-t)]^d,\qquad 0\le t<1.
\end{equation}
Since $Y\in\mathcal K$, the interpolation $X_t=tY+(1-t)Z$ satisfies
$\{X_t\notin Q_{A,t}\}\subseteq\{\|Z\|_\infty>A\}$.

For a closed interval $I=[\underline t,\overline t]\subset[0,1)$ with
$\underline t<\overline t$, define
the approximation domain
\[
 \mathcal D_{I,A}=\{(t,x):t\in I,\ x\in Q_{A,t}\}.
\]
The cubes $Q_{A,t}$ shrink as $t$ increases, and $\mathcal D_{I,A}$ is compact and convex.
Let $\mathcal N(\mathsf{L},\mathsf{W},\mathsf{S},\mathsf{B})$ denote the
class of feedforward ReLU networks from $\R^{d+1}$ to $\R^d$ with depth
at most $\mathsf{L}$, hidden layer widths at most $\mathsf{W}$, size at
most $\mathsf{S}$, and parameter magnitudes at most $\mathsf{B}$.
Depth counts affine layers, including the output layer, and size counts
nonzero scalar weights and biases. The hidden layers use ReLU activations
and the output layer is affine.
We allow all sparsity patterns consistent with these budgets. Each
selected weight or bias may vary continuously within its prescribed
interval.

\begin{definition}[Constrained core class]
\label{def:osl-core}
Given positive constants $B_0,L_x$ and a nonnegative expansion
envelope $\ell_0$ on $I$, let
$\mathcal G
 =\mathcal G(\mathsf{L},\mathsf{W},\mathsf{S},\mathsf{B};\,B_0,L_x,\ell_0,I,A)$
consist of the networks $G\in\mathcal N(\mathsf{L},\mathsf{W},\mathsf{S},\mathsf{B})$ satisfying
\begin{gather*}
 \sup_{(t,x)\in\mathcal D_{I,A}}\|G(t,x)\|_\infty\le B_0,\\
 \|G(t,x)-G(t,y)\|_2\le L_x\|x-y\|_2,\qquad x,y\in Q_{A,t},\\
 \langle G(t,x)-G(t,y),x-y\rangle\le\ell_0(t)\|x-y\|_2^2,
 \qquad x,y\in Q_{A,t}.
\end{gather*}
The spatial inequalities hold for every $t\in I$.
\end{definition}

\textit{Extension to the whole space.}
For a rectangle $Q$, let $\Pi_Q$ denote coordinatewise projection onto $Q$.
In particular, $\Pi_I(t)=\min\{\overline t,\max\{t,\underline t\}\}$.
For fixed $a_0>0$, $B>B_0$, and damping coefficient $\gamma\ge L_x^2/(4a_0)$, define
\begin{equation}\label{eq:final-osl-network}
 F_G(t,x)=\clip_B\left[
 G\bigl(\Pi_I(t),\Pi_{Q_{A,\Pi_I(t)}}x\bigr)
 -\gamma\bigl\{x-\Pi_{Q_{A,\Pi_I(t)}}x\bigr\}
 \right],\qquad G\in\mathcal G.
\end{equation}
The extension satisfies $F_G(t,x)=G(\Pi_I(t),x)$ for $x\in Q_{A,\Pi_I(t)}$
and has a one-sided expansion bound of $\ell_0(\Pi_I(t))+a_0$ on $\R^d$
(see Lemma~\ref{lem:bounded-osl-extension}).
For fixed extension parameters, define the branch class
$\mathcal F=\{F_G:G\in\mathcal G\}$.

\textit{Network budgets and time-dependent branches.}
Fix the density class $\mathcal P_s$ in \eqref{hs:density-class}, with
$s\ge1$, and let $h_0$ be the mesh threshold in Proposition~\ref{hs:surrogate}.
Take $h=2^{-j_h}\le h_0$ for a positive integer $j_h$,
$\delta=2^{-J}\le h/2$, $A\ge1$, and $0<\epsilon\le1/2$.
For each block $I_j$, define
\[
 \mathcal V_j=\underbrace{(\delta_j\vee h)^{-d}}_{\text{spatial resolution}}
              +\underbrace{(A+1)^{d+1}}_{\text{size of the approximation region}}.
\]
Set
\begin{equation}
 \Lambda=1+(A+1)^2-\log(h\delta\epsilon).
 \label{hs:complexity-scale}
\end{equation}
By Propositions~\ref{prop:lipschitz-osl} and~\ref{hs:surrogate}, we can
fix a common expansion bound $C_s$ for $v_p$ and $v_{g_h}$.
After fixing $h_0$ and $C_s$, choose
$C_*$ sufficiently large for the approximation bounds below. These
constants depend only on the fixed density class. The core budgets are
\begin{equation}\label{hs:network-budgets}
 \begin{gathered}
 \mathsf{S}_j=\mathsf{W}_j=\left\lceil C_*\mathcal V_j\Lambda^{d+3}\right\rceil,\\
 \mathsf{L}=\left\lceil C_*\Lambda^2\right\rceil,\qquad  \mathsf{B}=e^{C_*\Lambda}.
 \end{gathered}
\end{equation}
On $\mathcal D_{I_j,A}$, the comparison velocities have norms bounded
by $C(A+1)$ and spatial derivatives bounded by $C/\delta_{j+1}$.
Set $B_0=C_*A$ and $L_{x,j}=C_*/\delta_{j+1}$. To allow for
approximation error, we set the one-sided expansion bound for the core
to $C_s+1$ and define
\[
 \mathcal G_j=
 \mathcal G(\mathsf{L},\mathsf{W}_j,\mathsf{S}_j,\mathsf{B};\,B_0,L_{x,j},C_s+1,I_j,A).
\]
Extend each core in $\mathcal G_j$ by \eqref{eq:final-osl-network}
with $\ell_0(t)=C_s+1$ and $B=2B_0$ to obtain the branch class
$\mathcal F_j$. Since $|I_j|=\delta_{j+1}$, choosing
$a_{0,j}=1/(J\delta_{j+1})$ and $\gamma_j=L_{x,j}^2/(4a_{0,j})$
adds $1/J$ to the integrated expansion bound on $I_j$.
The product class $\mathcal F^{(s)}_{h,A,\delta,\epsilon}
=\prod_{j=0}^{J-1}\mathcal F_j$ allows separate empirical minimization
on each $\widetilde I_j$. A tuple $f=(f_0,\ldots,f_{J-1})$ defines the field
\[
 f(t,x)=
 \begin{cases}
 f_j(t,x),&1-\delta_j\le t<1-\delta_{j+1},\quad 0\le j<J,\\
 f_{J-1}(1-\delta,x),&1-\delta\le t\le1.
 \end{cases}
\]
The field may jump at switching times. Its common expansion envelope is
\begin{equation}\label{eq:product-expansion-envelope}
 \begin{gathered}
 \bar\ell(t)=C_s+1+
 \begin{cases}
 (J\delta_{j+1})^{-1},&1-\delta_j\le t<1-\delta_{j+1},\quad 0\le j<J,\\
 (J\delta)^{-1},&1-\delta\le t\le1,
 \end{cases}\\
 \int_0^1\bar\ell(t)\,dt=C_s+2+J^{-1}\le C_s+3.
 \end{gathered}
\end{equation}

\begin{theorem}[Approximation in the product network class]
\label{hs:stable-approximation}
All constants in the construction and the bounds below can be chosen
uniformly over $p\in\mathcal P_s$. For each such $p$, let $g_h$ be the
comparison density constructed in Proposition~\ref{hs:surrogate}.
There is a tuple
$f_{h,p}=(f_{h,p,0},\ldots,f_{h,p,J-1})\in\mathcal F^{(s)}_{h,A,\delta,\epsilon}$
such that, for every $0\le j<J$,
\begin{equation}\label{eq:approximation-risk-with-surrogate}
 \mathcal E_j(f_{h,p})\le C\left\{\epsilon^2+(A^2+1)e^{-cA^2}
        +\Ind_{\{\delta_j\le h\}}\mathcal E_j(v_{g_h})\right\}.
\end{equation}
In particular, the integrated squared error in \eqref{eq:block-risk} satisfies
\begin{equation}
 \mathcal E_j(f_{h,p})\le
 C\left\{\Ind_{\{\delta_j\le h\}}h^{2s}
       +\epsilon^2+(A^2+1)e^{-cA^2}\right\}.
 \label{hs:approximation-risk}
\end{equation}
Every tuple in this class satisfies
\begin{equation}
 \begin{gathered}
 \sup_{j,t,x}\|f_j(t,x)\|_2\le C(A+1),\qquad  \Lip_x(f_j)\le CJ/\delta_{j+1},\qquad  \Lip_x(f)\le CJ/\delta,\\
 \langle f(t,x)-f(t,y),x-y\rangle
 \le\bar\ell(t)\|x-y\|_2^2,
 \qquad t\in[0,1],\quad x,y\in\R^d.
 \end{gathered}
 \label{hs:class-bounds}
\end{equation}
The size and width of branch $j$ are at most $C\mathcal V_j\Lambda^{d+3}$, its depth is at most $C\Lambda^2$, and its parameter magnitudes are at most $e^{C\Lambda}$.
The total number of nonzero parameters in all branches is at most
\begin{equation}
 C\Lambda^{d+3}\sum_{j=0}^{J-1}\mathcal V_j
 \le CJ\{h^{-d}+(A+1)^{d+1}\}\Lambda^{d+3}.
 \label{eq:product-network-size}
\end{equation}
\end{theorem}

Under Corollary~\ref{cor:auxiliary-budget}, $h\asymp\tau_n^{1/(2s+d)}$,
$r_{n,N}\asymp h^{s+1}$ and $\delta\asymp h^{s+1}/\sqrt{L_{n,N}}$.
If we applied Theorem~\ref{thm:analytic-network} on every block,
the sum $\sum_j w_j^{-d}\asymp\delta^{-d}$ would give an upper bound
of $\widetilde O(n^{(s+1)d/(2s+d)})$ on the total number of nonzero
parameters. The fixed density grid on fine blocks reduces this bound to
$\widetilde O(h^{-d})=\widetilde O(n^{d/(2s+d)})$.

\subsection{Local analytic approximation of the velocity}
\label{sec:local-analytic}

Gao and Jiao~\cite[Prop.~3.1]{gao2026analytic} establish joint analyticity
of the conditional mean of the Gaussian noise at spatial centers
in $\mathcal K$.
For $1/3\le t<1$, we obtain a common radius proportional to $1-t$ in
time and space for the velocity at every $x\in\R^d$. Fix
$y_0=\Pi_{\mathcal K}(x/t)$. Under the density bounds below,
Lemma~\ref{lem:tube-analytic} gives a holomorphic extension satisfying
\[
 \left\|v_p(u,z)-\frac{y_0-z}{1-u}\right\|_2\le C,
 \qquad |u-t|<c(1-t),\quad \|z-x\|_\infty<c(1-t).
\]
The affine term in $z$ accounts for the growth away from the support.
The radius $c(1-t)$ determines the Taylor mesh
on each coarse block after $I_0$. On $I_0$, the spatial and temporal
radii on $Q_{A,t}$ are $c$ and $c/(A+1)$, respectively. The Taylor
grid therefore uses $O(A+1)$ time nodes and $O((A+1)^d)$ spatial
nodes at each time node, giving the factor $(A+1)^{d+1}$ in the network budget.

For $A\ge1$, $0<\epsilon\le1$, and a scale $0<w\le1$, define
\[
 \Lambda_w=\log\frac{C(A+1)}{w\epsilon},
\]
where $C$ is a sufficiently large fixed constant. We take $w=w_j$
on coarse blocks $I_j$ with $j\ge1$.

\begin{theorem}[Direct approximation with derivative control]
\label{thm:analytic-network}
Suppose $p$ is supported on $[0,1]^d$ and $0<\kappa_0\le p\le M_0$ there.
Let $A\ge1$ and $0<\epsilon\le1$. Take either $I=I_0=[0,1/2]$
or $I=[1-2w,1-w]$ with $0<w\le1/4$.
There is a deep ReLU network $G:\R^{d+1}\to\R^d$ whose error $E=G-v$ satisfies
\begin{align}
 \sup_{(t,x)\in\mathcal D_{I,A}}\|E(t,x)\|_2&\le\epsilon,\notag\\
 \|E(t,x)-E(u,y)\|_2&\le\epsilon\bigl(|t-u|+\|x-y\|_2\bigr),
 \label{eq:analytic-joint-error}
\end{align}
for all $(t,x),(u,y)\in\mathcal D_{I,A}$.
For $I=[1-2w,1-w]$, we can choose
$G\in\mathcal N(\mathsf{L},\mathsf{W},\mathsf{S},\mathsf{B})$
with local budgets satisfying
\begin{equation}
 \begin{gathered}
 \mathsf{S},\mathsf{W}\le C\{w^{-d}+(A+1)^d\}\Lambda_w^{d+3},\\
 \mathsf{L}\le C\Lambda_w^2,\qquad
 \mathsf{B}\le\exp\{C\Lambda_w\}.
 \end{gathered}
 \label{eq:analytic-budgets}
\end{equation}
The coefficients may depend on $p$, while the budget constants depend only
on $d,\kappa_0,M_0$ and are uniform over densities with these bounds.
For $I=I_0$, the same accuracy can be achieved
with size and width at most $C(A+1)^{d+1}\Lambda_1^{d+3}$,
depth at most $C\Lambda_1^2$, and parameter magnitudes at most
$\exp\{C\Lambda_1\}$.
If $v$ has a one-sided expansion bound of $\ell_v(t)$ in space, then,
for $t\in I$ and $x,y\in Q_{A,t}$,
\[
 \langle G(t,x)-G(t,y),x-y\rangle
 \le\{\ell_v(t)+\epsilon\}\|x-y\|_2^2.
\]
\end{theorem}

Appendix~\ref{sec:analytic} proves this result by local Taylor approximation
and a space-time partition of unity.

\subsection{Density approximation and velocity error}
\label{hs:density-section}

Let $p\in\mathcal P_s$ as in \eqref{hs:density-class}, with
$s\ge1$, $m_s=\lceil s\rceil-1$ and $\alpha=s-m_s\in(0,1]$.
We construct $g_h$ by combining local Taylor polynomials of $p$
with a nonnegative partition of unity.
Constants depend only on $d,s,\kappa,M_s$.

\begin{proposition}[Density approximation with Lipschitz control]
\label{hs:surrogate}
Let $h=1/M_h$, where $M_h\ge1$ is an integer. There is a constant
$0<h_0\le1/4$ such that, for $0<h\le h_0$, there is a probability density
$g_h$ supported on $\mathcal{K}$ satisfying
\begin{align}
 \|g_h-p\|_{\infty,\mathcal{K}}&\le Ch^s,
 \label{hs:surrogate-value}\\
 \Lip(g_h|_{\mathcal{K}})&\le C,
 \label{hs:surrogate-lip}\\
 \kappa/2\le g_h&\le2M_s\qquad\text{on }\mathcal{K}.
 \label{hs:surrogate-positive}
\end{align}
On each of the $M_h^d$ grid cubes, $g_h$ is a polynomial of total
degree at most $m_s+d$ and degree at most $m_s+1$ in each coordinate.
Its coefficients are uniformly bounded after the cell is mapped
affinely to $[0,1]^d$. In the original coordinates, their absolute
values are at most $Ch^{-(m_s+d)}$. The number of monomials per cell
depends only on $d,s$. The cell polynomials agree on their common
faces, and $g_h$ is continuous on $\mathcal{K}$.
\end{proposition}

At each mesh vertex $b$, define the Taylor polynomial of $p$ through order $m_s$ by
\[
 (\mathcal T_b p)(y)=\sum_{|\gamma|\le m_s}
 \frac{D^\gamma p(b)}{\gamma!}(y-b)^\gamma,\qquad y\in\mathcal K.
\]
Using nonnegative tensor-product nodal hats $w_b$ with $\sum_b w_b=1$, set
\[
 \tilde g_h=\sum_b w_b\,\mathcal T_b p,\qquad
 g_h=\frac{\tilde g_h}{\int_{\mathcal K}\tilde g_h}.
\]
The local Taylor error bounds and the cancellation $\sum_b\nabla w_b=0$
give a Lipschitz bound for $\tilde g_h$ independent of $h$.
The uniform error bound $Ch^s$ ensures positivity for sufficiently small $h$.
Appendix~\ref{app:density-approximation} gives the proof.

The uniform density and Lipschitz bounds in Proposition~\ref{hs:surrogate}
allow us to apply Proposition~\ref{prop:lipschitz-osl} to $g_h$. Its
velocity satisfies, uniformly in $h\le h_0$, $0\le t<1$ and $x\in\R^d$,
\[
 \lambda_{\max}(D_xv_{g_h}(t,x))\le C,\qquad
 \|D_xv_{g_h}(t,x)\|_{\op}\le C/(1-t).
\]

\textit{Cumulative velocity error.}
For $a=p,g_h$, let $m_a(\sigma,z)=\E_a[Z\mid Y+\sigma Z=z]$.
Gao and Jiao~\cite[Prop.~3.1, eq.~(22)]{gao2026analytic} bound the mean
squared difference between these predictors, evaluated under $p$ and
integrated against $d\sigma/\sigma$, by $\KL(p\|g_h)$
(see also \cite{verdu2010mismatched}). Since $X_t-Z=t(Y-Z)$,
\[
 v_p(t,x)-v_{g_h}(t,x)
 =\frac{m_{g_h}(\sigma,x/t)-m_p(\sigma,x/t)}{t},
 \qquad \sigma=(1-t)/t,\quad 0<t<1.
\]
With $dt=-t^2\,d\sigma$, the weight in \eqref{eq:block-risk} introduces
the factor $1+\sigma=1/t\le4/3$ on fine blocks. Thus
Proposition~\ref{prop:entropy-density-error} gives
\[
 \sum_{\delta_j\le h}\mathcal E_j(v_{g_h})\le2\KL(p\|g_h)\le Ch^{2s}.
\]
Cauchy--Schwarz and $\sum_{\delta_j\le h}w_j^2\le Ch^2$ now give
\begin{equation}\label{eq:fine-weighted-bias}
 \sum_{\delta_j\le h}w_j\mathcal E_j(v_{g_h})^{1/2}
 \le \left(\sum_{\delta_j\le h}w_j^2\right)^{1/2}
      \left(\sum_{\delta_j\le h}\mathcal E_j(v_{g_h})\right)^{1/2}
 \le Ch\sqrt{\KL(p\|g_h)}
 \le Ch^{s+1}.
\end{equation}

\subsection{Velocity approximation by Gaussian integration}
\label{sec:neural}

Following Fu et al.~\cite[Appendix~B]{fu2024conditional} and Gao and
Jiao~\cite[Lemma~C.1]{gao2026analytic}, we approximate the velocity
using Gaussian integrals of local polynomials. We apply the following
proposition with $g=g_h$ on each fine block.

\begin{proposition}[Velocity approximation on a density grid]
\label{prop:high-integral-network}
Fix $d$, an integer $r_0\ge0$, and positive constants $\kappa_0,M_0,C_0,\beta_0$.
Let $0<h<1/2$, and partition $[0,1]^d$ into at most $C_0h^{-d}$ axis-parallel rectangles.
Suppose that a probability density $g$ supported on $[0,1]^d$ is polynomial on each rectangle, with degree at most $r_0$ in each coordinate and coefficients in the monomial basis bounded by $C_0h^{-\beta_0}$.
Assume $\kappa_0\le g\le M_0$ on $[0,1]^d$.
For $A\ge1$, $0<\delta\le1/4$, and $0<\epsilon\le1/2$, set
\begin{equation}\label{eq:integral-complexity-scale}
 \Lambda=1+(A+1)^2-\log(h\delta\epsilon).
\end{equation}
Let $I\subset[1/3,1-\delta]$ be a closed interval of positive length.
There is a deep ReLU network $G:\R^{d+1}\to\R^d$ whose error $E=G-v_g$ satisfies
\begin{align}
 \sup_{(t,x)\in\mathcal D_{I,A}}\|E(t,x)\|_2&\le\epsilon,\notag\\
 \|E(t,x)-E(u,y)\|_2&\le\epsilon\bigl(|t-u|+\|x-y\|_2\bigr),
 \label{eq:integral-joint-error}
\end{align}
for all $(t,x),(u,y)\in\mathcal D_{I,A}$.
We can choose $G\in\mathcal N(\mathsf{L},\mathsf{W},\mathsf{S},\mathsf{B})$
with local budgets satisfying
\begin{equation}\label{eq:integral-network-budgets}
 \mathsf{S},\mathsf{W}\le Ch^{-d}\Lambda^3,\qquad  \mathsf{L}\le C\Lambda^2,\qquad  \mathsf{B}\le e^{C\Lambda}.
\end{equation}
The constants depend only on $d,r_0,\kappa_0,M_0,C_0,\beta_0$,
uniformly over the interval $I$.
The polynomial pieces of $g$ need not have matching derivatives across cell faces.
\end{proposition}

The proof is given in Appendix~\ref{app:integral-network-proof}.
For $1/3\le t<1$, write $\sigma=(1-t)/t$ and $z=x/t$.
Define the Gaussian convolution and its noise-weighted numerators by
\begin{align}
 q(z,\sigma)&=\int g(y)\sigma^{-d}\varphi_d((z-y)/\sigma)\,dy,\notag\\
 \tilde q_j(z,\sigma)&=\int\frac{z_j-y_j}{\sigma}
        g(y)\sigma^{-d}\varphi_d((z-y)/\sigma)\,dy,\qquad 1\le j\le d.
 \label{eq:integral-convolution}
\end{align}
Write $\tilde q=(\tilde q_1,\ldots,\tilde q_d)$. In the notation of
Appendix~\ref{app:entropy-dissipation}, $q(z,\sigma)=q_\sigma^g(z)$ and
$\tilde q(z,\sigma)/q(z,\sigma)=m_g(\sigma,z)=\E_g[Z\mid X_t=x]$.
Hence
\begin{equation}\label{eq:high-v-ratio}
 v_g(t,x)=\frac{x-\tilde q(z,\sigma)/q(z,\sigma)}{t}.
\end{equation}

On each cell, we expand $g$ in monomials. Each monomial's contribution
to the integrals in \eqref{eq:integral-convolution} factors into
one-dimensional Gaussian moments over the coordinate intervals of the
cell.
Lemma~\ref{lem:high-primitives} provides network approximations to these moments,
products, and reciprocals with simultaneous value and first-derivative
control. A positive lower bound for the denominator on the moving region
allows these approximations to be composed in \eqref{eq:high-v-ratio}.

\subsection{Global extension and proof of Theorem~\ref{hs:stable-approximation}}
\label{sec:extension-assembly}

\begin{figure}[!htb]
 \centering
 \includegraphics[width=.93\linewidth]{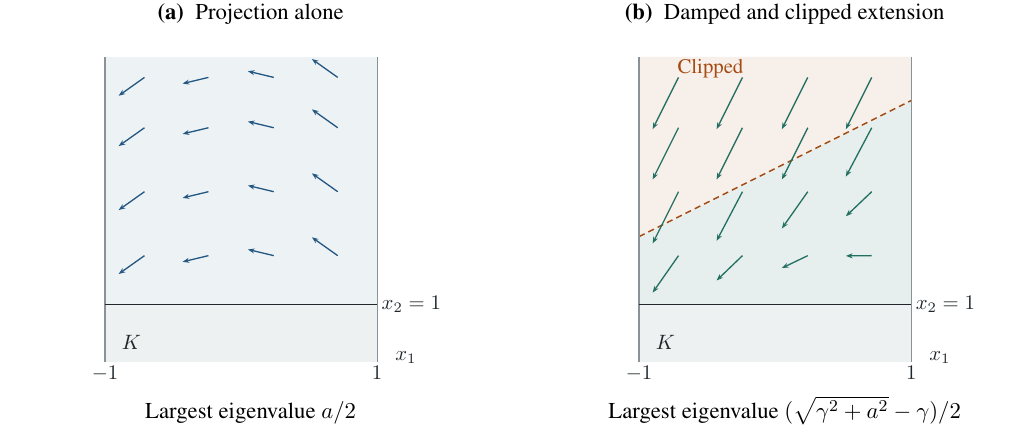}
 \caption{Projection and damped extension in the strip above the upper
 edge of $K=[-1,1]^2$ for the rotation example with $a=1$, $\gamma=2$,
 and $B=2$.
 Arrows represent velocity vectors. The eigenvalues refer to the
 symmetric part of the spatial Jacobian and, in (b), to the region below
 the line $x_2=2+x_1/2$. Above this line, the damped field is constant.}
 \label{fig:tit-damped-extension}
\end{figure}

Input projection and output clipping can each introduce expansion.
For the rotation example in Fig.~\ref{fig:tit-damped-extension}, take
$G_0(x)=\Omega x$ in two dimensions, with
\[
 \Omega=\begin{pmatrix}0&-a\\a&0\end{pmatrix},\qquad a>0.
\]
The field $G_0$ has one-sided expansion constant zero.
Let $K=[-1,1]^2$ and let $\Pi_K$ denote the projection onto $K$.
Near $(0,2)$,
\[
 D(G_0\circ\Pi_K)=\begin{pmatrix}0&0\\a&0\end{pmatrix}.
\]
Its symmetric part has largest eigenvalue $a/2$.
Clipping $G_0$ directly to $[-1,1]^2$ gives the same largest eigenvalue
near $(2/a,0)$, where the derivative is
$\left(\begin{smallmatrix}0&-a\\0&0\end{smallmatrix}\right)$.

\Needspace{12\baselineskip}
\begin{lemma}[Bounded extension with controlled expansion]
\label{lem:bounded-osl-extension}
Let $K=\prod_{j=1}^d[a_j,b_j]$ be a closed rectangle with nonempty interior.
Suppose that $G_0:K\to\R^d$ satisfies
\begin{align}
 \|G_0(x)-G_0(y)\|_2&\le L_x\|x-y\|_2,\notag\\
 \langle G_0(x)-G_0(y),x-y\rangle&\le\ell_{G_0}\|x-y\|_2^2,
 \qquad \ell_{G_0}\ge0,
 \label{eq:extension-core-osl}\\
 \max_j\sup_{x\in K}|G_{0,j}(x)|&\le B_0<B.\notag
\end{align}
Write $\Pi_K$ for coordinatewise projection onto $K$.
For $a_0>0$ and $\gamma\ge L_x^2/(4a_0)$, define
\begin{equation*}
 [\operatorname{Ext}(G_0)]_j(x)=\clip_B
 \bigl(G_{0,j}(\Pi_Kx)-\gamma\{x_j-(\Pi_Kx)_j\}\bigr).
\end{equation*}
Then $\operatorname{Ext}(G_0)=G_0$ on $K$, and
\begin{align}
 \sup_x\|\operatorname{Ext}(G_0)(x)\|_\infty&\le B,
 \label{eq:extension-global-output}\\
 \Lip(\operatorname{Ext}(G_0))&\le L_x+\gamma,
 \label{eq:extension-global-lip}\\
 \langle\operatorname{Ext}(G_0)(x)-\operatorname{Ext}(G_0)(y),x-y\rangle
 &\le(\ell_{G_0}+a_0)\|x-y\|_2^2,
 \qquad x,y\in\R^d.
 \label{eq:extension-global-osl}
\end{align}
\end{lemma}

For $\gamma>0$, damping absorbs the cross terms from tangential
derivatives along each face of $K$ and increases the expansion bound
by at most $L_x^2/(4\gamma)\le a_0$. Appendix~\ref{app:damping}
proves the lemma.

\begin{proposition}[Global bounds for the constrained class]
\label{prop:final-osl-network}
Every $F\in\mathcal F$ satisfies the following bounds, with $\ell_0$
the envelope parameter of the core class:
\begin{align*}
 \sup_{t,x}\|F(t,x)\|_\infty&\le B,\\
 \Lip_x(F)&\le L_x+\gamma,\\
 \langle F(t,x)-F(t,y),x-y\rangle
 &\le\ell_F(t)\|x-y\|_2^2,\\
 \ell_F(t)&=\ell_0(\Pi_I(t))+a_0.
\end{align*}
On $Q_{A,\Pi_I(t)}$, $F_G(t,\cdot)=G(\Pi_I(t),\cdot)$.
The extended branch $F_G$ can be realized by adding $O(1)$ affine layers
to the ReLU network $G$ and increasing its maximum hidden width by at
most $O(d)$. This representation has at most $C_d\mathsf S+O(d\mathsf L)$
nonzero parameters with magnitudes bounded by a fixed polynomial in
$\mathsf{B},A,B,\gamma$.
\end{proposition}

\begin{proof}
At each time $t$, Lemma~\ref{lem:bounded-osl-extension} with the prescribed
$a_0$ and core expansion bound $\ell_0(\Pi_I(t))$ gives the three bounds
on $F_G$ and its agreement with $G$ on the moving cube.

The identity $\Pi_{[a,b]}z=a+(z-a)_+-(z-b)_+$ gives exact ReLU
representations for the projections and clipping, with $O(1)$ layers
and $O(d)$ width. Carry the signed parts of the displacement through the
core using $O(d)$ identity channels and nonzero weights per layer.
Composing the affine maps at the input and output of the core changes
the counts there by at most a dimension-dependent factor. The resulting
coefficients are bounded by a fixed polynomial in $\mathsf B,A,B,\gamma$.
\end{proof}

\begin{proof}[Proof of Theorem~\ref{hs:stable-approximation}]
On $\mathcal D_{I_j,A}$ we approximate $v_{p^{(j)}}$ by a core $G_j$,
where $p^{(j)}=p$ for $\delta_j>h$ and $p^{(j)}=g_h$ otherwise.
On coarse blocks apply Theorem~\ref{thm:analytic-network}, using its
early-time bound for $j=0$ and $w=w_j=\delta_j/2$ for $j\ge1$.
The spatial factors are $(A+1)^{d+1}$ and
$O(\delta_j^{-d}+(A+1)^d)$, respectively. Since $\delta\le w_j\le1$,
$\Lambda_1\le\Lambda_{w_j}\le C\Lambda$, so size and width are at
most $C\mathcal V_j\Lambda^{d+3}$.

For $\delta_j\le h$, one has $I_j\subset[3/4,1-\delta_{j+1}]$.
Apply Proposition~\ref{prop:high-integral-network} to $g_h$ on $I_j$
with cutoff $\delta_{j+1}$, $r_0=m_s+1$, $\beta_0=m_s+d$, and the
uniform density bounds in \eqref{hs:surrogate-positive}.
Since $\delta_{j+1}\ge\delta$, the local scale in \eqref{eq:integral-complexity-scale}
satisfies $1+(A+1)^2-\log(h\delta_{j+1}\epsilon)\le\Lambda$.
Thus size and width are at most
$Ch^{-d}\Lambda^3\le C\mathcal V_j\Lambda^{d+3}$.
In both cases depth and parameter magnitudes are bounded by
$C\Lambda^2$ and $e^{C\Lambda}$, respectively.

On $\mathcal D_{I_j,A}$, Propositions~\ref{prop:lipschitz-osl}
and~\ref{hs:surrogate} together with Lemma~\ref{lem:tube-analytic} give
\[
 \lambda_{\max}(D_xv_{p^{(j)}})\le C_s,\quad
 \|D_xv_{p^{(j)}}\|_{\op}\le C/\delta_{j+1},\quad
 \|v_{p^{(j)}}\|_2\le C(A+1).
\]
The error $G_j-v_{p^{(j)}}$ has norm at most $\epsilon$. With $u=t$ in
\eqref{eq:analytic-joint-error} or \eqref{eq:integral-joint-error},
we obtain the same bound on its spatial Lipschitz seminorm.
Hence $G_j$ has a one-sided expansion bound of $C_s+\epsilon$.
Since $A\ge1$ and $\epsilon\le1/2$,
$G_j$ satisfies the output, spatial Lipschitz and one-sided expansion
constraints of $\mathcal G_j$ for sufficiently large $C_*$. Let
$f_{h,p,j}$ be its prescribed extension.

For $t\in I_j$, the extension agrees with $G_j$ on $Q_{A,t}$ and its
error there relative to $v_{p^{(j)}}$ is at most $\epsilon$.
The event $\{X_t\notin Q_{A,t}\}$ is measurable with respect to $X_t$
and lies in the Gaussian tail event identified after \eqref{eq:tube}.
Conditional Jensen's inequality gives
\[
 \E_p[\|v_p(t,X_t)\|_2^2\Ind_{\{X_t\notin Q_{A,t}\}}]
 \le\E_p[\|Y-Z\|_2^2\Ind_{\{X_t\notin Q_{A,t}\}}]
 \le C(A^2+1)e^{-cA^2}.
\]
The global output bound gives the same tail estimate for $f_{h,p,j}$.
On $Q_{A,t}$, split its error as
$f_{h,p,j}-v_p=(G_j-v_{p^{(j)}})+(v_{p^{(j)}}-v_p)$.
Since $\int_{I_j}dt/(1-t)=\log 2$, the squared triangle inequality yields
\[
 \mathcal E_j(f_{h,p})\le C\{\epsilon^2+(A^2+1)e^{-cA^2}+\mathcal E_j(v_{p^{(j)}})\}.
\]
The last term vanishes on coarse blocks and equals $\mathcal E_j(v_{g_h})$
on fine blocks, as in \eqref{eq:approximation-risk-with-surrogate}.
The bound \eqref{hs:approximation-risk} follows from
Proposition~\ref{prop:entropy-density-error}, which bounds
$\mathcal E_j(v_{g_h})$ by $Ch^{2s}$ on each fine block.

By Proposition~\ref{prop:final-osl-network}, each branch has spatial
Lipschitz constant at most $L_{x,j}+\gamma_j\le CJ/\delta_{j+1}$
and expansion bound $C_s+1+a_{0,j}$. The switched field, with the final branch frozen on
$[1-\delta,1]$, thus satisfies \eqref{hs:class-bounds} with the envelope in
\eqref{eq:product-expansion-envelope}.
The extension preserves the orders of the size, width, and depth bounds in
\eqref{hs:network-budgets}, since $\mathcal V_j\ge1$ and
$\mathsf L\le C\Lambda^2$. Its parameter magnitudes are at most
$e^{C\Lambda}$ since $\gamma_j\le CJ/\delta_{j+1}$,
$\delta_{j+1}\ge\delta$, and $J=\log_2(1/\delta)$.
The sum of the size bounds over all branches yields \eqref{eq:product-network-size}.
\end{proof}
\section{Statistical and numerical error bounds}
\label{sec:statistics}

The exact flow and the randomized RK sampler both admit Wasserstein
bounds in terms of $\mathcal S(\hat f)$. We first bound this sum by combining
the approximation theorem with covering numbers and an oracle
inequality for each branch. We then establish the RK bound and
apply both stability estimates to the same estimator $\hat f$.

\subsection{Covering numbers and empirical minimizers}

For a class $\mathcal F$ of vector-valued functions, let
$N_{\mathrm{cov}}(\rho,\mathcal F,\|\cdot\|_{\infty,2})$ be the covering
number with centers in $\mathcal F$. Set
\[
 H_{\mathcal F}(\rho)
 =\log\bigl(2N_{\mathrm{cov}}(\rho,\mathcal F,\|\cdot\|_{\infty,2})\bigr).
\]
The zero network belongs to $\mathcal G$ in Definition~\ref{def:osl-core},
so the branch class $\mathcal F$ is nonempty. For any two cores
$G_\theta,G_{\theta'}\in\mathcal G$, the damping terms in
\eqref{eq:final-osl-network} cancel before clipping. Since clipping is
$1$-Lipschitz,
\begin{equation}
 \|F_{G_\theta}-F_{G_{\theta'}}\|_{\infty,2}
 \le \|G_\theta-G_{\theta'}\|_{\infty,2,\mathcal D_{I,A}}.
 \label{eq:extension-cover-contraction}
\end{equation}
Thus a uniform cover of $\mathcal G$ on $\mathcal D_{I,A}$ induces
a cover of the branch class $\mathcal F$ with the same radius.

\begin{proposition}[Covering numbers and measurable minimization]
\label{prop:entropy-erm}
Fix $I=[\underline t,\overline t]\subset[0,1)$ with
$\underline t<\overline t$ and $A\ge1$.
Consider the constrained core class $\mathcal G$ in
Definition~\ref{def:osl-core}, with $\mathsf{L},\mathsf{W},\mathsf{S},\mathsf{B}\ge1$,
and apply the fixed extension \eqref{eq:final-osl-network}.
For $0<\rho\le1$, the resulting class
$\mathcal F$ satisfies
\begin{equation}
 \label{eq:entropy-general} H_{\mathcal F}(\rho) \le C\mathsf{S}\biggl\{ \mathsf{L}\log\bigl[(\mathsf{L}+1)(\mathsf{W}+d+2)(\mathsf{B}+1)\bigr] +\log\frac{(\mathsf{S}+1)(A+1)}{\rho} \biggr\}.
\end{equation}
Here $C$ depends only on $d$.
The class has a compact parameter representation. An exact empirical
minimizer can be selected to be Borel measurable in the uniform norm
$\|\cdot\|_{\infty,2}$. Its population regression risk is measurable.
For the $j$th extended-branch class $\mathcal F_j$ in
$\mathcal F^{(s)}_{h,A,\delta,\epsilon}$, the budgets in
\eqref{hs:network-budgets} and the scale in
\eqref{hs:complexity-scale} give
\begin{equation}\label{hs:entropy}
 H_{\mathcal F_j}(\rho)
 \le C\mathcal V_j\Lambda^{d+3}
       \{\Lambda^3+\log(1/\rho)\},
\end{equation}
where $\mathcal V_j$ is the budget factor defined in Section~\ref{sec:network-class}.
The finite product of these branch classes, with its fixed time routing,
also has a compact parameter representation and admits such a Borel
measurable exact empirical minimizer. Almost surely, for any global
minimizer $f=(f_0,\ldots,f_{J-1})$, each $f_j$ minimizes the empirical
risk on $\widetilde I_j$ over $\mathcal F_j$.
\end{proposition}

Appendix~\ref{app:entropy-erm-proof} proves the entropy bounds and
the existence of measurable minimizers for both classes. For measurable
$I\subset[0,1]$, write
\[
 \widehat{\mathcal L}_I(f)=\frac1N\sum_{i=1}^n\sum_{\ell=1}^m
 \Ind_{\{T_{i\ell}\in I\}}
 \|(Y_i-Z_{i\ell})-f(T_{i\ell},X_{i\ell})\|_2^2.
\]
Almost surely, no draw lies on a block boundary, so
$\widehat{\mathcal L}(f)=\sum_j\widehat{\mathcal L}_{\widetilde I_j}(f_j)$.
For $T_{i\ell}\in[1-\delta,1]$, we evaluate the last branch at time
$1-\delta$ using the interpolated state $X_{i\ell}$ computed at $T_{i\ell}$.

\subsection{Oracle inequality under repeated sampling}
\label{subsec:flow-oracle}

Let $P_n$ be the empirical measure of the $n$ target observations
with law $P$, and let $Q$ be the law of $(T,Z)$. For an integrable
function $g(y,t,z)$, write $Qg(y)=\E[g(y,T,Z)]$. The empirical
average of $g$ over the $N$ visits is
\[
 \E_N g=\frac1N\sum_{i=1}^n\sum_{\ell=1}^m g(Y_i,T_{i\ell},Z_{i\ell}).
\]
Since each $Y_i$ occurs exactly $m$ times, the conditional mean of
$\E_N g$ given the targets is $P_nQg$. Thus
\begin{equation}\label{eq:visit-decomposition}
 \E_Ng-PQg
 =\underbrace{\E_Ng-P_nQg}_{\text{fresh time and noise draws}}
 +\underbrace{(P_n-P)Qg}_{\text{target observations}}.
\end{equation}
The first term averages $N$ conditionally independent fluctuations.
The second averages over $n$ independent targets after integrating
out time and noise. If $g$ vanishes outside a time set of probability
$\pi$, Cauchy--Schwarz gives $(Qg)^2\le\pi Q(g^2)$. The factor
$\pi$ reduces the variance bound for $(P_n-P)Qg$, the contribution
from the target observations. We clip the responses only in the proof.
Gaussian tail bounds control the effect of clipping and yield an oracle
inequality for minimizers of the original empirical risk.

\begin{lemma}[Oracle inequality for fresh draws]
\label{lem:product-oracle}
Let $Y_1,\ldots,Y_n$ be independent with law $P$ supported on
$\mathcal K=[0,1]^d$. Let $N=nm$ and draw the times and noise as in
\eqref{eq:time-design}. Let $I\subset[0,1]$ be measurable with
$\pi=\PP(T\in I)>0$, and let $\mathcal F$ be a deterministic nonempty
class of Borel measurable fields with coordinatewise output bound $B$.
Define $\mathcal L_I$ as in Section~\ref{subsec:flow-matching} with
$Y\sim P$, and write $v_P(t,x)=\E[Y-Z\mid T=t,X_T=x]$.
For $f\in\mathcal F$, the excess risk is
\[
 \mathcal R_I(f)=\mathcal L_I(f)-\mathcal L_I(v_P)
 =\E\bigl[\Ind_{\{T\in I\}}
           \|f(T,X_T)-v_P(T,X_T)\|_2^2\bigr].
\]
For $R\ge\max\{2,B\}$, $0<\rho\le1$, and $\xi>0$,
there is an event of probability at least $1-e^{-\xi}-CN e^{-cR^2}$
on which every minimizer $\hat f_I$ of $\widehat{\mathcal L}_I$ over
$\mathcal F$ satisfies
\begin{align}
 \mathcal R_I(\hat f_I)
 &\le C\inf_{f\in\mathcal F}\mathcal R_I(f)
    +CR^2\{H_{\mathcal F}(\rho)+\xi+1\}
                  \left(\frac\pi n+\frac1N\right)
 \notag\\
 &\qquad +CR\rho+C\pi(1+R^2)e^{-cR^2}.
 \label{eq:product-oracle-hp}
\end{align}
The constants depend only on $d$.
\end{lemma}

Appendix~\ref{app:product-oracle-proof} proves the lemma.
Write $\hat f=(\hat f_0,\ldots,\hat f_{J-1})$.
By Proposition~\ref{prop:entropy-erm}, each $\hat f_j$ minimizes
$\widehat{\mathcal L}_{\widetilde I_j}$ over $\mathcal F_j$ almost surely,
so the lemma applies on each training interval. For any field $f$ in the
product class, $f=f_j$ almost everywhere on $I_j$, where $1-t\ge w_j$.
Since $I_j\subseteq\widetilde I_j$ and $\pi_j\le 2w_j$, we obtain
\[
 \mathcal E_j(f)\le \frac{\mathcal R_{I_j}(f_j)}{w_j}
 \le \frac{2}{\pi_j}\mathcal R_{\widetilde I_j}(f_j).
\]
For the comparison tuple $f_{h,p}$ from
Theorem~\ref{hs:stable-approximation}, the reverse comparison reads
\begin{equation}\label{eq:frozen-comparator-risk}
 \pi_j^{-1}\mathcal R_{\widetilde I_j}(f_{h,p,j})
 \le C\mathcal E_j(f_{h,p})+C\Ind_{\{j=J-1\}}(A+1)^2 .
\end{equation}
Indeed, on $I_j$, $1-t\le\delta_j$. On $[1-\delta,1]$, the
output bound $C(A+1)$ and the uniform bound on
$\|v_p(t,\cdot)\|_{L^2(p_t)}$ from the proof of
Proposition~\ref{prop:osl-transfer} give an additional
contribution of at most $C\delta(A+1)^2$ to the excess risk of the last branch.
Here $\pi_{J-1}=2\delta$.

Combining \eqref{eq:frozen-comparator-risk} with
Lemma~\ref{lem:product-oracle} and the branch entropy bound gives,
simultaneously for $0\le j<J$,
\begin{align}
 \mathcal E_j(\hat f)
 &\le C\left\{\mathcal E_j(f_{h,p})+\Ind_{\{j=J-1\}}(A+1)^2\right\}
 \notag\\
 &\quad+CR^2\bigl[\mathcal V_j\Lambda^{d+3}
       \{\Lambda^3+\log(1/\rho)\}+\xi+\log J\bigr]
                    \left(\frac1n+\frac1{N\delta_j}\right)
 \notag\\
 &\quad+\frac{CR\rho}{\delta_j}+C(1+R^2)e^{-cR^2}.
 \label{eq:block-oracle-hp}
\end{align}
The block bounds hold jointly with probability at least
$1-e^{-\xi}-CN e^{-cR^2}$ for
$R\ge\max\{2,C(A+1)\}$, $0<\rho\le1$, and $\xi>0$.
The union bound uses the confidence parameter $\xi+\log J$ in each block.
The clipping event
$\mathcal A_R=\{\max_{i,\ell}\|Z_{i\ell}\|_\infty\le R-1\}$
is the same for every block, so its failure probability enters once.

The following proposition combines the bounds on $\mathcal E_j(\hat f)$ with
the time weights in Proposition~\ref{prop:osl-transfer}.

\begin{proposition}[Weighted regression error of the empirical minimizer]
\label{prop:weighted-erm}
Let the target class, training sample, network budgets and
measurable empirical minimizer $\hat f$ be as in Theorem~\ref{hs:rate}.
For each fixed $\xi>0$ and each $p\in\mathcal P_s$, with probability
at least $1-(n+N)^{-\xi}$,
\begin{align}
 \mathcal S(\hat f)
 &\le C_\xi\bigl\{h^{s+1}+\sqrt{\tau_n}h^{1-d/2}
                  +\sqrt{\tau_N}h^{(1-d)/2}\notag\\
 &\qquad +(A+1)^{(d+1)/2}(\sqrt{\tau_n}+\sqrt{\tau_N})
                  +\delta(A+1)\bigr\}.
 \label{eq:multiscale-rate-balance}
\end{align}
In particular, $\mathcal S(\hat f)\le C_\xi r_{n,N}$ on this event.
The constant $C_\xi$ depends only on $\xi$ and the fixed density class.
\end{proposition}

\begin{proof}
The choices of $h$ and $J$ in Theorem~\ref{hs:rate} give
$\bar h/2<h\le\bar h\le h_0$,
$\delta\le h/4$, and $\delta\sqrt{L_{n,N}}\le r_{n,N}/2$.
Also $h\ge c(n+N)^{-1/4}$ and $r_{n,N}\ge\sqrt{\tau_n}$, so
\[
 \delta^{-1}\le C\sqrt{n+N},\qquad  J\le CL_{n,N},\qquad  \Lambda=1+(A+1)^2-\log(h\delta\epsilon)\le CL_{n,N}.
\]
Fix $\xi>0$. In \eqref{eq:block-oracle-hp}, take $\rho=(n+N)^{-4}$
and set the confidence parameter to $\log\{2(n+N)^\xi\}$.
The choice of $C_A$ ensures that
$(A^2+1)e^{-cA^2}\le C(n+N)^{-4}$.
Take $R$ to be a sufficiently large multiple of $\sqrt{L_{n,N}}$,
depending also on $\xi$, so that $R\ge C(A+1)$ and
$CN e^{-cR^2}\le(n+N)^{-\xi}/2$. The same choice can ensure
$(1+R^2)e^{-cR^2}\le C(n+N)^{-3}$.
Since $\delta_j\ge2\delta$, the covering error $CR\rho/\delta_j$ is
at most $C_\xi(n+N)^{-3}$. The entropy contributes $L_{n,N}^{d+6}$, and
$R^2$ contributes one additional logarithmic factor. The confidence
term is bounded by
$C_\xi L_{n,N}^2(1/n+1/(N\delta_j))$.
Consequently, with probability at least $1-(n+N)^{-\xi}$,
simultaneously for all $0\le j<J$,
\begin{equation}\label{eq:block-risk-rate}
 \begin{aligned}
 \mathcal E_j(\hat f)
 &\le C_\xi\left\{\Ind_{\{\delta_j\le h\}}\mathcal E_j(v_{g_h})
   +(\tau_n+\tau_N/\delta_j)
       [(\delta_j\vee h)^{-d}+(A+1)^{d+1}]\right\}\\
 &\quad+C\Ind_{\{j=J-1\}}(A+1)^2.
 \end{aligned}
\end{equation}
Here we use \eqref{eq:approximation-risk-with-surrogate} in
\eqref{eq:block-oracle-hp}, and absorb the remainders using
$\tau_n\ge (n+N)^{-1}$.

Since $w_{J-1}=\delta$, the term $\Ind_{\{j=J-1\}}(A+1)^2$ in
\eqref{eq:block-risk-rate} contributes at most $C\delta(A+1)$ to
$\mathcal S(\hat f)$. The cumulative density contribution is at
most $Ch^{s+1}$ by \eqref{eq:fine-weighted-bias}. Summing the
square roots of the estimation terms with weights $w_j=\delta_j/2$
leaves two geometric sums, one for each source of randomness.
On coarse blocks with $\delta_j>h$, the summands are $\delta_j^{1-d/2}$
and $\delta_j^{(1-d)/2}$. Both exponents are negative for $d\ge3$.
On fine blocks with $\delta_j\le h$, the spatial factor is $h^{-d/2}$.
We have $\sum_{\delta_j\le h}\delta_j\le Ch$ and
$\sum_{\delta_j\le h}\delta_j^{1/2}\le Ch^{1/2}$. Thus
\[
 \begin{gathered}
 \sum_j \delta_j(\delta_j\vee h)^{-d/2}\le Ch^{1-d/2},\\
 \sum_j \delta_j^{1/2}(\delta_j\vee h)^{-d/2}\le Ch^{(1-d)/2}.
 \end{gathered}
\]
The contribution from the region-size factor $(A+1)^{d+1}$ follows
from $\sum_j\delta_j\le2$ and $\sum_j\delta_j^{1/2}\le C$.
Together these estimates give \eqref{eq:multiscale-rate-balance},
as summarized in Table~\ref{tab:tit-multiscale-error}.

Since $\bar h/2<h\le\bar h$, the choice of $\bar h$ gives
\[
 \begin{gathered}
 \sqrt{\tau_n}h^{1-d/2}\le C\tau_n^{(s+1)/(2s+d)},\\
 \sqrt{\tau_N}h^{(1-d)/2}\le C\tau_N^{(s+1)/(2s+d+1)},\\
 h^{s+1}\le C\{\tau_n^{(s+1)/(2s+d)}+\tau_N^{(s+1)/(2s+d+1)}\}.
 \end{gathered}
\]
Using $A+1\le C\sqrt{L_{n,N}}$ and
$\delta\sqrt{L_{n,N}}\le r_{n,N}/2$ in
\eqref{eq:multiscale-rate-balance} gives $\mathcal S(\hat f)\le C_\xi r_{n,N}$.
\end{proof}

\subsection{Randomized Runge--Kutta sampling}
\label{subsec:rk}

We separate the effect of velocity estimation from the truncation
error by comparing the RK updates for the candidate and population
fields at the same initial state.
In this subsection and Appendix~\ref{app:rk-analysis}, all constants in
the RK estimates depend only on the fixed density class and the Butcher tableau.

For a step of length $\Delta$ on $I_j$, write $\Phi^v_{t,\Delta}$
for the exact population flow from $t$ to $t+\Delta$, with $v=v_p$.
The intermediate update $\Psi^v_{t,\Delta}$ gives the decomposition
\begin{equation}\label{eq:rk-local-split}
 \Psi^{f_j}_{t,\Delta}-\Phi^v_{t,\Delta}
 =\underbrace{\Psi^{f_j}_{t,\Delta}-\Psi^v_{t,\Delta}}_{\text{velocity perturbation error}}
  +\underbrace{\Psi^v_{t,\Delta}-\Phi^v_{t,\Delta}}_{\text{population truncation error}}.
\end{equation}
Local analyticity of $v$ gives the high-order bound for the second
difference. To bound the first difference, we restrict $P_t$ at the start
of each step to the moving cube $Q_{B_{\mathrm{rk}},t}$. The pushforward
of this restriction under each population RK stage map is dominated by
a constant multiple of the interpolation marginal at the stage time.
Integrating the squared velocity error against each such pushforward gives
\eqref{eq:rk-stage-risk}. For starting points outside the cube we use
a Gaussian tail bound.
A discrete one-sided stability estimate propagates these errors across steps.

\textit{Grid construction.}
We keep the block boundaries fixed so that every step uses a single
branch. We shorten the steps next to those boundaries to limit the
contribution of evaluations at fixed times.
Set $r=r_{n,N}$. On $I_j$, start with $M_{\mathrm{rk}}$ equal intervals
of length $H=w_j/M_{\mathrm{rk}}$. For this block, let $m_\ast$ be the
least nonnegative integer such that $H2^{-m_\ast}\le r/(JB_{\mathrm{rk}})$.
If $m_\ast=0$, no refinement is needed. Otherwise, subdivide the first
interval into $m_\ast+1$ intervals of lengths
$H2^{-m_\ast},H2^{-m_\ast},H2^{-m_\ast+1},\ldots,H/2$, with just
two equal halves when $m_\ast=1$. Use the reverse order for the last interval.
The ratio of adjacent nominal lengths lies between $1/2$ and $2$.
Since $H\le1$, the minimality of $m_\ast$ gives
$m_\ast\le 1+\log_2\max\{1,JB_{\mathrm{rk}}/r\}$ on every block.

The number of steps on $I_j$ after refinement is
$m_j=M_{\mathrm{rk}}+2m_\ast$.
Write $u_0,\ldots,u_{m_j}$ for the nominal nodes on this block and
$H_\ell=u_{\ell+1}-u_\ell$ for $0\le\ell<m_j$.
Set $d_0=d_{m_j}=0$ and define the actual nodes by
\begin{equation}\label{eq:rk-random-grid}
 d_\ell=\tfrac14\min\{H_{\ell-1},H_\ell\}\quad(0<\ell<m_j),
 \qquad t_\ell=u_\ell+\Theta d_\ell\quad(0\le\ell\le m_j).
\end{equation}
The actual step lengths $\Delta_\ell=t_{\ell+1}-t_\ell$ lie between
$3H_\ell/4$ and $5H_\ell/4$. In particular, the first and last steps
of each block have length at most $5r/(4JB_{\mathrm{rk}})$. At their
stage times $u$, the velocity error is $O(B_{\mathrm{rk}})$ in
$L^2(P_u)$, so these $2J$ steps contribute $O(r)$ to the velocity
perturbation error.

For a step with both endpoints in the interior of a block,
\eqref{eq:rk-random-grid} and the ratio bound on adjacent lengths imply
that each stage time $t_\ell+c_i\Delta_\ell$ is uniform on an interval
of length at least $H_\ell/8$. For each stage, these intervals have
bounded overlap, so averaging over $\Theta$ bounds the contribution
of the interior steps in terms of $\mathcal S(f)$. One draw per generated sample
suffices because only the marginal distributions of the stage times enter
this bound.

\textit{Choice of the step budget.}
In \eqref{eq:rk-budget}, $J^3$ controls the second-order contribution
$O(J^3/M_{\mathrm{rk}})$ to the stability exponent.
For each pushforward of the restricted law $P_t$ under a population RK
stage map, the log density ratio relative to the interpolation marginal
at the stage time is at most
$C_{\mathrm{rk}}(B_{\mathrm{rk}}^2+dB_{\mathrm{rk}})/M_{\mathrm{rk}}^2$.
Since $d+1\lesssim B_{\mathrm{rk}}^2$, the $B_{\mathrm{rk}}^2$ term in
the step budget gives a uniform upper bound on the log density ratio.

For a step on $I_j$ starting at $x\in Q_{B_{\mathrm{rk}},t}$,
restrict the neighborhood in
Lemma~\ref{lem:tube-analytic} to spatial radius $cw_j$ and time radius
$cw_j/B_{\mathrm{rk}}$. The velocity bound
$CB_{\mathrm{rk}}$ keeps the population trajectory and RK stages inside
this neighborhood for complex steps $|\zeta|\le c_{\mathrm{rk}}w_j/B_{\mathrm{rk}}$
with $c_{\mathrm{rk}}$ small. Every real step on $I_j$ satisfies
$\Delta\le5w_j/(4M_{\mathrm{rk}})\le c_{\mathrm{rk}}w_j/B_{\mathrm{rk}}$.
Summing the local defects $O(B_{\mathrm{rk}}\Delta(B_{\mathrm{rk}}\Delta/w_j)^k)$
in \eqref{eq:rk-population-defect} up to $1-\delta$ gives
$O(B_{\mathrm{rk}}^{k+1}M_{\mathrm{rk}}^{-k})$ since $\sum_j w_j\le1$.
Thus $M_{\mathrm{rk}}\gtrsim B_{\mathrm{rk}}^{1+1/k}r^{-1/k}$ suffices
for truncation error of order $r$.

\textit{Network evaluations.}
Each step requires at most $q$ network evaluations if we store and
reuse the stage velocities in \eqref{eq:rk-step}. Including the final
frozen step on $[1-\delta,1]$, the total per sample is at most
$q(\sum_{j=0}^{J-1}m_j+1)$. The bound on $m_\ast$ gives the first
estimate in \eqref{eq:rk-evaluations}. The second follows from
\eqref{eq:rk-budget} since $J\lesssim L_{n,N}$,
$B_{\mathrm{rk}}\lesssim\sqrt{L_{n,N}}$, and
$(n+N)^{-1/2}\le r\lesssim L_{n,N}^{(d+1)/4}$.

\begin{proposition}[Wasserstein error of the RK sampler]
\label{prop:rk-sampling}
Under the conditions and budgets of Theorem~\ref{hs:rate}, every
candidate field $f$ satisfies
\begin{equation}\label{eq:rk-wasserstein}
 W_2(P^{f,\mathrm{rk}},P)
 \le \left(\E_\Theta W_2^2(P^{f,\mathrm{rk}}_\Theta,P)\right)^{1/2}
 \le C_{\mathrm{rk}}\{\mathcal S(f)+r_{n,N}\}.
\end{equation}
For a random candidate field $f$, the same inequalities hold conditionally
on $f$. If a single random grid is drawn and reused, the second inequality
bounds the root mean squared $W_2$ error over the grid draw.
\end{proposition}

Appendix~\ref{app:rk-analysis} proves the proposition.

\subsection{Proofs of Theorem~\ref{hs:rate} and Corollary~\ref{cor:auxiliary-budget}}

\begin{proof}[Proof of Theorem~\ref{hs:rate}]
Fix $\xi>0$. On the event of Proposition~\ref{prop:weighted-erm},
$\mathcal S(\hat f)\le C_\xi r_{n,N}$. The bound $\|\hat f\|_{\infty,2}\le C(A+1)$
and the choice $\delta\sqrt{L_{n,N}}\le r_{n,N}/2$ give
$\delta(\|\hat f\|_{\infty,2}+1)\le Cr_{n,N}$.
Since $\int_0^1\bar\ell(t)\,dt\le C_s+3$,
\eqref{eq:osl-block-transfer} for the exact flow and
\eqref{eq:rk-wasserstein} for the RK output averaged over the grid
give both high-probability bounds on this event.

By the uniform branch bound in \eqref{hs:class-bounds}, both the exact
and RK outputs lie within distance $C(A+1)$ of their Gaussian initial
state for every sample realization. For RK, the nonnegative weights
sum to one, as do the step lengths. Thus both
Wasserstein errors are at most $C(A+1)$ by the triangle inequality
through the point mass at zero. Taking $\xi=2$ and integrating separately
over the event above and its complement gives, for either output,
\[
 \begin{aligned}
 \E_p W_2(\widehat P,P)
 &\le C_2r_{n,N}+C(A+1)(n+N)^{-2}\\
 &\le Cr_{n,N},
 \end{aligned}
\]
where $\widehat P$ denotes the corresponding conditional output law.
The last step uses $A+1\le C\sqrt{L_{n,N}}$ and
$r_{n,N}\ge\sqrt{\tau_n}\ge(n+N)^{-1/2}$.
\end{proof}

\begin{proof}[Proof of Corollary~\ref{cor:auxiliary-budget}]
Since $n\le N\le2n^{B_\ast}$, we have $L_{n,N}\asymp L_n$ and
$\tau_N\le\tau_n\asymp L_n^{d+7}/n\to0$. Hence $\bar h\le h_0$ for
all sufficiently large $n$, and Theorem~\ref{hs:rate} applies.
The pass count in \eqref{eq:sufficient-rounds} gives
$\tau_N=\tau_n/m\le C\tau_n^{1+1/(2s+d)}$. Therefore
\[
 \tau_N^{(s+1)/(2s+d+1)}\le C\tau_n^{(s+1)/(2s+d)}.
\]
The contribution from the region-size factor is at most
\[
 Cn^{-1/2}L_n^{(3d+15)/4}
 =o\bigl(\tau_n^{(s+1)/(2s+d)}\bigr),
\]
since $(s+1)/(2s+d)<1/2$. Together with the lower bound
$r_{n,N}\ge\tau_n^{(s+1)/(2s+d)}$ from \eqref{hs:rate-sequence},
these estimates give
$r_{n,N}\asymp\tau_n^{(s+1)/(2s+d)}$.
Substituting this estimate in Theorem~\ref{hs:rate} proves
\eqref{eq:target-optimal-rate} and
its high-probability counterpart, since $(n+N)^{-\xi}\le n^{-\xi}$.
Since $J\lesssim L_n$ and $B_{\mathrm{rk}}\lesssim\sqrt{L_n}$ under
the same conditions on the number of passes, \eqref{eq:rk-evaluations} gives
$\widetilde O(q\,n^{(s+1)/(k(2s+d))})$ network evaluations per sample.
\end{proof}
\section{Conclusion and discussion}\label{sec:discussion}

For $d\ge3$, $s\ge1$ and $0<\kappa<1<M_s$, empirical flow matching
on the cube attains the minimax $W_2$ rate $n^{-(s+1)/(2s+d)}$ up to
logarithmic factors under the conditions of Corollary~\ref{cor:auxiliary-budget}.
The lower bound in Proposition~\ref{prop:minimax-main} is independent of $m$.
The minimum number of passes needed to attain the minimax exponent
under uniform time sampling remains unknown.

The one-sided bound on the estimated field permits strong boundary
contraction and controls error propagation along the population flow.
In $\mathcal S(\hat f)$, each block carries a weight equal to its length,
so density approximation contributes $O(h^{s+1})$ to the Wasserstein
error. For RK sampling, we compare the population stage densities
locally with the interpolation densities and average over the random
grid. The weighted sum $\mathcal S(\hat f)$ then controls the contribution
of velocity estimation to the RK error.
Under the conditions of Corollary~\ref{cor:auxiliary-budget}, the RK
output law averaged over the grid attains the same rate as the exact flow.
For a fixed admissible method of order $k$ with $q$ stages,
$\widetilde O(q\,n^{(s+1)/(k(2s+d))})$ network evaluations per generated
sample suffice.

For targets with a smooth density relative to volume on a compact
submanifold of $\R^d$, a natural question is when the intrinsic
dimension can replace $d$ in the convergence exponent.
The smaller covering numbers of the support may reduce the cost of
approximation. However, strong expansion of the population velocity
away from the manifold can preclude a time-integrable global
one-sided Lipschitz bound.
Even on the full cube, allowing $p$ to vanish poses a separate difficulty.
The posterior comparison used to control expansion relies on $p\ge\kappa$.
For sufficiently small $h$, uniform approximation also gives
$g_h\ge\kappa/2$ on $\mathcal K$, and hence
$\KL(p\|g_h)\le C\|p-g_h\|_{L^2(\mathcal K)}^2$.
It remains to determine how the rate of empirical flow matching depends
on the behavior of $p$ near its zero set.

\appendix
\section{Gaussian posterior and flow estimates}
\label{app:posterior-proofs}

We prove the estimates in Section~\ref{sec:posterior} and the cumulative
bound on the velocity error due to density approximation.

\subsection{Truncated Gaussian estimates}
\label{app:truncated-gaussian}

\begin{lemma}[Projection-centered posterior moments]
\label{lem:projection-exponential}
Let $\sigma>0$, $z\in\R^d$, and $y_0=\Pi_{\mathcal K}z$.
Set
\[
 q_\perp=(z-y_0)/\sigma,\qquad  \widetilde Y=(y_0-Y)/\sigma,\qquad  \mathcal Q=\|\widetilde Y\|_2^2+2q_\perp^\top \widetilde Y.
\]
The vector $q_\perp$ is the residual of projecting $z$ onto
$\mathcal K$, normalized by the noise scale $\sigma$, and
$\widetilde Y$ is the displacement from $Y$ to the projection point
in the same units. Thus $\mathcal Q=(\|z-Y\|_2^2-\|z-y_0\|_2^2)/\sigma^2$
is the excess squared residual relative to that point.
Let $\nu$ be $N(z,\sigma^2I_d)$ restricted and normalized on
$\mathcal K=[0,1]^d$. If $\tilde\nu$ is the posterior obtained by weighting
$\nu$ with a density $p$ satisfying $0<\kappa_0\le p\le M_0$ on
$\mathcal K$, then, for $0<\theta<1/2$,
\begin{equation*}
 \E_\nu e^{\theta \mathcal Q}\le(1-2\theta)^{-d},\qquad  \E_{\tilde\nu} e^{\theta \mathcal Q}\le\frac{M_0}{\kappa_0}(1-2\theta)^{-d}.
\end{equation*}
\end{lemma}
\begin{proof}
The projection inequality gives $q_\perp^\top \widetilde Y\ge0$.
The convex set $\mathcal C=(y_0-\mathcal K)/\sigma$ contains zero,
and the reference density of $\widetilde Y$ is proportional to
$e^{-(\|w\|_2^2+2q_\perp^\top w)/2}\Ind_{\mathcal C}(w)$.
For $0<\lambda\le1$, write
\[
 J_\lambda=\int_{\mathcal C}
       e^{-\lambda(\|w\|_2^2+2q_\perp^\top w)/2}\,dw.
\]
The substitution $r=\lambda w$ and
$\lambda\mathcal C\subset\mathcal C$ give
\[
 J_\lambda
 =\lambda^{-d}\int_{\lambda\mathcal C}
       e^{-\|r\|_2^2/(2\lambda)-q_\perp^\top r}\,dr
 \le\lambda^{-d}J_1.
\]
Taking $\lambda=1-2\theta$ proves the first bound. The second follows
from $d\tilde\nu/d\nu=p/\E_\nu p\le M_0/\kappa_0$.
\end{proof}

\begin{proof}[Proof of Lemma~\ref{lem:truncated-gaussian}]
The density of $\nu_{z,\sigma}$ with respect to $N(z,\sigma^2I_d)$
is proportional to $\Ind_{\mathcal K}$, which is log-concave.
By Harg{\'e}~\cite[Theorem~1.1]{harge2004convex}, for every convex function $\phi$
for which the expectations exist,
\[
 \E_\nu\phi(Y-\bar y)\le\E\phi(\sigma Z),
 \qquad Z\sim N(0,I_d).
\]
Taking $\phi(y)=\langle u,y\rangle^2$ for each $u\in\R^d$ proves the
covariance bound. Taking $\phi(y)=\|y\|_2^q$ proves the moment bound
for $q\ge1$. For $0<q<1$, Jensen's inequality and the first-moment
bound give the result.
\end{proof}

\subsection{Flow maps and their output distributions}
\label{app:population-flow}

\begin{proof}[Proof of Lemma~\ref{lem:true-flow}]
Fix $t_*<1$. On $[0,t_*]$, \eqref{eq:cov-identity} and the bounded
support of $Y$ give a uniform spatial Lipschitz bound and linear
growth of the velocity. Differentiation of the Gaussian kernel also
gives continuity in time. The standard ODE existence and uniqueness
theorem therefore applies.

For a smooth compactly supported test function $\varphi$,
\[
 \frac d{dt}\E\varphi(X_t)
 =\E[\nabla\varphi(X_t)\cdot U]
 =\int\nabla\varphi(x)\cdot v(t,x)p_t(x)dx.
\]
Thus $(P_t)$ is a narrowly continuous solution of the continuity
equation with velocity $v$. The spatial Lipschitz and growth bounds
on $[0,t_*]$, together with $\sup_{0\le t\le t_*}\E\|X_t\|_2<\infty$,
give the local Lipschitz and integrability conditions of
Ambrosio et al.~\cite[Proposition~8.1.8]{ambrosio2005gradient}.
Thus the ODE solution with standard Gaussian initialization has marginals $P_t$.

Write $\bar X_t$ for an ODE trajectory. For $0\le a<b<1$,
conditional Jensen's inequality and the marginal identity imply
\[
 \E\|\bar X_b-\bar X_a\|_2^2
 \le(b-a)\int_a^b\E\|v(t,\bar X_t)\|_2^2dt
 \le C(b-a)^2.
\]
The trajectories therefore have a limit in $L^2$. The original
interpolation coupling satisfies
$W_2(P_t,P)\le(1-t)\|Z-Y\|_{L^2}$, which identifies the law of
this limit as $P$.
\end{proof}

\begin{proof}[Proof of Proposition~\ref{prop:fixed-full-lipschitz}]
Write $F$ for the map from the initial state to the output, fixing
the grid in the RK case. We first show that
\[
 \|F(x)-F(y)\|_2\ge a\|x-y\|_2,\qquad x,y\in\R^d,
\]
with $a=e^{-L}$ for the exact flow and $a=e^{-C_{\mathrm{rk}}L}$ for RK.
For the exact flow the assumptions give global existence and uniqueness
by the integrable linear growth bound $\|f(t,0)\|_2+L\|x\|_2$ and
spatial Lipschitz continuity. The squared distance $D(t)$ between
two solutions satisfies $D'(t)\ge-2LD(t)$ almost everywhere.
Integration and $t_*\le1$ give the claim.

For one RK step assume first that $\Delta L\le1$. Define
$K_i=1+\sum_{i'<i}|a_{ii'}|K_{i'}$. By induction in \eqref{eq:rk-step},
the stage map $x\mapsto z_i(x)$ has Lipschitz constant at most $K_i$.
Thus the displacement map for one RK step has Lipschitz constant at most
$K\Delta L$, where $K=1+\sum_i|\omega_i|K_i$. For
$\Delta L\le c_{\mathrm{rk}}=1/(2K)$ the reverse triangle inequality
gives a distance ratio of at least $1-K\Delta L$ for distinct inputs.
Multiplying over the grid gives
$\prod_\Delta(1-K\Delta L)\ge e^{-2KLt_*}\ge e^{-2KL}$.

Let $D_{\mathcal K}(y)=\operatorname{dist}(y,\mathcal K)$.
Use the same map for the two initial states $G$ and $-G$.
Since $\mathcal K$ has diameter $\sqrt d$,
\[
 2a\|G\|_2\le\|F(G)-F(-G)\|_2
 \le D_{\mathcal K}(F(G))+\sqrt d+D_{\mathcal K}(F(-G)).
\]
Subtract $\sqrt d$, take positive parts and divide by two.
Squaring and using convexity bounds
$(a\|G\|_2-\sqrt d/2)_+^2$ by the average of the two squared
distances. For a random grid the same argument holds conditionally
on the grid, since $G$ is independent of it. By Gaussian symmetry
$F(G)$ and $F(-G)$ both have law $Q$ after averaging over the grid.
As every coupling with $P$ pairs each output with a point of
$\mathcal K$ almost surely, we obtain
\[
 W_2^2(Q,P)\ge\int D_{\mathcal K}(y)^2\,Q(dy)
 \ge \E\left[\left(a\|G\|_2-\tfrac{\sqrt d}{2}\right)_+^2\right].
\]
The last expectation is positive since $\|G\|_2$ has unbounded support.

For the exact flow set $u=(1+\sqrt d/2)\exp(L^{(n)})$. On
$\{u\le G_1\le u+1\}$ the squared positive part with $a=e^{-L^{(n)}}$
is at least one. This event has probability at least
$(2\pi)^{-1/2}e^{-(u+1)^2/2}$. Taking square roots in
\eqref{eq:fixed-lip-obstruction} and taking expectation over $\hat f$ gives
$\E W_2(P^{\hat f},P)\ge c\exp(-C_de^{2L^{(n)}})$. Polynomial decay therefore
requires $e^{2L^{(n)}}\ge c_{d,\eta}\log n$ for all sufficiently
large $n$.
\end{proof}

\subsection{Relative entropy and cumulative velocity error}
\label{app:entropy-dissipation}

\begin{proposition}[Cumulative velocity error from relative entropy]
\label{prop:entropy-density-error}
Let $p,g$ be probability densities on $\mathcal K$ with common lower bound
$\kappa_0>0$ and upper bound $M_0$. With $\mathcal E_j$ defined under $p$
as in \eqref{eq:block-risk},
\[
 \sum_{\substack{0\le j<J\\\delta_j\le1/4}}\mathcal E_j(v_g)
 \le2\KL(p\|g)\le2\kappa_0^{-1}\|p-g\|_{L^2(\mathcal K)}^2
 \le2\kappa_0^{-1}\|p-g\|_{\infty,\mathcal K}^2.
\]
The same bounds hold for each summand. For $p\in\mathcal P_s$ and
$h\le h_0$, the sum with $g=g_h$ over $\delta_j\le h$ is at most $Ch^{2s}$.
\end{proposition}

\begin{proof}
For $a=p,g$, let $q_\sigma^a=a*\varphi_{d,\sigma^2}$, where
$\varphi_{d,\sigma^2}$ is the $N(0,\sigma^2I_d)$ density. Write
$Y_\sigma=Y+\sigma Z$ and
\[
 m_a(\sigma,z)=\E_a[Z\mid Y_\sigma=z]=-\sigma\nabla\log q_\sigma^a(z),
  \qquad e_m^2(\sigma)=\|m_g(\sigma,\cdot)-m_p(\sigma,\cdot)\|_{L^2(q_\sigma^p)}^2.
\]
On each compact interval of positive variances $u=\sigma^2$, both
densities solve the heat equation with generator $\frac12\Delta$.
Their ratio lies in $[\kappa_0/M_0,M_0/\kappa_0]$. Boundedness of $Y$
implies at most linear growth of the scores, so Gaussian tails make
the boundary terms vanish. Starting at the positive left endpoint, apply
\cite[eq.~(1.9)]{fontbona2016dissipations} with $U(r)=r\log r$ and
diffusion matrix $I_d$. The chain rule gives
\[
 \frac d{d\sigma}\KL(q_\sigma^p\|q_\sigma^g)
 =-\sigma\|\nabla\log(q_\sigma^p/q_\sigma^g)\|_{L^2(q_\sigma^p)}^2
 =-e_m^2(\sigma)/\sigma.
\]
With $\sigma=(1-t)/t$, $X_t/t=Y_\sigma$,
$v_a(t,x)=(x-m_a(\sigma,x/t))/t$ and $dt=-t^2d\sigma$.
For $0<\eta<1/3$, since $1+\sigma\le4/3$ on $[\eta,1/3]$,
\[
 \int_{3/4}^{1/(1+\eta)}\|v_g-v_p\|_{L^2(p_t)}^2\frac{dt}{1-t}
 =\int_\eta^{1/3}(1+\sigma)e_m^2(\sigma)\frac{d\sigma}{\sigma}
 \le2\KL(q_\eta^p\|q_\eta^g)\le2\KL(p\|g),
\]
by nonnegativity and contraction under Gaussian convolution.
Apply the monotone convergence theorem as $\eta\downarrow0$ and
sum over the disjoint block interiors in $[3/4,1)$. The remaining bounds follow
from $\KL(p\|g)\le\int_{\mathcal K}(p-g)^2/g$, $|\mathcal K|=1$
and Proposition~\ref{hs:surrogate}.
\end{proof}

In terms of $\gamma=\sigma^{-2}$, the same derivative identity gives
the mismatched estimation formula~\cite{verdu2010mismatched}, related
to the I-MMSE identity~\cite{guo2005mutual},
\[
 \frac d{d\gamma}\KL(q_{1/\sqrt\gamma}^p\|q_{1/\sqrt\gamma}^g)
 =\frac12\E_p\|\E_p[Y\mid Y_\sigma]-\E_g[Y\mid Y_\sigma]\|_2^2.
\]

\section{Details of the neural approximation}
\label{app:network-details}

We begin with the scalar ReLU modules used in the two constructions of
Section~\ref{sec:osl-network}. For the coarse blocks, we establish local
analyticity and use it to approximate the velocity by Taylor expansions.
For the fine blocks, we construct the comparison density on a fixed
grid and approximate the Gaussian integrals that determine its velocity.
We conclude with the expansion bound for the damped extension.

\subsection{Scalar ReLU approximations}
\label{app:scalar-networks}

The Gaussian integral construction uses simultaneous value and first-derivative
approximations. On an interval, the Lipschitz seminorm of a locally
Lipschitz function equals the essential supremum of its absolute derivative.

\begin{lemma}[Approximation of scalar functions and their derivatives]
\label{lem:high-primitives}
Fix an integer $r_0\ge0$, and define
\[
 \phi_j(z)=\int_0^z u^j\varphi_1(u)\,du,\qquad 0\le j\le r_0,
\]
where $\varphi_1$ is the standard Gaussian density.
For $0<\eta<1/2$, there are ReLU networks $\hat\phi_j$ such that
\begin{equation}\label{eq:primitive-first-order}
 \|\hat\phi_j-\phi_j\|_{\infty,\R}
 +\Lip(\hat\phi_j-\phi_j)\le\eta.
\end{equation}
Their sizes and depths are at most $C_{r_0}\{1+\log(1/\eta)\}^2$, and their parameters are bounded by $\eta^{-C_{r_0}}$.
Suppose $0<a\le b$, $a^{-1}+b\le e^L$, and $\log(1/\eta)\le L$.
The reciprocal function on $[a,b]$ admits a ReLU approximation with
uniform error plus Lipschitz error at most $\eta$, size at most $CL^3$,
depth at most $CL^2$, and parameter magnitudes at most $e^{CL}$.
Multiplication on a fixed bounded rectangle admits the same error bound
with size and depth $C\{1+\log(1/\eta)\}$ and uniformly bounded parameters.
\end{lemma}

\begin{proof}[Proof of Lemma~\ref{lem:high-primitives}]
For multiplication, embed the rectangle in a fixed square $[-R,R]^2$
with $R\ge1$ and use the network constructed in the proof of
Proposition~C.2 of \cite{Guhring2020}. It gives $W^{1,\infty}$ error of
order $\eta$ on the open square with size and depth of order
$1+\log(1/\eta)$. The weak gradient bound controls the Lipschitz
seminorm on the convex square, and continuity extends both error bounds
to the closed square. Choosing a sufficiently small constant multiple
of $\eta$ as the tolerance gives the stated bound for their sum.
The multiplication network uses Yarotsky's tent-map square interpolant
\cite[Proposition~2]{Yarotsky2017}, with fixed tent-map weights and
summation coefficients $4^{-j}$. The scalings, absolute values, and
polarization introduce only coefficients depending on $R$, so the
same network has parameter magnitudes bounded by $C_R$ uniformly in
$\eta$.

For the Gaussian primitives, choose
$R_0=C_{r_0}\sqrt{1+\log(1/\eta)}$ sufficiently large that
\[
 \sup_{|z|\ge R_0}|z|^j\varphi_1(z)
 +\int_{|u|\ge R_0}|u|^j\varphi_1(u)\,du\le\eta/4,
 \qquad 0\le j\le r_0.
\]
Thus the uniform norm and the Lipschitz seminorm of
$\phi_j-\phi_j\circ\clip_{R_0}$ on $\R$ sum to at most $\eta/2$.
The function $w\mapsto \phi_j(R_0 w)$ is entire, with modulus at most
\[
 M_\phi=C_{r_0}(1+R_0)^{r_0+1}e^{8R_0^2}
\]
on the complex disk of radius four.
After division by $M_\phi$, its Taylor coefficients satisfy $|c_i|\le4^{-i}$.
Take a Taylor polynomial of degree $k_0=\lceil C_{r_0}\{1+\log(1/\eta)\}\rceil$.
Choose the constant in $k_0$ large enough that the uniform errors in
the Taylor approximation and its first derivative on $[-1,1]$ sum to
at most $\eta/(CM_\phi)$.

Evaluate this normalized polynomial by Horner's rule using the multiplication module.
The geometric series bounds imply that each exact intermediate polynomial
\[
 H_i(w)=\sum_{j=i}^{k_0}c_jw^{j-i}
\]
and its first derivative are uniformly bounded on $[-1,1]$.
For the approximate Horner iterates $\widehat H_i$, set
$e_i=\|\widehat H_i-H_i\|_{\infty,[-1,1]}$ and
$d_i=\Lip(\widehat H_i-H_i)$ on $[-1,1]$. Writing $E(u,v)$ for the
multiplication module's output minus $uv$, we have
\[
 \widehat H_i(w)-H_i(w)
 =w(\widehat H_{i+1}(w)-H_{i+1}(w))+E(w,\widehat H_{i+1}(w)).
\]
Since $\|E\|_\infty+\Lip(E)\le\zeta$ on the module's input range and
$\Lip(\widehat H_{i+1})\le C+d_{i+1}$, the Lipschitz bounds for
products and compositions give
\[
 e_i\le e_{i+1}+\zeta,\qquad  d_i\le(1+C\zeta)d_{i+1}+e_{i+1}+C\zeta.
\]
Starting with $e_{k_0}=d_{k_0}=0$, we obtain $e_i\le(k_0-i)\zeta$.
For $k_0\zeta$ sufficiently small, all iterates thus stay in a fixed
bounded interval and backward induction gives $e_0+d_0\le Ck_0^2\zeta$.
Choose
\[
 \zeta\le\frac{\eta}{CM_\phi(k_0+1)^2}
\]
with a sufficiently small fixed factor.
The precision $\zeta$ can be chosen so that
$1+\log(1/\zeta)=O_{r_0}(1+\log(1/\eta))$, because
$\log M_\phi\le C_{r_0}\{1+\log(1/\eta)\}$.
Restoring the output factor $M_\phi$, the input factor $R_0^{-1}$, and the exact input clipping gives \eqref{eq:primitive-first-order}.
There are $O(1+\log(1/\eta))$ sequential multiplications, each of logarithmic size and depth.
The total size and depth are therefore $O_{r_0}(\{1+\log(1/\eta)\}^2)$, and the parameter magnitudes are bounded by $\eta^{-C_{r_0}}$.

For the reciprocal function with $a<b$, take dyadic nodes $a_j=2^ja$
from $j=0$ up to the first node $a_j\ge b$.
When $a=b$, use the two nodes $a$ and $2a$.
Use the piecewise linear nodal partition of unity on the full interval between the first and last nodes, with one-sided hats at its two ends, and restrict the resulting approximation to $[a,b]$.
There are $O(L)$ nodes.
On the support of the $j$th hat, the normalized variable $y=x/a_j$ lies in $[1/2,2]$.
For evaluation outside that support, clip $y$ to this interval.
The local polynomial approximation to $1/x$ is
\[
 Q_j(x)=\frac1{2a_j}\sum_{k=0}^{k_0}(1-y/2)^k.
\]
On the support of the $j$th hat, $0\le1-y/2\le3/4$, so the value and
derivative errors of $Q_j$ relative to $1/x$ are bounded by
\[
 Ca_j^{-1}(3/4)^{k_0},\qquad  C(k_0+1)a_j^{-2}(3/4)^{k_0},
\]
respectively.
Write $\lambda_j$ for the hat at $a_j$. Almost everywhere on its
support, $|\lambda_j'|\le C/a_j$, so the additional derivative term satisfies
\[
 \bigl|\lambda_j'(x)(Q_j(x)-1/x)\bigr|
 \le Ca_j^{-2}(3/4)^{k_0}.
\]
At most two hats are active on each
open grid interval. Thus $a_j^{-1}\le e^L$ and $\eta\ge e^{-L}$ allow us
to choose $k_0=\lceil CL\rceil$ so that the assembled value and Lipschitz
errors sum to at most $\eta/2$.

The geometric polynomial is evaluated by Horner's rule on $[0,3/4]$.
Its exact intermediate values and derivatives are bounded by fixed geometric sums.
We multiply the unscaled geometric sum by the exact hat using the
multiplication module, then apply the factor $(2a_j)^{-1}$ in the affine
output layer. The preceding error recursion controls the branch error
before this final scaling.
All rescaling coefficients and hat derivatives are bounded by $e^{CL}$.
We set the tolerance of each module to $e^{-C'L}$. For sufficiently
large fixed $C'$, the sum of the resulting errors over the $O(L)$
branches is at most $\eta/2$.
Each branch has size and depth at most $CL^2$.
Parallel evaluation gives size $CL^3$, depth $CL^2$, and parameter magnitudes at most $e^{CL}$.
\end{proof}

\subsection{Local analyticity and direct approximation}
\label{sec:analytic}

The estimates below control both the Taylor approximation on coarse
blocks and the population RK truncation error. For $1/3\le t<1$,
we center the posterior at the projection of $x/t$ onto $\mathcal K$.

\begin{lemma}[A complex neighborhood of the velocity]
\label{lem:tube-analytic}
Suppose $p$ is supported on $\mathcal K$ and $0<\kappa_0\le p\le M_0$ there.
There are $c,C>0$, depending only on $d,\kappa_0,M_0$, with the following
properties.
For $1/3\le t<1$ and every $x\in\R^d$, the velocity extends
holomorphically to
\begin{equation*}
 \mathcal U_{t,x}
 =\{(u,z)\in\mathbb C\times\mathbb C^d:
       |u-t|<c(1-t),\ \|z-x\|_\infty<c(1-t)\}.
\end{equation*}
Fix $y_0=\Pi_{\mathcal K}(x/t)$ at the real center. Subtracting the
velocity obtained by replacing the target by $y_0$ gives
\begin{equation}
 \sup_{\mathcal U_{t,x}}
 \left\|v_p(u,z)-\frac{y_0-z}{1-u}\right\|_2\le C.
 \label{eq:late-corrected-velocity}
\end{equation}
For every fixed $b\ge1$, there exist constants $c,C>0$ depending only on
$d,\kappa_0,M_0,b$ such that for all $A\ge1$, $0\le t\le2/3$ and
$x\in Q_{bA,t}$ the velocity is holomorphic on
\begin{equation}\label{eq:early-analytic-domain}
 |u-t|<c/(A+1),\qquad  \max_i|z_i-x_i|<c,
\end{equation}
and
\begin{equation}
 \left\|v_p(u,z)+\frac z{1-u}\right\|_2\le C.
 \label{eq:early-corrected-velocity}
\end{equation}
On the corresponding neighborhoods of real centers in $Q_{bA,t}$,
the full velocity has norm at most $C(A+1)$. In particular, for $0\le t<1$,
\begin{equation}
 \|\partial_tv_p(t,x)\|_2\le\frac{C(A+1)}{1-t},
 \qquad x\in Q_{bA,t}.
 \label{eq:natural-first-derivatives}
\end{equation}
\end{lemma}
\begin{proof}
At each real center $(t,x)$, let $\tilde\nu$ be the conditional law of
$Y$ given $X_t=x$ under the target density $p$.

\emph{The case $t\ge1/3$.} Set
\[
 a=1-t,\qquad  \sigma=a/t,\qquad  q_\perp=(x-ty_0)/a,\qquad  \widetilde Y=(y_0-Y)/\sigma.
\]
The definition of $q_\perp$ agrees with that in
Lemma~\ref{lem:projection-exponential} since setting $z=x/t$ there gives
$(z-y_0)/\sigma=(x-ty_0)/a$.
Thus $(x-tY)/a=q_\perp+\widetilde Y$. The posterior $\tilde\nu$ is the
weighted truncated Gaussian in Lemma~\ref{lem:projection-exponential},
which gives $\E_{\tilde\nu} e^{\theta_0\mathcal Q}\le C$ for $\theta_0=1/16$.
In the Gaussian exponents, we extend real inner products bilinearly
to complex vectors, without conjugation.
For $\Delta u=u-t$ and $\Delta z=z-x$, define
\[
 r=\frac a{a-\Delta u},\qquad  q_\perp(u,z)=\frac{z-uy_0}{1-u},\qquad  \lambda=\frac{u\sigma}{1-u}=r(1+\Delta u/t).
\]
Here $r$ is the ratio of the noise scale at the real center to the
perturbed noise scale. In $q_\perp(u,z)$ we hold $y_0$ fixed and write
$q_\perp=q_\perp(t,x)$ for the residual at the real center.
The perturbed noise is $q_\perp(u,z)+\lambda\widetilde Y$, so $\lambda$
rescales the displacement from $Y$ to $y_0$. The change in the
Gaussian exponent relative to the real center, after dropping terms
independent of $Y$, is
\begin{align}
 \Delta E
 &=-\frac{\lambda^2-1}{2}\|\widetilde Y\|_2^2
       -(\lambda q_\perp(u,z)-q_\perp)^\top \widetilde Y,\notag\\
 \lambda q_\perp(u,z)-q_\perp&=(\lambda r-1)q_\perp
       +\lambda\frac{\Delta z-\Delta u\,y_0}{a-\Delta u}.
 \label{eq:centered-complex-exponent}
\end{align}
For $|\Delta u|,\|\Delta z\|_\infty\le ca$, with $c\le1/8$,
$t\ge1/3$ and $a/t\le2$ imply
\[
 |\lambda^2-1|+|\lambda r-1|\le C_dc,\qquad  \left\|\lambda\frac{\Delta z-\Delta u\,y_0}{a-\Delta u}\right\|_2\le C_dc.
\]
The scalar multiple of $q_\perp$ in \eqref{eq:centered-complex-exponent}
enters the exponent through $q_\perp^\top\widetilde Y$, which lies
between $0$ and $\mathcal Q/2$. Together with
$\|\widetilde Y\|_2^2\le\mathcal Q$, this gives
\[
 |\Delta E|\le C_dc(\mathcal Q+\sqrt{\mathcal Q})\le C_dc(1+\mathcal Q).
\]
Choose $c$ so that $C_dc\le\theta_0/2$. The exponential moment and
$|e^w-1|\le|w|e^{|w|}$ then give
\[
 \begin{gathered}
 \E_{\tilde\nu}|e^{\Delta E}-1|\le Cc,\\
 \E_{\tilde\nu} e^{|\Delta E|}
   +\E_{\tilde\nu}[\|\widetilde Y\|_2e^{|\Delta E|}]\le C.
 \end{gathered}
\]
Reducing $c$ further makes the first quantity at most $1/4$, so the
normalizing denominator satisfies $|\E_{\tilde\nu}e^{\Delta E}|\ge3/4$.
Bayes' formula expresses the correction through the posterior mean of
$\widetilde Y$:
\begin{equation}
 v_p(u,z)=\frac{y_0-z}{1-u}
   -\frac{\sigma}{1-u}
       \frac{\E_{\tilde\nu}[\widetilde Y e^{\Delta E}]}{\E_{\tilde\nu} e^{\Delta E}}.
 \label{eq:centered-complex-ratio}
\end{equation}
The bounds on the numerator and denominator, together with
$|\sigma/(1-u)|\le C$, give \eqref{eq:late-corrected-velocity}. On each smaller
closed polydisc, the exponential moment gives an integrable bound
that justifies applying Cauchy's formula under the integral. Hence
the numerator and denominator are jointly holomorphic. The denominator
is nonzero, and the right-hand side of \eqref{eq:centered-complex-ratio}
agrees with $v_p$ for nearby real arguments.
For $x\in Q_{bA,t}$, one has $\|q_\perp\|_2\le C_{d,b}(A+1)$ and
$y_0-x=a(y_0-q_\perp)$, which bounds the explicit term by $C(A+1)$.

\emph{The case $t\le2/3$.} Remove the $Y$-independent part of the Gaussian kernel
and write the remaining exponent as
\[
 L(u,z;Y)=\frac{u}{(1-u)^2}z^\top Y
          -\frac{u^2}{2(1-u)^2}\|Y\|_2^2.
\]
In \eqref{eq:early-analytic-domain}, choosing $c$ sufficiently small
gives $|1-u|\ge1/6$. The two coefficient functions and their
derivatives are bounded there. Since $\|x\|_2\le C_{d,b}(A+1)$ and
$\|Y\|_2\le\sqrt d$, the change in the exponent from the real center
$(t,x)$ satisfies
\[
 \begin{gathered}
 \Delta E_0:=L(u,z;Y)-L(t,x;Y),\\
 |\Delta E_0|
 \le C_{d,b}\{(A+1)|u-t|+\|z-x\|_\infty\}\le C_{d,b}c.
 \end{gathered}
\]
The same denominator estimate gives
$|\E_{\tilde\nu} e^{\Delta E_0}|\ge3/4$ and
\[
 v_p(u,z)=\frac1{1-u}
       \frac{\E_{\tilde\nu}[Y e^{\Delta E_0}]}{\E_{\tilde\nu} e^{\Delta E_0}}
          -\frac z{1-u}.
\]
Both expectations are holomorphic by dominated integration.
The bound $\|Y\|_2\le\sqrt d$ and the estimate on $\Delta E_0$ give
\eqref{eq:early-corrected-velocity}. Adding back $-z/(1-u)$ yields
the full velocity bound, including at $t=0$.

\emph{Time derivative bounds.} Apply Cauchy's estimates in time to the corrected fields in
\eqref{eq:late-corrected-velocity} and
\eqref{eq:early-corrected-velocity}.
For $1/3\le t<1$, the time derivative of the corrected field is $O(a^{-1})$.
The explicit term in \eqref{eq:centered-complex-ratio} has time derivative
$(y_0-x)/a^2=(y_0-q_\perp)/a$, whose norm is at most $C(A+1)/a$ on the moving cube.
For $0\le t\le2/3$, the time derivatives of the corrected field and
of $-z/(1-u)$ are both $O(A+1)$. The two estimates imply
\eqref{eq:natural-first-derivatives}.
\end{proof}

\begin{proof}[Proof of Theorem~\ref{thm:analytic-network}]
\emph{Time and space grids.}
For $I=I_0$, use time spacing $c/(A+1)$ and a spatial grid of spacing
$c$ on $Q_{A,0}$, which contains $Q_{A,t}$ for every $t\in I_0$.
The grid on $I_0$ has $O(A+1)$ time nodes and $O((A+1)^d)$ spatial
nodes at each time. For $I=[1-2w,1-w]$, use spacing $cw$ in time and in
each spatial coordinate on a box containing
$[-2Aw,1+2Aw]^d$. There are $O(1)$ time nodes and
$O(w^{-d}+(A+1)^d)$ spatial nodes. Including a fixed number of
additional cell layers, the total number $N_{\mathrm{grid}}$ of grid nodes satisfies
\begin{equation*}
 N_{\mathrm{grid}}\le C\begin{cases}
 (A+1)^{d+1},&I=I_0,\\
 w^{-d}+(A+1)^d,&I=[1-2w,1-w].
 \end{cases}
\end{equation*}
Use linear hat functions $\theta_i(t)$ in time and tensor-product
hat functions $\psi_{ik}(x)$ in space.
Their products form a partition of unity with bounded overlap.
The extra layers cover a neighborhood of $\mathcal D_{I,A}$.
For a node $(t_i,x_k)$, apply Lemma~\ref{lem:tube-analytic} at
$(\Pi_I(t_i),x_k)$. The spatial grids lie in
$Q_{bA,\Pi_I(t_i)}$ for a fixed $b$, since $1-t\ge1/2$ on $I_0$
and $1-t\ge w$ on the later blocks. The time shift
$|t_i-\Pi_I(t_i)|$ is at most a fixed multiple of the time spacing.
Choose the spacings small enough that the analytic neighborhood at
the projected center contains the closed polydisc about $(t_i,x_k)$
with radii four times the respective spacings. At nodes with $t_i<0$,
we use the analytic continuation from $(0,x_k)$.
For the remaining estimates in the early case, use the scale $w=1$.

\emph{Taylor approximation and assembly.}
Center the coordinates at each node and divide by the respective grid
spacings. Each nodal support then lies in $[-1,1]^{d+1}$, and the
analytic radius in each coordinate is at least four. By Cauchy's estimates,
the normalized Taylor coefficients satisfy
$\|c_{ik,\gamma}\|_\infty\le C(A+1)4^{-|\gamma|}$.
Let $P_{ik}$ be the Taylor polynomial of the velocity at node $(t_i,x_k)$,
truncated at degree $k_T=\lceil C\Lambda_w\rceil$ in each variable.
The value error is at most $C(A+1)2^{-k_T}$.
Differentiation introduces polynomial factors in $k_T$, absorbed by
the change from $4^{-k_T}$ to $2^{-k_T}$.
Every inverse grid spacing is bounded by
$C(A+1+w^{-1})\le C(A+1)/w$.
For the exact piecewise polynomial assembly
\[
 H(t,x)=\sum_{i,k}\theta_i(t)\psi_{ik}(x)P_{ik}(t,x),
\]
the identities $\sum_{i,k}\theta_i\psi_{ik}=1$ and
$\sum_{i,k}D(\theta_i\psi_{ik})=0$, together with bounded overlap,
therefore give
\[
 \begin{gathered}
 \|H-v\|_{\infty,2,\mathcal D_{I,A}}\le C(A+1)2^{-k_T},\\
 \|D_x(H-v)\|_{\op}+\|\partial_t(H-v)\|_2
 \le C(A+1)^2w^{-1}2^{-k_T}.
 \end{gathered}
\]
On the grid neighborhood of $\mathcal D_{I,A}$, the value bound holds
everywhere and the derivative bound almost everywhere.
Increasing the constant in $k_T$ makes the value and first-derivative
errors at most $\epsilon/C$.

\emph{Network realization.}
Use the multiplication modules from Lemma~\ref{lem:high-primitives}.
On a fixed rectangle, each module has size and depth at most
$C\{1+\log(1/\zeta)\}$, and its uniform and Lipschitz errors sum to at most $\zeta$.
Expand each $P_{ik}$ in monomials of the normalized coordinates,
keeping the hats as factors. Let $M$ be the number of resulting product
terms. Then
\[
 M\le C_d N_{\mathrm{grid}}(k_T+1)^{d+1}.
\]
Each term contains at most $q_*=C_d(k_T+1)$ factors, drawn from a
fixed number of normalized coordinate and nodal functions, with
repetitions. Clip the normalized coordinates to $[-1,1]$.
Whenever clipping changes a coordinate, the corresponding nodal factor
vanishes. Hence clipping leaves $H$ unchanged on the required region.
The one-dimensional hats and clipping maps have exact ReLU
representations of fixed size.
Each distinct factor has Lipschitz constant at most $C(A+1)/w$
as a function of the original inputs.

Evaluate every product by successive multiplications and pad shorter
factor lists with ones. We use a fixed number of positive and negative
channels to carry the distinct factors and the current product.
On the cube of distinct factor values, let $U_r$ and $\widehat U_r$ be
the exact and approximate products of the first $r$ factors. Set
$E_r=\|\widehat U_r-U_r\|_\infty+\Lip(\widehat U_r-U_r)$.
For the next factor $a$, the new error is
$(\widehat U_r-U_r)a+e(\widehat U_r,a)$, where $e$ is the multiplication
module's error. Since $\|a\|_\infty,\Lip(a)\le1$ and $\Lip(U_r)\le r$,
the product and composition inequalities give
\[
 E_{r+1}\le 2E_r+\zeta(r+2+E_r)
 \le C_0E_r+C_0(r+1)^2\zeta
\]
for a fixed $C_0>1$, as long as the approximate product stays in the
fixed input range of the module.
For each product term, choose the accumulated error tolerance $\eta$
and the tolerance $\zeta$ for each multiplication by setting
\[
 \eta=\frac{c\epsilon w}
           {M(A+1)^2(k_T+1)^2},\qquad  \zeta=\frac{\eta}{C_1(q_*+1)^2C_0^{2q_*}}.
\]
For sufficiently large fixed $C_1$, induction gives $E_r\le\eta$ at each stage.
Since $|U_r|\le1$ and $\eta\le1$, the approximate
products stay in $[-2,2]$, so the module can be taken on this fixed range.
Composing with the clipped factor map multiplies the error seminorm by
at most $C(A+1)/w$, because the number of distinct factors is fixed.
The sup norm error can only decrease under restriction to the image
of that map. For the weighted sum of products, the uniform and
Lipschitz errors sum to at most $\epsilon/C$.

The node count gives $\log M+k_T+\log(1/\eta)\le C\Lambda_w$.
Since $q_*\le C(k_T+1)$, we have
\[
 \log(1/\zeta)
 =\log(1/\eta)+\log C_1+2\log(q_*+1)+2q_*\log C_0
 \le C\Lambda_w.
\]
Each product uses at most $q_*$ multiplication modules, so its size
and depth are at most $C\Lambda_w^2$. We equalize the depths of the
products before parallel evaluation. A final affine layer sums their outputs.
The resulting network has size at most $C N_{\mathrm{grid}}\Lambda_w^{d+3}$
and depth at most $C\Lambda_w^2$.
Each module includes a fixed number of channels carrying the inputs,
so no extra factor of depth enters the count.

All affine normalizations, hat slopes, and coefficients are bounded
by $\exp\{C\Lambda_w\}$. Substituting the two node counts
proves \eqref{eq:analytic-budgets} and the early-time bounds.
The first-order bounds on $G-v$ hold almost everywhere on a slightly
larger convex moving region. Mollify with a nonnegative smooth kernel
and integrate the derivative bounds along each interior segment.
Letting the kernel radius tend to zero and using continuity on the
boundary gives \eqref{eq:analytic-joint-error}.
Adding the spatial Lipschitz error to the one-sided expansion bound of $v_p$
proves the final assertion of the theorem.
\end{proof}

\subsection{The piecewise polynomial density approximation}
\label{app:density-approximation}

\begin{proof}[Proof of Proposition~\ref{hs:surrogate}]
On the grid with nodes $0,h,\ldots,1$, define
\[
 \lambda_j(u)=\left(1-\frac{|u-jh|}{h}\right)_+,
 \qquad j=0,\ldots,M_h,\quad u\in[0,1].
\]
With the boundary hats restricted to $[0,1]$, the functions $\lambda_j$
are nonnegative and satisfy $\sum_j\lambda_j=1$ on this interval.
For each grid vertex $b=(b_1,\ldots,b_d)$, put
\[
 w_b(y)=\prod_{j=1}^d\lambda_{b_j/h}(y_j),\qquad  (\mathcal T_b p)(y)=\sum_{|\gamma|\le m_s}
          \frac{D^\gamma p(b)}{\gamma!}(y-b)^\gamma.
\]
Then $\sum_bw_b=1$. At most $2^d$ weights are nonzero in each open
grid cube, and $\sum_b\|\nabla w_b\|_2\le C_dh^{-1}$ there. Define
\[
 \tilde g_h(y)=\sum_bw_b(y)(\mathcal T_b p)(y),\qquad y\in \mathcal{K}.
\]
For each vertex $b$ of a grid cell containing $y$, the segment from $y$ to
$b$ lies in $\mathcal K$ and has length at most $\sqrt d\,h$.
For $s>1$, Taylor's formula and bounded derivatives of $p$ give
\[
 |(\mathcal T_b p)(y)-p(y)|\le Ch^s,\qquad  \|\nabla(\mathcal T_b p)(y)\|_2\le C.
\]
For $s=1$, these bounds follow from Lipschitz continuity of $p$ and
the fact that $(\mathcal T_b p)(y)=p(b)$ is constant in $y$.
The nonnegative partition of unity yields
$\|\tilde g_h-p\|_{\infty,\mathcal{K}}\le Ch^s$.
Inside each open grid cube, differentiating the interpolant and
subtracting $p\sum_b\nabla w_b=0$ gives
\[
 \nabla\tilde g_h
 =\sum_b(\mathcal T_b p-p)\nabla w_b
   +\sum_bw_b\nabla(\mathcal T_b p).
\]
Its norm is at most $C(h^{s-1}+1)\le C$. Integration along segments in
each open cube and continuity of $\tilde g_h$ give the same Lipschitz
bound on each closed cube. Splitting any segment in $\mathcal K$ into
finitely many pieces lying in closed cubes yields
$\Lip(\tilde g_h|_{\mathcal K})\le C$.

Set $c_h=\int_{\mathcal{K}}\tilde g_h$ and define
$g_h=\tilde g_h/c_h$ on $\mathcal{K}$, with value zero outside $\mathcal{K}$.
Since $\mathcal{K}$ has volume one, $|c_h-1|\le Ch^s$. Choose $h_0$ small
enough that the density approximation error is at most $\kappa/4$
and $|c_h-1|\le1/4$. Since $\kappa\le1\le M_s$, these bounds imply
\eqref{hs:surrogate-positive}. The identity
\[
 g_h-p=c_h^{-1}(\tilde g_h-p)+(c_h^{-1}-1)p
\]
gives \eqref{hs:surrogate-value}. The bound
$\Lip(g_h|_{\mathcal K})=c_h^{-1}\Lip(\tilde g_h|_{\mathcal K})\le C$
proves \eqref{hs:surrogate-lip}.

For the coefficient bounds, write a cell as $Q=c+[0,h]^d$ and put
$y=c+hu$. Each active hat factor is either $u_j$ or $1-u_j$.
Its associated vertex has the form $b=c+h\eta$ with
$\eta\in\{0,1\}^d$, and
\[
 (\mathcal T_b p)(c+hu)=\sum_{|\gamma|\le m_s}
 \frac{D^\gamma p(b)}{\gamma!}h^{|\gamma|}(u-\eta)^\gamma.
\]
The coefficients in this expression have a fixed bound. Multiplying
by the hat factors and summing over the vertices increases the
total degree by at most $d$ and each coordinate degree by at most
one. Division by $c_h$ preserves the coefficient bounds. Finally,
substituting $u=(y-c)/h$ in each monomial and expanding
$(y-c)^\gamma$ gives coefficients bounded by
$Ch^{-(m_s+d)}$, since $\|c\|_\infty\le1$ and $h\le1$.
Only a fixed number of monomials occur on each cell.
\end{proof}

\subsection{Gaussian integral networks}
\label{app:integral-network-proof}

\begin{proof}[Proof of Proposition~\ref{prop:high-integral-network}]
On $\mathcal D_{I,A}$ we have $1/3\le t\le1-\delta$.
Write $a=1-t$, $\sigma=a/t$, and $z=x/t$.
To control derivatives up to the boundary, we work on the open neighborhood
$1/4<t<1-\delta/2$, $x\in\operatorname{int}Q_{2A,t}$. There,
\[
 \delta/2<\sigma<3,\qquad  \|z\|_2\le C_d(A+1),\qquad  \operatorname{dist}_\infty(z,[0,1]^d)\le\sigma(2A+1).
\]
Use the convolution $q$ and noise-weighted numerators $\tilde q$ in
\eqref{eq:integral-convolution} and the velocity representation
\eqref{eq:high-v-ratio}.

To bound the denominator, project $z$ onto the support and choose a box in $[0,1]^d$ containing this projection, with side length $\min(\sigma/2,1/2)$.
Every point in the box lies within $\sigma(2A+2)$ of $z$ in each coordinate.
Since $\sigma<3$, each side has length at least $\sigma/6$, so the box has
volume at least $6^{-d}\sigma^d$.
Consequently,
\begin{equation*}
 q\ge c\kappa_0e^{-C_d(A+2)^2}=:4\underline q,\qquad  q\le M_0,\qquad  |\tilde q_j|\le M_0\E|Z_j|.
\end{equation*}
In particular, $\underline q^{-1}\le e^{C\Lambda}$.

Consider a density cell $Q=\prod_i[c_i^-,c_i^+]$ and a monomial $y^\gamma$ on this cell.
Under $u_i=(z_i-y_i)/\sigma$, the integration limits are reversed,
giving the lower and upper limits
\[
 z_i^-=(z_i-c_i^+)/\sigma,\qquad  z_i^+=(z_i-c_i^-)/\sigma.
\]
In terms of the Gaussian moment primitives $\phi_j$ from
Lemma~\ref{lem:high-primitives}, the substitution $y=z-\sigma u$ gives
the monomial's contribution as
\begin{equation}\label{eq:high-cell-expression}
 \sum_{r\le\gamma}\binom{\gamma}{r}
 z^{\gamma-r}(-\sigma)^{|r|}
 \prod_{i=1}^d
 \{\phi_{r_i+e_i}(z_i^+)-\phi_{r_i+e_i}(z_i^-)\}.
\end{equation}
Here $e=0$ gives the denominator, while $e$ equal to the $j$th coordinate vector gives the $j$th numerator.
Summing these expressions with the coefficients of the cell polynomials gives $q$ and $\tilde q$.

The integration limits can be written directly as
\[
 z_i^\pm=\frac{x_i-tc_i^\mp}{1-t}.
\]
Their values and first derivatives in $(t,x)$ are bounded by $C(A+1)\delta^{-2}$.
There are at most $Ch^{-d}$ cells. The polynomial coefficients on each
cell have magnitude at most $Ch^{-\beta_0}$.
The number of arithmetic operations and evaluations of Gaussian
primitives per cell is bounded by a constant depending only on $d,r_0$.
All intermediate functions in the exact calculation and their first two
derivatives are therefore bounded by $e^{C\Lambda}$ on the enlarged moving region.
The Gaussian primitives in \eqref{eq:high-cell-expression} have orders
at most $r_0+1$ and bounded first and second derivatives on the real line.
We use the global value and Lipschitz error bounds in
Lemma~\ref{lem:high-primitives}, which include the error from clipping
the primitive inputs.

Apply Lemma~\ref{lem:high-primitives} with maximum order $r_0+1$ and module
error $\eta=e^{-C_1\Lambda}$, where $C_1$ is a sufficiently large fixed constant.
For multiplication, the rescaled approximation intervals leave a fixed
margin around the exact input ranges. The positive input intervals for
reciprocal modules leave a margin proportional to their lower bounds,
so the approximated inputs stay within these intervals at the chosen
module accuracy.
Multiplication on ranges of magnitude $e^{C\Lambda}$ is reduced to multiplication on a fixed rectangle by affine rescaling.
The rescaling changes the parameter bounds and the required module
accuracy by factors of at most $e^{C\Lambda}$.
To propagate first-order errors through a scalar composition, use
\begin{equation*}
 \Lip(F(\hat u)-F(u)) \le \|F'\|_\infty\Lip(\hat u-u)
     +\|F''\|_\infty\|\hat u-u\|_\infty\Lip(u).
\end{equation*}
The additional term $(\widehat F-F)\circ\hat u$ is controlled by
$\Lip(\widehat F-F)\Lip(\hat u)$.
The product rule gives the corresponding estimate for multiplication.
Since the length of each sequence of cell operations is fixed, the cumulative error amplification is at most $e^{C_2\Lambda}$.
The sum over cells adds a factor of at most $Ch^{-d}\le e^{C\Lambda}$.
For any fixed $C_3$, a sufficiently large $C_1$ keeps the value and
first-order errors in $q,\tilde q$ below $\epsilon e^{-C_3\Lambda}$.

Approximate $q$ with uniform error less than $\min\{\underline q,1/2\}$
and clip the network output to $[\underline q,M_0+1]$ before division.
Since $4\underline q\le q\le M_0$ on the enlarged moving region,
clipping is inactive there and preserves the derivative approximation.
The numerator can be clipped to a fixed interval containing its exact range with a strict margin.
The first two derivatives of the reciprocal on the denominator interval are bounded by $e^{C\Lambda}$.
Another application of Lemma~\ref{lem:high-primitives}, followed by multiplication and the final division by $t$, gives the required value and first-order errors in~\eqref{eq:high-v-ratio}.

The networks for Gaussian primitives and reciprocals have sizes at most
$C\Lambda^2$ and $C\Lambda^3$, respectively, and depth at most $C\Lambda^2$.
In each cell, a fixed number of signed identity channels carry intermediate
values across modules and pad outputs to a common depth at a cost of
$O(\Lambda^2)$ parameters per cell. An affine
layer sums the cell outputs before the final reciprocal and
multiplications. Thus the size and width are at most $Ch^{-d}\Lambda^3$,
and the depth is at most $C\Lambda^2$, proving
\eqref{eq:integral-network-budgets}.
All rescaling coefficients, cell coefficients, and reciprocal thresholds
are bounded by $e^{C\Lambda}$.
The first-order bounds on the enlarged region give
\eqref{eq:integral-joint-error} by the same segment argument as in the
proof of Theorem~\ref{thm:analytic-network}.
\end{proof}

\subsection{Damping outside a rectangle}
\label{app:damping}

\begin{proof}[Proof of Lemma~\ref{lem:bounded-osl-extension}]
The damping term vanishes on $K$, and the output is not clipped there because $B_0<B$.
Both $\Pi_K$ and $\Id-\Pi_K$ are $1$-Lipschitz.
Coordinatewise clipping is also $1$-Lipschitz in the Euclidean norm, which proves \eqref{eq:extension-global-output} and \eqref{eq:extension-global-lip}.

For the expansion bound, partition the input space according to which coordinates project onto the boundary of $K$.
The separating coordinate hyperplanes have Lebesgue measure zero.
In each remaining region, the projection lies in the relative interior of a fixed face.
Let $\mathcal I$ denote the set of free coordinates on this face.
The restriction of $G_0$ to the face is Lipschitz and hence differentiable almost everywhere in its free coordinates.
Taking directional limits in \eqref{eq:extension-core-osl} along this
face shows that the derivative block $D_{11}$ from free inputs to free
outputs satisfies
\[
 \frac{D_{11}+D_{11}^\top}{2}\preceq\ell_{G_0} I.
\]
The tangential derivative from the free inputs to the remaining
outputs has operator norm at most $L_x$.

For each $j\in\mathcal I$, the damping term in coordinate $j$ is zero, so this output is never clipped.
Among the other coordinates, distinguish those whose outputs are unsaturated and those whose outputs are saturated.
After a simultaneous permutation of the input and output coordinates, the Jacobian of the extension has the form
\[
 \begin{gathered}
 D(\operatorname{Ext}(G_0))=
 \begin{pmatrix}
 D_{11}&0&0\\
 D_{21}&-\gamma I&0\\
 0&0&0
 \end{pmatrix},\\
 \|D_{21}\|_{\op}\le L_x,
 \end{gathered}
\]
almost everywhere.
A Lipschitz scalar function has derivative zero almost everywhere on each of its level sets, so the values exactly at a clipping threshold do not add derivative terms.
For any vector $(u,w,z)$,
\begin{align*}
 (u,w,z)^\top D(\operatorname{Ext}(G_0))(u,w,z)
 &\le\ell_{G_0}\|u\|_2^2+L_x\|u\|_2\|w\|_2-\gamma\|w\|_2^2\\
 &\le(\ell_{G_0}+a_0)\|u\|_2^2\\
 &\le(\ell_{G_0}+a_0)(\|u\|_2^2+\|w\|_2^2+\|z\|_2^2).
\end{align*}
The last inequality uses $\ell_{G_0}+a_0\ge0$.
Convolution with a smooth nonnegative kernel preserves this matrix
inequality, which holds almost everywhere.
Integrating the smoothed inequality along a line segment and then letting the smoothing scale tend to zero proves \eqref{eq:extension-global-osl}.
\end{proof}

\section{Proofs of the statistical and numerical error bounds}
\label{app:statistical-proofs}

We transfer covers of the core networks to the extended branches and
prove that a measurable empirical minimizer exists. The oracle inequality
separates the fluctuations from the target observations and the fresh
draws. The resulting regression bound also controls the velocity error
in randomized RK sampling. We conclude by constructing an admissible
explicit tableau for each fixed order.

\subsection{Covering numbers and measurable minimization}
\label{app:entropy-erm-proof}

\begin{proof}[Proof of Proposition~\ref{prop:entropy-erm}]
By \eqref{eq:extension-cover-contraction}, it suffices to cover the cores on
$\mathcal D_{I,A}$, where the input coordinates are bounded by $C_d(A+1)$
uniformly over $I\subset[0,1)$.

We cover the core networks by sparsity pattern, following the
parameter-covering arguments of Schmidt-Hieber~\cite[Lemma~5]{schmidthieber2020} and
Suzuki~\cite[Lemma~3]{suzuki2019adaptivity}.
Padding every hidden layer to width $\lfloor\mathsf W\rfloor$ with zero
units preserves the realized function, depth, and parameter budgets. Fix a depth and a sparsity pattern in this representation.
If two parameter vectors differ by at most $a$ in each coordinate,
propagation of the error through the layers gives
\[
 \begin{aligned}
 &\sup_{\|z\|_\infty\le C_d(A+1)}
 \|G_\theta(z)-G_{\theta'}(z)\|_2
 \le C_d \mathsf{L}(A+1)
     \{(\mathsf{W}+d+2)(\mathsf{B}+1)\}^{\mathsf{L}}a.
 \end{aligned}
\]
The input norm is at most $C_d(A+1)$. Each layer multiplies the
preceding bound by at most $(\mathsf{W}+d+2)(\mathsf{B}+1)$.
The difference at the next layer is bounded by the propagated difference
plus the parameter perturbation times the preceding layer bound.
Iterating this recursion gives the factor $\mathsf{L}$ above.

At each depth there are at most $\mathsf L(\mathsf W+d+2)^2$ weight and
bias positions. Choosing at most $\mathsf S$ positions and counting
over depths gives at most
$\{C \mathsf{L}(\mathsf{W}+d+2)^2\}^{\mathsf{S}+1}$ patterns.
Partition each selected parameter interval $[-\mathsf{B},\mathsf{B}]$
into subintervals of length at most $a$. From every parameter box that
meets the feasible set, select one feasible point. Choose $a$ so that the
parameter perturbation bound is at most $\rho$ to obtain an internal cover. Counting the
boxes and sparsity patterns proves \eqref{eq:entropy-general}.
Under \eqref{hs:network-budgets},
\[
 \mathsf{L}\le C\Lambda^2,\qquad  \log(\mathsf{S}+1)+\log(\mathsf{W}+1)+\log(\mathsf{B}+1)+\log(A+1)\le C\Lambda.
\]
Substitution proves \eqref{hs:entropy}.

For each depth and sparsity pattern, the parameters lie in a finite-dimensional
closed box, with zero allowed at every selected position. Network
evaluation is continuous in the parameters. On the fixed domain
$\mathcal D_{I,A}$, each output
bound, spatial Lipschitz bound, and one-sided expansion constraint is an intersection
of closed inequalities involving function values. The feasible parameter set
is therefore compact. The disjoint union over the finitely many
representations is a compact metric space, nonempty because the zero
core is feasible.

Equip the sample space with its product Borel $\sigma$-algebra. The
empirical objective is Borel measurable in the sample and continuous in
the parameters. It attains its minimum, and the measurable minimum
theorem gives a Borel measurable parameter selection.
The parameter perturbation bound gives continuity of the map from
parameters to extended fields in the uniform norm. Composing this map
with the parameter selection yields a Borel measurable empirical
minimizer in that norm. The outputs are uniformly bounded and
$\E\|U\|_2^2<\infty$, so dominated convergence gives continuity of the
population risk in the parameters and hence measurability at the
selected minimizer.

For the switched class, the finite product of the compact branch
parameter spaces is compact. The fixed routing makes evaluation
measurable in $(t,x)$ and continuous in the parameters.
For any two switched fields $f$ and $\tilde f$,
\[
 \|f-\tilde f\|_{\infty,2}
 =\max_{0\le j<J}\|f_j-\tilde f_j\|_{\infty,2}.
\]
Indeed, time projection reduces each branch supremum to $I_j$.
On the interior of $I_j$ the branch agrees with the switched field,
and continuity recovers both endpoint values from within the block.
Thus switching and recovery of the branch tuple are continuous in the
uniform norm. The same selection argument gives a Borel measurable
minimizer and a measurable population risk for the product class.

Almost surely, no training time lies on a block boundary. On this
event, the empirical risk decomposes as a sum over the training
intervals $\widetilde I_j$. Since the feasible class is a product
and the $j$th summand depends only on $f_j$, every global minimizer
minimizes each summand over the corresponding branch class.
\end{proof}

\subsection{Proof of the oracle inequality for fresh draws}
\label{app:product-oracle-proof}

\begin{proof}[Proof of Lemma~\ref{lem:product-oracle}]
We use the notation of \eqref{eq:visit-decomposition}, with $P$ the
law of $Y$ and $Q$ the law of $(T,Z)$.
Clip each coordinate of $U$ to $[-R,R]$ to obtain $U^R$. Choose a Borel
measurable $v_P^R$ taking values in $[-R,R]^d$ such that
$v_P^R(T,X_T)=\E[U^R\mid T,X_T]$ almost surely. Define
\[
 \begin{split}
 D_f(Y,T,Z)&=\Ind_{\{T\in I\}}\|f(T,X_T)-v_P^R(T,X_T)\|_2^2,\\
 g_f(Y,T,Z)&=\Ind_{\{T\in I\}}
       \bigl(\|f(T,X_T)-U^R\|_2^2-\|v_P^R(T,X_T)-U^R\|_2^2\bigr),\\
 \mathcal R_I^R(f)&=PQg_f=PQD_f,\\
 k_f(Y)&=QD_f(Y).
 \end{split}
\]
Since $\E[g_f\mid T,X_T]=D_f$, both $PQg_f$ and $PQD_f$ equal the
excess risk for the clipped response $U^R$.
Factoring the difference of squares and using the bounds on $f$,
$U^R$, and $v_P^R$ gives
\[
 \begin{gathered}
 |g_f|\le CR^2\Ind_{\{T\in I\}},\qquad
 g_f^2\le CR^2D_f,\\
 0\le k_f\le CR^2\pi,\qquad Pk_f=\mathcal R_I^R(f) .
 \end{gathered}
\]
The bound on $k_f$ uses independence of $T$ and $Y$. Applying Cauchy--Schwarz
under $Q$ on $\{T\in I\}$ gives
\[
 |Qg_f|\le CR^2\pi,\qquad
 P[(Qg_f)^2]\le\pi PQg_f^2\le CR^2\pi \mathcal R_I^R(f).
\]

If $H_{\mathcal F}(\rho)=+\infty$, the bound is immediate. Otherwise,
fix an internal $\rho$-net of $\mathcal F$ and set
$\Gamma_\rho=H_{\mathcal F}(\rho)+\xi+1$. Since $P[k_f^2]\le CR^2\pi \mathcal R_I^R(f)$,
Bernstein's inequality, followed by a union bound and Young's
inequality, gives simultaneously on the net, outside an event of
probability at most $e^{-\xi}/2$,
\begin{align}
 |(P_n-P)Qg_f|&\le\omega \mathcal R_I^R(f)+C_\omega R^2\pi\Gamma_\rho/n,\notag\\
 P_nk_f&\le2\mathcal R_I^R(f)+CR^2\pi\Gamma_\rho/n.
 \label{eq:product-target-variance}
\end{align}
Here $\omega>0$ is a fixed constant to be chosen small.

For each fixed $f$ in the net, the summands in $\E_N g_f$ are independent
given $Y_1,\ldots,Y_n$ and bounded in absolute value by $CR^2$ after
centering. Their average satisfies
\[
 \operatorname{Var}(\E_N g_f\mid Y_1,\ldots,Y_n)
 \le \frac{m}{N^2}\sum_{i=1}^n Q[g_f(Y_i,\cdot)^2]
 \le \frac{CR^2}{N}P_nk_f.
\]
Given the target observations, Bernstein's inequality and a union bound
over the same deterministic net give, with failure probability at most $e^{-\xi}/2$,
\[
 |\E_N g_f-P_nQg_f|
 \le C\sqrt{R^2(P_nk_f)\Gamma_\rho/N}
        +CR^2\Gamma_\rho/N .
\]
The unconditional failure probability is also at most $e^{-\xi}/2$
after averaging over the target observations. By a union bound, both
estimates hold with probability at least $1-e^{-\xi}$.
On this joint event, substitute the bound on $P_nk_f$ from
\eqref{eq:product-target-variance} into the conditional Bernstein bound.
Young's inequality and $\sqrt{\pi/(nN)}\le(\pi/n+1/N)/2$ then give
\[
 |\E_N g_f-P_nQg_f|
 \le \omega \mathcal R_I^R(f)+C_\omega R^2\Gamma_\rho(\pi/n+1/N).
\]
We add the first bound in \eqref{eq:product-target-variance} to control
$|\E_N g_f-PQg_f|$ uniformly on the net.
For $f,\tilde f\in\mathcal F$ with
$\|f-\tilde f\|_{\infty,2}\le\rho$, we have
$|g_f-g_{\tilde f}|\le CR\rho\Ind_{\{T\in I\}}$ and
$|\mathcal R_I^R(f)-\mathcal R_I^R(\tilde f)|\le CR\rho\pi$.
Taking $\omega$ small and extending from the net gives
\begin{equation}
 |\E_N g_f-\mathcal R_I^R(f)|
 \le \tfrac12 \mathcal R_I^R(f)+CR^2\Gamma_\rho(\pi/n+1/N)+CR\rho,
 \qquad f\in\mathcal F,
 \label{eq:product-uniform-deviation}
\end{equation}
on the same event.

On the event $\mathcal A_R$ defined in Section~\ref{subsec:flow-oracle},
clipping leaves all training responses unchanged, so
${\E_N g_f=\widehat{\mathcal L}_I(f)-\widehat{\mathcal L}_I(v_P^R)}$.
Thus every minimizer $\hat f_I$ of $\widehat{\mathcal L}_I$ over $\mathcal F$
satisfies $\E_N g_{\hat f_I}\le\E_N g_{\tilde f}$ for all $\tilde f\in\mathcal F$.
On the intersection of $\mathcal A_R$ with the event in
\eqref{eq:product-uniform-deviation}, we apply the deviation bound to
$\hat f_I$ and $\tilde f$. We then take the infimum over
$\tilde f\in\mathcal F$ to obtain
\[
 \mathcal R_I^R(\hat f_I)\le 3\inf_{f\in\mathcal F}\mathcal R_I^R(f)
    +CR^2\Gamma_\rho(\pi/n+1/N)+CR\rho .
\]
A Gaussian tail bound and conditional Jensen's inequality give
\[
 \begin{split}
 \PP(\mathcal A_R^c)&\le CN e^{-cR^2},\\
 \E[\Ind_{\{T\in I\}}\|v_P^R(T,X_T)-v_P(T,X_T)\|_2^2]
 &\le\E[\Ind_{\{T\in I\}}\|U^R-U\|_2^2]
 \le C\pi(1+R^2)e^{-cR^2}.
 \end{split}
\]
The last inequality uses independence of $T$ from $(Y,Z)$ and the
bounded support of $Y$. The squared triangle inequality gives, for every $f\in\mathcal F$,
\[
 \begin{aligned}
 \mathcal R_I(f)&\le 2\mathcal R_I^R(f)+C\pi(1+R^2)e^{-cR^2},\\
 \mathcal R_I^R(f)&\le 2\mathcal R_I(f)+C\pi(1+R^2)e^{-cR^2}.
 \end{aligned}
\]
Applying the first bound to $\hat f_I$ and the second to each comparison
field $\tilde f$ gives \eqref{eq:product-oracle-hp}.
\end{proof}

\subsection{Proof of the Runge--Kutta bound}
\label{app:rk-analysis}

\begin{proof}[Proof of Proposition~\ref{prop:rk-sampling}]
Write $B=B_{\mathrm{rk}}$, $r=r_{n,N}$, and $v=v_p$ in this proof.
For a step $(t,\Delta)$ on $I_j$, set $s_i=t+c_i\Delta$.
We first bound the population truncation error in
\eqref{eq:rk-local-split} on the moving cube
$Q_{B,t}=[-B(1-t),1+B(1-t)]^d$.

\emph{Truncation error for the population field.}
For $x\in Q_{B,t}$, Lemma~\ref{lem:tube-analytic} provides a complex
neighborhood with time radius $cw_j/B$, spatial radius $cw_j$, and
velocity bound $CB$. These radii follow from the early-time conclusion
on $I_0$ and from $w_j\le1-t\le2w_j$ on the later blocks.
For a complex step $\zeta$ in a disk of radius $c_{\mathrm{rk}}w_j/B$,
the exact step is the value at $u=1$ of
\[
 x(u)=x+\zeta\int_0^u v(t+\zeta a,x(a))\,da,\qquad 0\le u\le1.
\]
On a smaller spatial polydisc, Cauchy's estimate bounds the spatial
derivative by $CB/w_j$. For sufficiently small $c_{\mathrm{rk}}$,
the integral map is a contraction on continuous paths in that
polydisc. Uniform convergence of the Picard iterates gives holomorphy in $\zeta$.
The explicit RK recursion is holomorphic on the same disk after
reducing $c_{\mathrm{rk}}$ to keep its finitely many stages in the
polydisc. Both terminal displacements are bounded by
$C_{\mathrm{rk}}B|\zeta|$ there. Adjoin the equation $\dot t=1$ to apply
the classical order condition to an autonomous system. The row sums
$c_i=\sum_{i'<i}a_{ii'}$ give the stage times $t+c_i\zeta$, and
$\sum_i\omega_i=1$ gives the time update $t+\zeta$. The order condition
therefore makes the difference vanish to order at least $k+1$ at zero.
Dividing the difference by $\zeta$ and applying the Schwarz lemma with
a zero of order $k$ gives, for real $\Delta\le c_{\mathrm{rk}}w_j/B$,
\begin{equation}\label{eq:rk-population-defect}
 \|\Psi^v_{t,\Delta}(x)-\Phi^v_{t,\Delta}(x)\|_2
 \le C_{\mathrm{rk}} B\Delta(B\Delta/w_j)^k .
\end{equation}

\emph{First-order expansions of the population stages.}
Write $\vartheta=\Delta/w_j$ and
$e_j(u)=\|f_j(u,\cdot)-v(u,\cdot)\|_{L^2(P_u)}$.
Let $z_i^v$ and $z_i^{f_j}$ denote the RK stage maps in
\eqref{eq:rk-step} associated with $v$ and $f_j$, respectively. Write
$F_i=\Phi^v_{t,c_i\Delta}$, the population flow map from $t$ to the stage time $s_i$.
We first compare the maps $z_i^v$ and $F_i$ and their spatial Jacobians.

On a fixed enlargement of $Q_{B,u}$, Proposition~\ref{prop:lipschitz-osl}
and Lemma~\ref{lem:tube-analytic} give, for $u\in I_j$,
\[
 \|v\|_2\le CB,\qquad \|D_xv\|_{\op}\le C/w_j,\qquad
 \|\partial_t v\|_2\le CB/w_j,
\]
\[
 \|D_x^2v\|_{\op}\le C/w_j^2,\qquad
 \|\partial_t D_xv\|_{\op}\le CB/w_j^2 .
\]
The last two estimates follow by applying Cauchy's estimates to
the bounded corrections in \eqref{eq:late-corrected-velocity} and
\eqref{eq:early-corrected-velocity}. The subtracted fields are affine in
space and their mixed derivatives are of order $w_j^{-2}$.
Here the norm of $D_x^2v$ is the operator norm as a bilinear map.
For $x\in Q_{B,t}$ and $\vartheta\le c_{\mathrm{rk}}/B$, the stage
recursion and the population integral equation keep all intermediate
positions within a fixed enlargement of the moving cube. Indeed,
the enlargement absorbs both the displacement of size
$C_{\mathrm{rk}}B\Delta$ and the variation of $1-u$ between $w_j$ and
$2w_j$.

For $G\in\{z_i^v,F_i\}$ and $x\in Q_{B,t}$, we have
\begin{equation}\label{eq:rk-stage-first-order}
 \begin{aligned}
 G(x)&=x+c_i\Delta v(t,x)+O_{\mathrm{rk}}(Bw_j\vartheta^2),\\
 DG(x)&=I_d+c_i\Delta D_xv(t,x)+O_{\mathrm{rk}}(B\vartheta^2).
 \end{aligned}
\end{equation}
For the value expansion, the changes in the stage velocities and
the velocities along the flow are bounded by $CB\vartheta$ using
the time derivative and the spatial displacement bound. For the
derivative expansion, first use the global bound
$\sup_x\|D_xv(u,x)\|_{\op}\le C/w_j$ on $I_j$ from
\eqref{eq:bounded-density-spatial}. Differentiating the stage recursion
and inducting over $i$ gives
$\|Dz_i^v-I_d\|_{\op}\le C_{\mathrm{rk}}\vartheta$ globally, since the
number of stages is fixed and $\vartheta$ is small. The variational
equation for $F_i$ gives the global bound
$\|DF_i-I_d\|_{\op}\le e^{C c_i\vartheta}-1\le C_{\mathrm{rk}}\vartheta$.
On $Q_{B,t}$, the second spatial and mixed derivatives bound the
change in $D_xv$ along the same positions by
$C_{\mathrm{rk}}B\vartheta/w_j$. Substitution into the differentiated
formulas gives the derivative remainder. The coefficient $c_i$ in the
two RK expansions is the row sum $\sum_{i'<i}a_{ii'}$.

\emph{Comparison of the stage and interpolation distributions.}
For $C_{\mathrm{rk}}\vartheta\le1/2$, the global derivative bound makes
the stage map bi-Lipschitz because its displacement has Lipschitz
constant less than one. Both Jacobian determinants are positive since
the line segments from $I_d$ to the two derivatives consist of
invertible matrices.
Let $\mu_i=(z_i^v)_\#(\Ind_{Q_{B,t}}P_t)$. Change of variables and the
marginal identity $(F_i)_\#P_t=P_{s_i}$ give, for $x\in Q_{B,t}$,
\[
 \frac{d\mu_i}{dP_{s_i}}(z_i^v(x))
 =\frac{p_{s_i}(F_i(x))}{p_{s_i}(z_i^v(x))}
  \frac{\det DF_i(x)}{\det Dz_i^v(x)} .
\]
Differentiating the Gaussian convolution and using
\eqref{eq:cov-identity} gives
$\nabla\log p_u(y)=(u v(u,y)-y)/(1-u)$.
On the enlarged cube at time $s_i$, $\|v\|_2+\|y\|_2\le CB$, so
$\|\nabla\log p_{s_i}\|_2\le CB/w_j$ along the segment joining $F_i(x)$
and $z_i^v(x)$ in that cube. By \eqref{eq:rk-stage-first-order}, the
absolute value of the log density ratio at these points is at most
$C_{\mathrm{rk}}B^2\vartheta^2$.

Along the line segment between $DF_i(x)$ and $Dz_i^v(x)$ the inverse
matrix norm is at most $2$. The derivative of the log determinant
and the bound $|\operatorname{tr}(M)|\le d\|M\|_{\op}$ give
\[
 \big|\log\det DF_i(x)-\log\det Dz_i^v(x)\big|
 \le 2d\|DF_i(x)-Dz_i^v(x)\|_{\op}
 \le C_{\mathrm{rk}}dB\vartheta^2 .
\]
The resulting log density ratio on the image of $Q_{B,t}$ is bounded
above by $C_{\mathrm{rk}}(B^2+dB)\vartheta^2$. The condition $\tau_n<1$
implies $(d+7)\log L_{n,N}<\log n$, hence
$d+1\lesssim L_{n,N}\lesssim B^2$. The grid and \eqref{eq:rk-budget}
give $\vartheta\le5/(4M_{\mathrm{rk}})$ and
$M_{\mathrm{rk}}\ge K_{\mathrm{rk}}B^2$. Hence the log density ratio
is at most $C_{\mathrm{rk}}/(K_{\mathrm{rk}}^2B)$.
As $B\ge1$, a sufficiently large $K_{\mathrm{rk}}$ makes this
bound at most $1$. Since $\mu_i$ is supported on the stage image of
$Q_{B,t}$, we obtain $\mu_i\le eP_{s_i}$ and therefore
\begin{equation}\label{eq:rk-stage-risk}
 \int_{Q_{B,t}}\|f_j(s_i,z_i^v(x))-v(s_i,z_i^v(x))\|_2^2\,dP_t(x)
 \le C_{\mathrm{rk}}e_j(s_i)^2.
\end{equation}

\emph{Propagation of the regression error within a step.}
By \eqref{eq:extension-global-lip} and \eqref{eq:extension-global-osl},
$\Lip_x(f_j)\le L_{x,j}+\gamma_j$ and the one-sided bound on the closed
interval $I_j$ is $\bar\ell_j=C_s+1+a_{0,j}=C_s+1+(Jw_j)^{-1}$.
Fix $C$ depending only on the density class so that
$L_j:=CJ/w_j\ge\max\{L_{x,j}+\gamma_j,\bar\ell_j\}$ for every $j$.
Let $D_i$ be the $L^2(\Ind_{Q_{B,t}}P_t)$ norm of the difference
$f_j(s_i,z_i^{f_j})-v(s_i,z_i^v)$. Evaluate $f_j-v$ at $z_i^v$ and use
\eqref{eq:rk-stage-risk} for that term. The remaining difference
$f_j(s_i,z_i^{f_j})-f_j(s_i,z_i^v)$ is bounded using $L_j$ and the
stage recursion. Thus
\[
 D_i\le C_{\mathrm{rk}}e_j(s_i)
       +\Delta L_j\sum_{i'<i}|a_{ii'}|D_{i'} .
\]
By \eqref{eq:rk-budget}, $\Delta L_j\le 5CJ/(4M_{\mathrm{rk}})\le c_{\mathrm{rk}}$
for sufficiently large $K_{\mathrm{rk}}$. Induction
over the finitely many stages then gives
\[
 \|\Psi^{f_j}_{t,\Delta}-\Psi^v_{t,\Delta}\|_{L^2(\Ind_{Q_{B,t}}P_t)}
 \le C_{\mathrm{rk}}\Delta\sum_i e_j(s_i).
\]

For $x\in Q_{B,t}^c$, compare $\Psi^{f_j}_{t,\Delta}(x)$ and
$\Phi^v_{t,\Delta}(x)$ with their common initial state $x$.
Since the RK weights are nonnegative and sum to one, the uniform branch bound gives
$\|\Psi^{f_j}_{t,\Delta}(x)-x\|_2\le CB\Delta$.
By Lemma~\ref{lem:true-flow}, the population flow maps $P_t$ to $P_{t+u}$
in time $u$. Conditional Jensen's inequality gives
$\sup_{u<1}\|v(u,\cdot)\|_{L^4(P_u)}\le(\E\|Y-Z\|_2^4)^{1/4}$.
Cauchy--Schwarz and integration over the step thus bound the
$L^2(P_t)$ norm of the population displacement on $Q_{B,t}^c$ by
$C\Delta P_t(Q_{B,t}^c)^{1/4}$. Since
$P_t(Q_{B,t}^c)\le\PP(\|Z\|_\infty>B)$, we combine the bounds on
$Q_{B,t}$ and its complement with \eqref{eq:rk-population-defect} to obtain
\begin{equation}\label{eq:rk-local-bound}
 \|\Psi^{f_j}_{t,\Delta}-\Phi^v_{t,\Delta}\|_{L^2(P_t)}
 \le C_{\mathrm{rk}}\Delta\left\{
 B(B\Delta/w_j)^k+\sum_i e_j(s_i)+B e^{-cB^2}\right\}.
\end{equation}

\emph{Stability across successive steps.}
The one-sided bound $\bar\ell_j$ applies at every stage time on $I_j$,
including its right endpoint.
For two inputs with difference $\mathbf u=x-y$, write
$\mathbf u_i=z_i^{f_j}(x)-z_i^{f_j}(y)$ and
$g_i=f_j(s_i,z_i^{f_j}(x))-f_j(s_i,z_i^{f_j}(y))$.
The stage recursion for $f_j$ gives
$\Lip(z_i^{f_j}-\mathrm{id})\le C_{\mathrm{rk}}\Delta L_j$,
since $\Delta L_j\le c_{\mathrm{rk}}$ ensures that the Lipschitz
constants of all preceding stage maps are uniformly bounded. Thus
$\|\mathbf u_i-\mathbf u\|_2\le C_{\mathrm{rk}}\Delta L_j\|\mathbf u\|_2$ and
$\|g_i\|_2\le C_{\mathrm{rk}}L_j\|\mathbf u\|_2$.
The one-sided bound then gives
\[
 \langle \mathbf u,g_i\rangle
 \le \bar\ell_j\|\mathbf u_i\|_2^2+\|\mathbf u-\mathbf u_i\|_2\|g_i\|_2
 \le(\bar\ell_j+C_{\mathrm{rk}}\Delta L_j^2)\|\mathbf u\|_2^2.
\]
Expanding $\|\mathbf u+\Delta\sum_i\omega_i g_i\|_2^2$ and using the fact
that the weights are nonnegative and sum to one gives
\[
 \Lip(\Psi^{f_j}_{t,\Delta})
 \le\exp\{\Delta\bar\ell_j+C_{\mathrm{rk}}\Delta^2L_j^2\}.
\]
Over the steps before $1-\delta$, the first term in the exponent
sums to at most $C_s+2$. On each block $I_j$, the actual steps satisfy
\[
 \sum_{\ell=0}^{m_j-1}\Delta_\ell^2
 \le \left(\max_{0\le\ell<m_j}\Delta_\ell\right)
      \sum_{\ell=0}^{m_j-1}\Delta_\ell
 \le \frac{5w_j^2}{4M_{\mathrm{rk}}}.
\]
Since $L_j=CJ/w_j$, the second term sums to at most
$C_{\mathrm{rk}}J^3/M_{\mathrm{rk}}$ over the $J$ blocks.
Products of these Lipschitz bounds over successive steps are therefore
uniformly bounded. Fix $f$ and $\Theta=\theta$, and couple the numerical
iterates and the population flow using the same Gaussian initial value. Index the
actual grid nodes up to $1-\delta$ consecutively and let $E_\ell$ be
the $L^2$ distance between their states at $t_\ell$. For a step on
$I_j$, apply the RK update for $f_j$ to the population state at $t_\ell$.
Using this intermediate value and the law $P_{t_\ell}$ of the population
state gives
\[
 E_{\ell+1}
 \le \Lip(\Psi^{f_j}_{t_\ell,\Delta_\ell})E_\ell
   +\|\Psi^{f_j}_{t_\ell,\Delta_\ell}
       -\Phi^v_{t_\ell,\Delta_\ell}\|_{L^2(P_{t_\ell})}.
\]
Because $E_0=0$, iteration bounds the stopped $W_2$ error relative to
$P_{1-\delta}$ by $C_{\mathrm{rk}}$ times the sum of the local bounds
in \eqref{eq:rk-local-bound}.

\emph{Time averaging and the terminal interval.}
Fix a block $I_j$ and return to the local indexing in \eqref{eq:rk-random-grid}.
For a step with two interior endpoints, the random stage time
$(1-c_i)t_\ell+c_it_{\ell+1}$ is uniform on an interval of length
$(1-c_i)d_\ell+c_i d_{\ell+1}\ge H_\ell/8$. Its support lies in
$[u_\ell,u_{\ell+2}]$. Before averaging over $\Theta$, we bound
$\Delta_\ell$ by $5H_\ell/4$. The density bound for the stage times
and the bounded overlap of their supports for each fixed $i$ then give
\[
 \E_\Theta\sum_{\ell\ {\rm interior}}\Delta_\ell
 e_j(t_\ell+c_i\Delta_\ell)^2
 \le C\int_{I_j}e_j(u)^2\,du.
\]
By Cauchy--Schwarz with weights $\Delta_\ell$, the $L^2(\Theta)$ norm
of the sum of $\Delta_\ell e_j(t_\ell+c_i\Delta_\ell)$ over interior
steps is at most $C\sqrt{w_j}(\int_{I_j} e_j(u)^2\,du)^{1/2}
 \le Cw_j\mathcal E_j(f)^{1/2}$.
The first and last steps of all blocks contribute at most $Cr$ in
total by their refined lengths and the bound $e_j(u)\le CB$.

On the blocks preceding $1-\delta$, the budget \eqref{eq:rk-budget}
ensures the required step sizes and bounds the sum of the population
truncation errors by
$C_{\mathrm{rk}}B^{k+1}M_{\mathrm{rk}}^{-k}\lesssim r$.
The choice of $C_B$ makes the Gaussian tail term $O(r)$, since
$A\asymp\sqrt{L_{n,N}}$ and
$r\ge(n+N)^{-1/2}$. The population interpolation coupling gives
$W_2(P_{1-\delta},P)\le\delta(\E\|Y-Z\|_2^2)^{1/2}$.
Couple the stopped and final numerical states along the same trajectory.
The branch output bound and the RK weights limit the displacement
on the frozen interval to $CB\delta$. By the choice of $\delta$, this
bound and the interpolation error sum to $O(r)$.
Minkowski's inequality in the grid variable now gives the
rightmost inequality in \eqref{eq:rk-wasserstein}.

By Appendix~\ref{app:entropy-erm-proof}, the branch tuple depends
continuously on the switched field in the uniform norm. Each RK stage
evaluates a fixed branch, including at a block's right endpoint.
Uniform convergence of the continuous branches and convergence of
their inputs imply convergence of the stage values. Thus the finite
recursion is jointly Borel in $f$, $\Theta$, and the Gaussian initial
state, so the conditional laws
and their mixtures are well defined.
Convexity of $W_2^2(\cdot,P)$ under mixtures proves the first
inequality in \eqref{eq:rk-wasserstein}.
\end{proof}

\subsection{Existence of explicit tableaux of arbitrary fixed order}
\label{app:rk-tableau}

Forward Euler covers $k=1$. For $k\ge2$, set $q_0=\lceil k/2\rceil$
and use the $q_0$-stage Gauss--Legendre tableau of order $2q_0$ as the
corrector in the iterated RK construction of van der Houwen and
Sommeijer~\cite[Theorem~1 and the discussion following it]{vanderhouwen1990parallel}.
Initialize all stage velocities with one evaluation of $F(t,x)$ and
perform $k-1$ fixed-point sweeps, each using the previous sweep's
velocities. The resulting explicit method has order
$\min\{2q_0,k\}=k$ and $q=1+q_0(k-1)$ stages. The cited
result applies to time-dependent fields by adjoining $\dot t=1$.
The initial stage has node zero, and the row sums in each sweep are the
Gauss nodes in $(0,1)$. The output weights on the final sweep are the
positive Gauss quadrature weights, whose sum is one by exactness for
constants. Earlier stages have zero output weights, so all conditions
in Theorem~\ref{hs:rate} hold.

\bibliographystyle{unsrtnat}
\bibliography{references}
\end{document}